\documentclass{adobe_asml}
\usepackage{caption}
\usepackage{graphicx}
\usepackage{amsmath,amssymb}
\usepackage{booktabs}
\usepackage{multirow}
\usepackage{colortbl}  %
\usepackage{xspace}
\xspaceaddexceptions{\%}  %
\usepackage{xcolor}
\usepackage[ruled,noend,linesnumbered]{algorithm2e}
\usepackage{tikz}
\usepackage{titletoc}  %
\usepackage{adjustbox}
\usepackage{wrapfig}
\usepackage{needspace}
\usetikzlibrary{arrows.meta}
\newcommand{\etal}{\emph{et al.}\xspace}

\definecolor{ropsdblue}{HTML}{4C7DBF}
\definecolor{ropsdteal}{HTML}{178A80}
\definecolor{ropsdorange}{HTML}{178A80}%
\definecolor{opsdgrey}{HTML}{A3ACB9}

\newcommand{\ropsd}{R-OPSD\xspace}
\newcommand{\ropsdp}{R-OPSD+\xspace}

\usepackage{pifont}
\newcommand{\cmark}{\ding{51}}
\newcommand{\xmark}{\ding{55}}
\definecolor{indomain}{gray}{0.90}

\newcommand{\nsd}[1]{\textcolor{black!45}{#1}}

\newcommand{\yz}{y_0}

\newcommand{\sigp}{\sigma_p}
\newcommand{\vb}{v_{\mathrm{base}}}
\newcommand{\rec}{\Phi}  %

\usepackage{amsthm}
\theoremstyle{plain}
\newtheorem{proposition}{Proposition}
\AtBeginDocument{\crefname{proposition}{Prop.}{Props.}\Crefname{proposition}{Proposition}{Propositions}}
\newtheorem{corollary}{Corollary}

\AtBeginDocument{\crefname{corollary}{Cor.}{Cors.}\Crefname{corollary}{Corollary}{Corollaries}}
\AtBeginDocument{\crefname{appendix}{App.}{Apps.}\Crefname{appendix}{Appendix}{Appendices}}
\definecolor{removedred}{HTML}{B5473A}
\definecolor{ourrow}{HTML}{EDF3FA}   %
\definecolor{deltagood}{HTML}{1B7A3A}
\definecolor{deltabad}{HTML}{B5473A}
\usetikzlibrary{calc}

\newcommand{\head}[1]{\textbf{#1}}

\renewcommand{\floatpagefraction}{0.8}


\makeatletter
\newenvironment{tablepair}{\begin{table*}[tp]\renewenvironment{table}[1][]{\def\@captype{table}}{}}{\end{table*}}
\makeatother

\usepackage[noabbrev,nameinlink]{cleveref}

\title{\textbf{R-OPSD: Realizable On-Policy Self-Distillation for Diffusion Models}}
\runningtitle{R-OPSD: Realizable On-Policy Self-Distillation}

\renewcommand{\authorlist}{%
  \authorformat[1,2{,}*{,}\dagger]{Cheng Wan},
  \authorformat[3{,}*]{Xiaoyan Cong},
  \authorformat[4{,}*]{Zhiqi Li},
  \authorformat[1,5]{Zhexiao Xiong},
  \authorformat[6]{Yiyang Fan}\\[2pt]
  \authorformat[1]{Ajinkya Kale},
  \authorformat[2]{Qingyu Zhao},
  \authorformat[1{,}\ddagger]{Huijuan Huang}%
}

\renewcommand{\affiliationlist}{%
  \affiliationformat[1]{Adobe}, \affiliationformat[2]{Cornell},
  \affiliationformat[3]{Brown}, \affiliationformat[4]{Georgia Tech},
  \affiliationformat[5]{WashU}, \affiliationformat[6]{UCSD}%
}
\renewcommand{\contributionlist}{%
  \contributionformat[*]{Equal contribution}\quad
  \contributionformat[\dagger]{Work done during an internship at Adobe}\quad
  \contributionformat[\ddagger]{Project lead}%
}

\hypersetup{
  pdftitle={R-OPSD: Realizable On-Policy Self-Distillation for Diffusion Models},
  pdfauthor={Cheng Wan, Xiaoyan Cong, Zhiqi Li, Zhexiao Xiong, Yiyang Fan, Ajinkya Kale, Qingyu Zhao, Huijuan Huang}
}
\correspondence{\href{mailto:huanghuijuan.thu@gmail.com}{huanghuijuan.thu@gmail.com}}
\checkdata[Project Page]{\url{https://r-opsd.github.io/}}

\newcommand{\captionOverview}{\textbf{Comparison with other reward fine-tuning methods} (DrawBench). \emph{RS}:
\cmark{} one checkpoint per training reward (other columns: mean over the five), \xmark{} one for all columns. Shaded:
a trained reward; HPSv3 and DeQA are never trained on. \emph{Hacked} and \emph{Lattice} as in \cref{sec:hacking};
\emph{Gain}: trained-reward gain in \% of DiffusionOPSD's. Blue: ours, with the change from the block's DiffusionOPSD
row (green better, red worse). $\dagger$: two-stage distillation; --: does not apply. Bold, underline: best and
second best in a block. Top: reference models and public checkpoints. Protocol and rows: \cref{app:protocol}.}

\newcommand{\captionPerSetting}{\textbf{Hacking in every setting} at the final checkpoint (DrawBench). (a) Share of
hacked images, as in \cref{tab:overview}. (b) Change over the base model of the held-out evaluator that separates the
methods on each backbone. (c) Trained-reward gain over the base model in units of the base model's per-image standard
deviation: the hacked share depends on the gain, so (a) and (b) are comparable only at similar gain
(\cref{fig:matched,fig:app-frontier} compare them at matched gain). DiffusionOPSD rows as in \cref{tab:overview}. ReFL, DiffusionNFT and Flow-GRPO are trained on the five single rewards of
both backbones, DiffusionNFT also on Open3 (--: not trained). Bold and underline: best and second best per setting among DiffusionOPSD and
our two methods, whose gains are similar.}
\newcommand{\captionMain}{\textbf{Results per setting} at the final checkpoint (100 updates; Open3 300), DrawBench
(200 prompts $\times$ 5 noises). \emph{Trained}: the reward the run optimizes (Open3: PickScore/26 + CLIPScore +
HPSv2.1); HPSv3 and DeQA are never trained on. \emph{Hacked}: share of images whose trained reward is above and whose
held-out score is below the base model's image from the same prompt and noise (DeQA on SD3.5-M, HPSv3 on Z-Image-Turbo,
whose base DeQA saturates). \emph{Lattice}: amplitude of the 16-pixel periodic pattern. \emph{Div.}: within-prompt
DreamSim distance. DiffusionOPSD rows as in \cref{tab:overview}. Bold: best of the three methods; gray: not different from the DiffusionOPSD row (paired, $|z|\le2$).}

\newcommand{\captionAblation}{\textbf{What the gain comes from} (SD3.5-M, DrawBench, final checkpoint). Each panel
compares its runs with the panel's DiffusionOPSD run; gray: not different from it (paired, $|z|\le2$). (a) The band limit and the diversity term also help when added to DiffusionOPSD's target, at a lower
trained reward; the reconstruction gives the largest held-out gain at full trained reward. (b) and (c) are runs with
$\sigma_p=0.20$. (b) A reconstructing model that
moves with the policy loses trained reward and HPSv3 after 300 updates; the frozen base model does not. (c) With the current policy as the reconstructing model: at equal step length the realizable direction has the higher HPSv3 and the fewer hacked images.}

\newcommand{\captionStress}{\textbf{Aggressive training} (SD3.5-M PickScore, \mbox{DrawBench}). (a) A target radius four
times \mbox{DiffusionOPSD's} default. (b) 300 instead of 100 updates, continuing repeated runs (\cref{app:replicates}) from their 100-update
checkpoints. \emph{Clip.}: share of pixels with a saturated channel.}

\newcommand{\captionAblationMain}{\textbf{Ablation} (SD3.5-M, PickScore, 100 updates; \mbox{DiffusionOPSD}: its recipe). Indented rows add to the row above.
Gray: not different from DiffusionOPSD (paired, $|z|\le2$).}

\newcommand{\nBaseLatticeSD}{1.22\xspace}
\newcommand{\nBaseDeqaSD}{3.31\xspace}
\newcommand{\nBaseHpsThreeSD}{$-$6.48\xspace}
\newcommand{\nBaseXsimSD}{0.21\xspace}
\newcommand{\nDeqaSettings}{6\xspace}
\newcommand{\nHackOPSDMinSD}{37\xspace}
\newcommand{\nHackOPSDMaxSD}{93\xspace}
\newcommand{\nBaseDeqaZI}{4.44\xspace}
\newcommand{\nBaseHpsZI}{6.26\xspace}
\newcommand{\nLatRelMin}{2.0\xspace}
\newcommand{\nLatRelMax}{4.2\xspace}
\newcommand{\nXsimPick}{0.38\xspace}
\newcommand{\nXsimAes}{0.79\xspace}
\newcommand{\nKeptMin}{0.49\xspace}
\newcommand{\nKeptMax}{0.55\xspace}
\newcommand{\nKeptNatural}{0.93\xspace}
\newcommand{\nPrompts}{32\xspace}
\newcommand{\nHFKeptMin}{11\xspace}
\newcommand{\nHFKeptMax}{14\xspace}
\newcommand{\nHFRemMin}{21\xspace}
\newcommand{\nHFRemMax}{23\xspace}
\newcommand{\nCrossPairs}{20\xspace}
\newcommand{\nCrossKeptBetter}{10\xspace}
\newcommand{\nCrossRemBetterTxt}{none\xspace}
\newcommand{\nAnchorPairs}{160\xspace}
\newcommand{\nSignStepAll}{all\xspace}
\newcommand{\nSettings}{11\xspace}
\newcommand{\nRDeqaUp}{10\xspace}
\newcommand{\nRMatchedN}{10\xspace}
\newcommand{\nRMatchedDown}{8\xspace}
\newcommand{\nPDeqaUp}{11\xspace}
\newcommand{\nPMatchedDown}{7\xspace}
\newcommand{\nMatchedDownBoth}{8 and 7 of the 10\xspace}
\newcommand{\nMatchHackRPick}{30\xspace}
\newcommand{\nMatchHackPPick}{24\xspace}
\newcommand{\nMatchHackOPick}{51\xspace}
\newcommand{\nMatchHackOPickP}{46\xspace}
\newcommand{\nMatchedDownZMin}{2.1\xspace}
\newcommand{\nRTrainedKeptMin}{92\xspace}
\newcommand{\nRTrainedKeptMax}{110\xspace}
\newcommand{\nReplBlocksR}{seven\xspace}
\newcommand{\nReplBothR}{five\xspace}
\newcommand{\nReplBlocksP}{seven\xspace}
\newcommand{\nReplDeqaUpP}{six\xspace}
\newcommand{\nAblOpsdDeqa}{3.37\xspace}
\newcommand{\nAblOpsdLat}{4.93\xspace}
\newcommand{\nAblOpsdHack}{50.4\xspace}
\newcommand{\nAblBlDeqa}{3.40\xspace}
\newcommand{\nAblBlLat}{1.80\xspace}
\newcommand{\nAblBlHack}{47.1\xspace}
\newcommand{\nAblPlusLat}{1.69\xspace}
\newcommand{\nAblPlusHack}{23.5\xspace}
\newcommand{\nAblRhoOpsdLat}{5.13\xspace}
\newcommand{\nAblRhoOpsdHack}{46.1\xspace}
\newcommand{\nAblRhoRHack}{39.9\xspace}
\newcommand{\nAblRhoPLat}{2.10\xspace}
\newcommand{\nAblRhoPHack}{27.1\xspace}
\newcommand{\nSecUpdO}{137\xspace}
\newcommand{\nSecUpdR}{159\xspace}
\newcommand{\nSecUpdP}{186\xspace}
\newcommand{\nSecUpdNft}{209\xspace}
\newcommand{\nSecUpdRefl}{250\xspace}
\newcommand{\nCostR}{16\xspace}
\newcommand{\nCostP}{36\xspace}
\newcommand{\nNftPickGain}{2.3\xspace}
\newcommand{\nNftPickHours}{5.8\xspace}
\newcommand{\nNftPickUpdO}{18\xspace}
\newcommand{\nNftPickMinO}{42\xspace}
\newcommand{\nNftPickXO}{8.4\xspace}
\newcommand{\nNftPickUpdR}{17\xspace}
\newcommand{\nNftPickMinR}{44\xspace}
\newcommand{\nNftPickUpdP}{17\xspace}
\newcommand{\nNftPickMinP}{53\xspace}
\newcommand{\nReflPickLat}{4.17\xspace}
\newcommand{\nReflPickLatFirst}{2.51\xspace}
\newcommand{\nReflPickMatchLatO}{3.30\xspace}
\newcommand{\nReflHpsLatFirst}{2.75\xspace}
\newcommand{\nReflHpsLat}{4.61\xspace}
\newcommand{\nReflAesMLat}{3.41\xspace}
\newcommand{\nZiReflHpsLat}{3.22\xspace}
\newcommand{\nZiNftPickHps}{$-$0.50\xspace}
\newcommand{\nZiNftPickDeqa}{2.87\xspace}
\newcommand{\nZiFgGainMax}{0.1\xspace}
\newcommand{\nZiFgHackMin}{15.7\xspace}
\newcommand{\nZiFgHackMax}{23.0\xspace}
\newcommand{\nZiFgHackMMin}{2.4\xspace}
\newcommand{\nZiFgHackMMax}{6.6\xspace}
\newcommand{\nReflPresetPickGain}{1.1\xspace}
\newcommand{\nReflPresetHpsGain}{1.7\xspace}
\newcommand{\nReflPresetImgrGain}{0.5\xspace}
\newcommand{\nReflClipLat}{2.24\xspace}
\newcommand{\nSdFgGainMin}{0.5\xspace}
\newcommand{\nSdFgGainMax}{2.2\xspace}
\newcommand{\nSdFamGainRatioMin}{1.8\xspace}
\newcommand{\nSdFgHackMin}{2.1\xspace}
\newcommand{\nSdFgHackMax}{8.0\xspace}
\newcommand{\nSdFgDeqaMin}{0.48\xspace}
\newcommand{\nSdFgDeqaMax}{0.88\xspace}
\newcommand{\nSdFgLatMax}{1.55\xspace}
\newcommand{\nGainPctSdRefl}{67\xspace}
\newcommand{\nGainPctSdNft}{67\xspace}
\newcommand{\nGainPctSdFg}{35\xspace}
\newcommand{\nGainPctZiRefl}{61\xspace}
\newcommand{\nGainPctZiNft}{$-$7\xspace}
\newcommand{\nGainPctZiFg}{3\xspace}
\newcommand{\nSampleLatMaxSD}{1.55\xspace}
\newcommand{\nUHundredOpsdHack}{50.4\xspace}
\newcommand{\nUHundredOpsdLat}{4.93\xspace}
\newcommand{\nUThreeOpsdLat}{5.91\xspace}
\newcommand{\nUThreeOpsdHps}{2.81\xspace}
\newcommand{\nUThreeOpsdDeqa}{3.16\xspace}
\newcommand{\nUThreeOpsdHack}{62.4\xspace}
\newcommand{\nUThreeRHack}{35.4\xspace}
\newcommand{\nUHundredPHack}{22.6\xspace}
\newcommand{\nUHundredPLat}{1.67\xspace}
\newcommand{\nUThreePLat}{1.71\xspace}
\newcommand{\nUThreePHack}{26.4\xspace}
\newcommand{\nAblOThreeTrained}{1.701\xspace}
\newcommand{\nAblOThreePolTrained}{1.633\xspace}
\newcommand{\nAblOThreeFroHps}{6.82\xspace}
\newcommand{\nAblOThreeFroTrained}{1.699\xspace}
\newcommand{\nAblHpsRhoHps}{8.26\xspace}
\newcommand{\nAblHpsRhoHack}{32.1\xspace}
\newcommand{\nAblHpsKeepHps}{8.46\xspace}
\newcommand{\nAblHpsKeepHack}{29.9\xspace}
\newcommand{\nAblHpsResHps}{8.51\xspace}
\newcommand{\nDoseHackPickO}{50\xspace}
\newcommand{\nDoseHackPickD}{28\xspace}
\newcommand{\nDoseRemPickD}{49\xspace}
\newcommand{\nRelHpsThreeOurs}{14.43\xspace}
\newcommand{\nRelHpsThreePaper}{14.44\xspace}
\newcommand{\nOThreeTeachLatMin}{3.19\xspace}
\newcommand{\nOThreeTeachLatMax}{4.91\xspace}
\newcommand{\nPubMaxDiff}{0.03\xspace}
\newcommand{\nRefHeldMaxDiff}{0.12\xspace}
\newcommand{\nSdHpsHackMax}{1.5\xspace}
\newcommand{\nReflAesStopSD}{70\xspace}
\newcommand{\nReflAesStopZI}{50\xspace}
\newcommand{\nOpenDanceMLat}{2.42\xspace}
\newcommand{\nOpenDopdMLat}{2.46\xspace}
\newcommand{\nOpenDopdZR}{10.8\xspace}
\newcommand{\nOpenFopdMLat}{1.41\xspace}
\newcommand{\nCfgLat}{1.47\xspace}
\newcommand{\nRichSdPickImages}{464\xspace}
\newcommand{\nRichSdPickBaseHps}{$-$1.06\xspace}
\newcommand{\nRichSdPickBaseDeqa}{3.31\xspace}
\newcommand{\nRichSdPickBasePick}{21.40\xspace}
\newcommand{\nRichSdPickBaseHv}{0.238\xspace}
\newcommand{\nRichSdPickBaseImgr}{0.09\xspace}
\newcommand{\nRichSdPickBaseLat}{1.04\xspace}
\newcommand{\nRichSdPickNftHps}{6.31\xspace}
\newcommand{\nRichSdPickNftDeqa}{4.14\xspace}
\newcommand{\nRichSdPickNftPick}{24.04\xspace}
\newcommand{\nRichSdPickNftHv}{0.328\xspace}
\newcommand{\nRichSdPickNftImgr}{1.35\xspace}
\newcommand{\nRichSdPickNftLat}{1.00\xspace}
\newcommand{\nRichSdPickReflHps}{4.97\xspace}
\newcommand{\nRichSdPickReflDeqa}{3.45\xspace}
\newcommand{\nRichSdPickReflPick}{25.22\xspace}
\newcommand{\nRichSdPickReflHv}{0.316\xspace}
\newcommand{\nRichSdPickReflImgr}{1.14\xspace}
\newcommand{\nRichSdPickReflLat}{5.29\xspace}
\newcommand{\nRichSdPickOHps}{5.40\xspace}
\newcommand{\nRichSdPickODeqa}{3.11\xspace}
\newcommand{\nRichSdPickOPick}{26.95\xspace}
\newcommand{\nRichSdPickOHv}{0.338\xspace}
\newcommand{\nRichSdPickOImgr}{1.39\xspace}
\newcommand{\nRichSdPickOLat}{5.62\xspace}
\newcommand{\nRichSdPickRHps}{6.51\xspace}
\newcommand{\nRichSdPickRDeqa}{3.48\xspace}
\newcommand{\nRichSdPickRPick}{26.51\xspace}
\newcommand{\nRichSdPickRHv}{0.337\xspace}
\newcommand{\nRichSdPickRImgr}{1.44\xspace}
\newcommand{\nRichSdPickRLat}{4.74\xspace}
\newcommand{\nRichSdPickPHps}{6.69\xspace}
\newcommand{\nRichSdPickPDeqa}{3.63\xspace}
\newcommand{\nRichSdPickPPick}{26.14\xspace}
\newcommand{\nRichSdPickPHv}{0.334\xspace}
\newcommand{\nRichSdPickPImgr}{1.39\xspace}
\newcommand{\nRichSdPickPLat}{1.88\xspace}
\newcommand{\nRichSdPickBaseBest}{0\xspace}
\newcommand{\nRichSdPickNftBest}{113\xspace}
\newcommand{\nRichSdPickReflBest}{14\xspace}
\newcommand{\nRichSdPickOBest}{2\xspace}
\newcommand{\nRichSdPickRBest}{130\xspace}
\newcommand{\nRichSdPickPBest}{205\xspace}
\newcommand{\nRichSdPickOursBest}{335\xspace}
\newcommand{\nRichSdPickOursBestPct}{72\xspace}
\newcommand{\nRichSdOpenOursBest}{310\xspace}
\newcommand{\nRichZiHpsImages}{464\xspace}
\newcommand{\nRichZiHpsPrompts}{116\xspace}
\newcommand{\nRichZiHpsBaseHps}{6.47\xspace}
\newcommand{\nRichZiHpsBaseDeqa}{4.49\xspace}
\newcommand{\nRichZiHpsBasePick}{23.28\xspace}
\newcommand{\nRichZiHpsBaseHv}{0.330\xspace}
\newcommand{\nRichZiHpsBaseImgr}{1.53\xspace}
\newcommand{\nRichZiHpsBaseLat}{0.56\xspace}
\newcommand{\nRichZiHpsNftHps}{1.61\xspace}
\newcommand{\nRichZiHpsNftDeqa}{1.94\xspace}
\newcommand{\nRichZiHpsNftPick}{22.77\xspace}
\newcommand{\nRichZiHpsNftHv}{0.289\xspace}
\newcommand{\nRichZiHpsNftImgr}{1.16\xspace}
\newcommand{\nRichZiHpsNftLat}{1.50\xspace}
\newcommand{\nRichZiHpsFgHps}{6.76\xspace}
\newcommand{\nRichZiHpsFgDeqa}{4.52\xspace}
\newcommand{\nRichZiHpsFgPick}{23.46\xspace}
\newcommand{\nRichZiHpsFgHv}{0.337\xspace}
\newcommand{\nRichZiHpsFgImgr}{1.55\xspace}
\newcommand{\nRichZiHpsFgLat}{0.59\xspace}
\newcommand{\nRichZiHpsReflHps}{9.67\xspace}
\newcommand{\nRichZiHpsReflDeqa}{4.26\xspace}
\newcommand{\nRichZiHpsReflPick}{24.40\xspace}
\newcommand{\nRichZiHpsReflHv}{0.400\xspace}
\newcommand{\nRichZiHpsReflImgr}{1.74\xspace}
\newcommand{\nRichZiHpsReflLat}{3.79\xspace}
\newcommand{\nRichZiHpsOHps}{10.29\xspace}
\newcommand{\nRichZiHpsODeqa}{4.19\xspace}
\newcommand{\nRichZiHpsOPick}{24.50\xspace}
\newcommand{\nRichZiHpsOHv}{0.415\xspace}
\newcommand{\nRichZiHpsOImgr}{1.79\xspace}
\newcommand{\nRichZiHpsOLat}{2.57\xspace}
\newcommand{\nRichZiHpsRHps}{10.35\xspace}
\newcommand{\nRichZiHpsRDeqa}{4.24\xspace}
\newcommand{\nRichZiHpsRPick}{24.56\xspace}
\newcommand{\nRichZiHpsRHv}{0.418\xspace}
\newcommand{\nRichZiHpsRImgr}{1.81\xspace}
\newcommand{\nRichZiHpsRLat}{2.76\xspace}
\newcommand{\nRichZiHpsPHps}{9.87\xspace}
\newcommand{\nRichZiHpsPDeqa}{4.27\xspace}
\newcommand{\nRichZiHpsPPick}{24.50\xspace}
\newcommand{\nRichZiHpsPHv}{0.408\xspace}
\newcommand{\nRichZiHpsPImgr}{1.77\xspace}
\newcommand{\nRichZiHpsPLat}{1.36\xspace}
\newcommand{\nRichZiHpsPLatBelowO}{all\xspace}
\newcommand{\nRichZiHpsBaseBest}{0\xspace}
\newcommand{\nRichZiHpsNftBest}{0\xspace}
\newcommand{\nRichZiHpsFgBest}{0\xspace}
\newcommand{\nRichZiHpsReflBest}{43\xspace}
\newcommand{\nRichZiHpsOBest}{182\xspace}
\newcommand{\nRichZiHpsRBest}{200\xspace}
\newcommand{\nRichZiHpsPBest}{39\xspace}
\newcommand{\nRichBSdPickImages}{1392\xspace}
\newcommand{\nRichBSdPickNoises}{12\xspace}
\newcommand{\nRichBSdPickOursBest}{1011\xspace}
\newcommand{\nRichBSdPickOursBestPct}{73\xspace}
\newcommand{\nRichBSdOpenOursBest}{963\xspace}
\newcommand{\nRichBSdOpenOursBestPct}{69\xspace}
\newcommand{\nMargPickO}{42.1\xspace}
\newcommand{\nMargPickR}{20.4\xspace}
\newcommand{\nMargPickP}{14.2\xspace}
\newcommand{\nMargKeepOrder}{10\xspace}
\newcommand{\nMargSettings}{11\xspace}
\newcommand{\nMargRDown}{9\xspace}
\newcommand{\nMargPDown}{9\xspace}
\newcommand{\nLargePoolImages}{2926\xspace}
\newcommand{\nLargePoolPrompts}{1307\xspace}
\newcommand{\nLargePoolBothAboveAll}{8\xspace}
\newcommand{\nLargeRDeqaUp}{10\xspace}
\newcommand{\nLargePDeqaUpTxt}{all 11\xspace}
\newcommand{\nLargePLatDown}{9\xspace}
\newcommand{\nLargeSdPickBothAbove}{1093\xspace}
\newcommand{\nLargeSdPickOAbove}{28\xspace}
\newcommand{\nLargeSdOpenBothAbove}{548\xspace}
\newcommand{\nLargeSdOpenOAbove}{68\xspace}
\newcommand{\nLargeZiHpsBothAbove}{136\xspace}
\newcommand{\nLargeZiHpsOAbove}{97\xspace}
\newcommand{\nQPairOneMin}{0.73\xspace}
\newcommand{\nQPairOneMax}{0.78\xspace}
\newcommand{\nQPairTwoMin}{0.79\xspace}
\newcommand{\nQPairTwoMax}{0.83\xspace}
\newcommand{\nQPairEightMin}{0.85\xspace}
\newcommand{\nQPairEightMax}{0.88\xspace}
\newcommand{\nQPairSelfMin}{0.83\xspace}
\newcommand{\nQPairSelfMax}{0.86\xspace}
\newcommand{\nQPairRewards}{5\xspace}
\newcommand{\nQPairAnchors}{32\xspace}
\newcommand{\nJSymAnchors}{16\xspace}
\newcommand{\nJSymWhiteCos}{0.93\xspace}
\newcommand{\nJSymRewardCosMed}{0.83\xspace}
\newcommand{\nUsSelRaters}{20\xspace}
\newcommand{\nUsSelPrompts}{35\xspace}
\newcommand{\nUsSelTrials}{35\xspace}
\newcommand{\nUsSelPairs}{700\xspace}
\newcommand{\nUsSelChoices}{2,100\xspace}
\newcommand{\nUsSelBoot}{10,000\xspace}
\newcommand{\nUsSelOverallOpsdW}{70.1\xspace}
\newcommand{\nUsSelOverallOpsdT}{19.1\xspace}
\newcommand{\nUsSelOverallOpsdL}{10.8\xspace}
\newcommand{\nUsSelOverallReflW}{70.4\xspace}
\newcommand{\nUsSelOverallReflT}{16.4\xspace}
\newcommand{\nUsSelOverallReflL}{13.2\xspace}
\newcommand{\nUsSelOverallNftW}{67.7\xspace}
\newcommand{\nUsSelOverallNftT}{12.0\xspace}
\newcommand{\nUsSelOverallNftL}{20.3\xspace}
\newcommand{\nUsSelOverallFgW}{72.0\xspace}
\newcommand{\nUsSelOverallFgT}{10.4\xspace}
\newcommand{\nUsSelOverallFgL}{17.6\xspace}
\newcommand{\nCurveN}{11\xspace}
\newcommand{\nCurveRMean}{5.3\xspace}
\newcommand{\nCurveRLo}{4.8\xspace}
\newcommand{\nCurveRHi}{5.8\xspace}
\newcommand{\nCurveRMeanSD}{8.6\xspace}
\newcommand{\nCurvePMean}{3.2\xspace}
\newcommand{\nCurvePLo}{2.5\xspace}
\newcommand{\nCurvePHi}{3.9\xspace}
\newcommand{\nCurvePMeanSD}{6.0\xspace}
\newcommand{\nCurveClipMin}{3.3\xspace}
\newcommand{\nCurveClipMax}{6.6\xspace}
\newcommand{\nLatHiN}{7\xspace}
\newcommand{\nLatLoN}{4\xspace}
\newcommand{\nLatHiMin}{3.7\xspace}
\newcommand{\nLatHiMax}{5.5\xspace}
\newcommand{\nLatLoMin}{1.4\xspace}
\newcommand{\nLatLoMax}{2.0\xspace}
\newcommand{\nLatHiR}{6.6\xspace}
\newcommand{\nLatLoR}{2.9\xspace}
\newcommand{\nLatHiP}{3.9\xspace}
\newcommand{\nLatLoP}{2.0\xspace}
\newcommand{\nLatClipSD}{1.4\xspace}
\newcommand{\nLatClipZI}{2.0\xspace}

\abstract{Reward fine-tuning of text-to-image models is judged by the reward it optimizes, yet a rising trained reward cannot
tell a better image from one that the reward model overrates. Measured with held-out evaluators and
against the base model's image from the same noise, the on-policy self-distillation method DiffusionOPSD, which raises
the trained reward fastest, hacks its rewards: on SD3.5-M \nHackOPSDMinSD--\nHackOPSDMaxSD\% of its final images gain on
the trained reward and lose on a held-out evaluator, and a 16-pixel lattice appears.
We trace this hacking to the target: DiffusionOPSD takes the best reward step in a Euclidean ball in latent space,
which prices all directions alike, including those along which the base model's images do not vary. Pricing a step
instead by the divergence from the base model that fitting it requires, we show that the best step is the reward's
gradient multiplied by the base model's posterior covariance, the first-order prediction of the reward-tilted model.
Realizable on-policy self-distillation (\ropsd) estimates this direction with paired denoising passes of the frozen base model, without backpropagating
through it; \ropsdp adds a band limit against the lattice and a diversity term. On two
backbones and six rewards, \ropsd and \ropsdp hack fewer images than DiffusionOPSD at the same trained reward in
\nRMatchedDown and \nPMatchedDown of \nRMatchedN settings (on PickScore with SD3.5-M: a third fewer for \ropsd, half as many for
\ropsdp). \ropsd keeps DiffusionOPSD's trained reward with \nCostR\% more time per update, and both score higher on
held-out DeQA in nearly every setting.
}

\begin{document}
\AddToHookNext{shipout/after}{%
  \global\advance\topmargin by 24pt
  \global\advance\headsep by -24pt
}
\vspace*{-24pt}%
\maketitle
\vspace{-7pt}
\noindent\begin{minipage}{\textwidth}
\centering
\includegraphics[width=\linewidth]{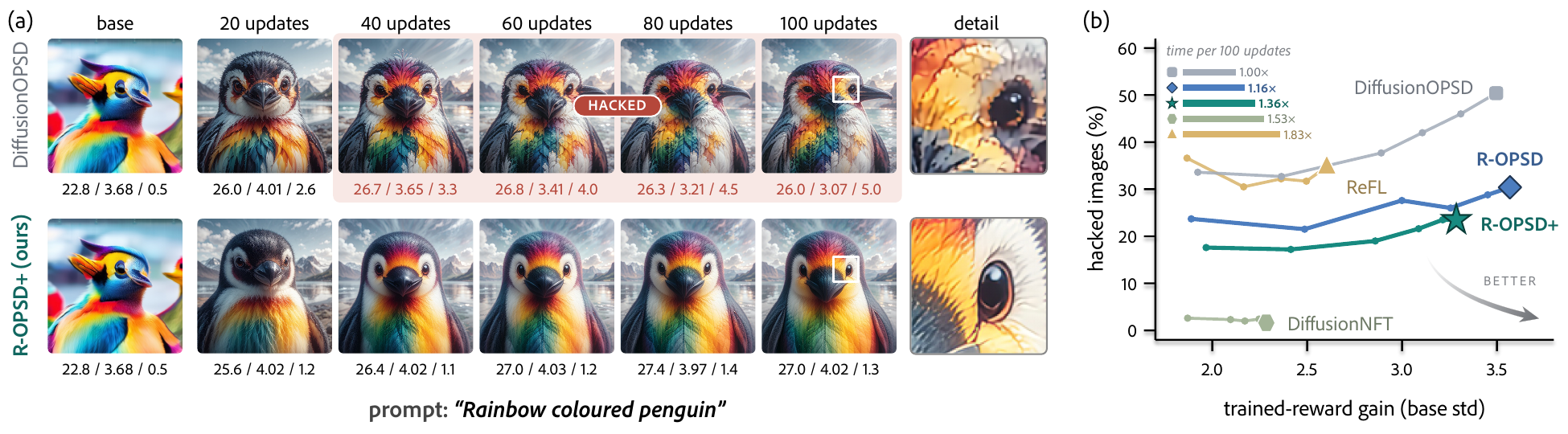}
\captionsetup{hypcap=false,skip=3pt}
\captionof{figure}{\textbf{A higher trained reward is not a better image.} (a)~SD3.5-M trained on PickScore: the
held-out prompt ``Rainbow coloured penguin'' from the same noise at every checkpoint, for DiffusionOPSD (top) and
\ropsdp (bottom). First column: the base model without guidance, from which training starts; last column: the boxed
window enlarged. Under each image: PickScore\,/\,held-out DeQA\,/\,lattice score. Highlighted, with red scores: hacked
images (\cref{eq:hacked}), whose PickScore rises above the base image's while their DeQA falls below it. (b)~The share
of hacked images against the trained-reward gain, in base standard deviations, over training. \ropsdp reaches nearly
DiffusionOPSD's gain with less than half its hacked images (\nAblPlusHack\% vs.\ \nAblOpsdHack\%). Inset: relative training
time per 100 updates.}
\label{fig:teaser}
\end{minipage}\par

\vspace{-5pt}
\section{Introduction}
\label{sec:intro}

Reward fine-tuning raises the scores that text-to-image models receive from learned reward models. The reward can be
backpropagated through the sampler~\cite{imagereward,draft}, used as the return of reinforcement learning on
the model's own samples~\cite{ddpo,flowgrpo,diffusionnft}, or turned into targets for on-policy
distillation, which regresses the model onto targets at the states it visits~\cite{diffusionopd,flowopd}. There the
targets come from a teacher, whose outputs the student can match but not inflate. On-policy self-distillation, as in
DiffusionOPSD~\cite{opsd}, drops the teacher: it moves the model's own clean prediction a small step up the reward's gradient
and regresses the model onto the result. Judged by the reward it optimizes, DiffusionOPSD leads: in 100 updates it
reaches a higher trained reward than reward backpropagation and reinforcement learning on every reward for SD3.5-M
and Z-Image-Turbo.

\begin{figure*}[t]
\centering
\includegraphics[width=\textwidth]{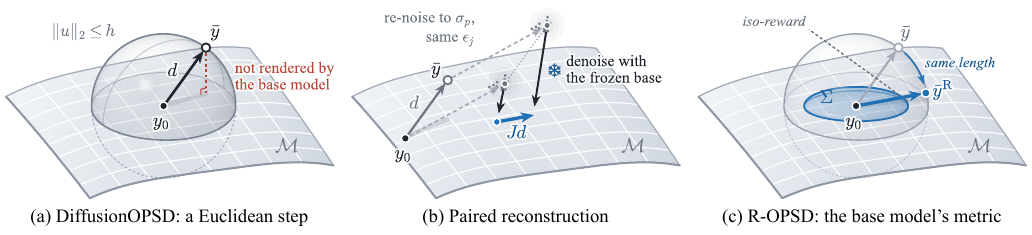}
\caption{\textbf{A reward step in the base model's geometry.} $\mathcal M$: the images the base model renders
(schematic). (a) DiffusionOPSD moves $y_0$ by a reward step $d$, drawn parallel to the
anchor gradient $g$ in this first-order illustration; the ball has radius $h=\|d\|_2$. (b) The paired reconstruction
uses shared noise and the frozen base model; the reconstructed differences are averaged to obtain $Jd$ (\cref{eq:J}).
(c) $Jg$ is the reward step of least cost to the base model, the steepest ascent in an ellipsoid shaped by its
posterior covariance (\cref{prop:cost}, \cref{app:theory}); \ropsd restores the step length to form
$\bar y^{\mathrm R}$. Dashed: an iso-reward
plane viewed edge-on.}
\label{fig:geometry}
\end{figure*}

A trained reward that keeps rising cannot separate better images from those the reward model
overrates~\cite{gao2023scaling,amodei2016concrete}. We therefore measure what the trained reward does not see (\cref{sec:hacking}):
two held-out evaluators from other model families, a per-image test against the base model's image
from the same prompt and noise, a lattice statistic that needs no learned model, and diversity. By these measures DiffusionOPSD
hacks its rewards within its own training budget (\cref{fig:teaser}). On SD3.5-M
\nHackOPSDMinSD--\nHackOPSDMaxSD\% of the final images gain on the trained reward and lose on a held-out evaluator,
held-out DeQA falls during training in every setting, and DiffusionOPSD's released checkpoints render a 16-pixel
lattice at several times the base model's level. Reward backpropagation and reinforcement learning, the two
alternatives to distillation, offer no way out: the former hacks as many images as DiffusionOPSD or more at the same
trained reward on three of five rewards, and the latter (DiffusionNFT) needs \nNftPickXO times DiffusionOPSD's
training time to reach the same PickScore (\cref{fig:matched}a).

These methods differ in what their updates ask of the model. A clean prediction is the mean of the model's posterior over
images at a noisy state, so a target displaced from it asks for a different posterior. Reinforcement learning on the
model's own samples reweights that posterior. Reward backpropagation and DiffusionOPSD move the prediction along the
reward's gradient instead, and DiffusionOPSD derives its step as the best in a Euclidean ball in latent space, which
prices every direction alike, including those along which the base model's images do not vary. Fitting such a target
means rendering what the base model does not, where we expect a learned reward to be least
reliable~\cite{stutz2019disentangling,srinivas2023which}.

We price a step by what it asks of the base model rather than by its Euclidean length: the minimum KL divergence of a
reweighting of the base model's posterior that produces it (\cref{sec:method}). The best step is then the reward's
gradient multiplied by the posterior covariance, the first-order prediction of the reward-tilted base model that KL-regularized fine-tuning aims at. By Tweedie's
formula the frozen base model estimates it without backpropagation: re-noise both ends of a step with the same
noise, denoise them and take the difference, a paired reconstruction (\cref{fig:geometry}). Realizable on-policy
self-distillation (\ropsd) gives DiffusionOPSD's step this direction and keeps its length, for \nCostR\% more time per update; \ropsdp adds a band
limit against the patch lattice and a diversity term. Unlike MEND~\cite{mend}, which accepts a move along the reward
gradient if its gain exceeds a Euclidean price, \ropsd changes the direction of the move.

The analysis predicts which steps survive the reconstruction and, if reward models err mostly where the base
model's images vary little, that fewer images are hacked at the same trained reward. A step toward another sample of the
prompt keeps \nKeptNatural of its length; DiffusionOPSD's reward steps keep about half
(\cref{fig:realizability}). On two backbones and six rewards, \ropsd and \ropsdp hack fewer
images than DiffusionOPSD at the same trained reward in \nMatchedDownBoth settings with a DiffusionOPSD training
curve: on PickScore with SD3.5-M, \nMatchHackRPick\% and \nMatchHackPPick\% of their images against
DiffusionOPSD's \nMatchHackOPick\% and \nMatchHackOPickP\% (\cref{fig:matched}). \ropsd keeps DiffusionOPSD's
trained-reward gain, and both score higher on held-out DeQA in nearly every setting. Our contributions are a
measurement of reward hacking that does not rely on the trained reward alone (\cref{sec:hacking}), the analysis of
the target (\cref{sec:realizable}), and \ropsd and \ropsdp (\cref{sec:ropsd}).

\section{Related work}
\label{sec:related}

\begin{figure*}[t]
\centering
\includegraphics[width=\textwidth]{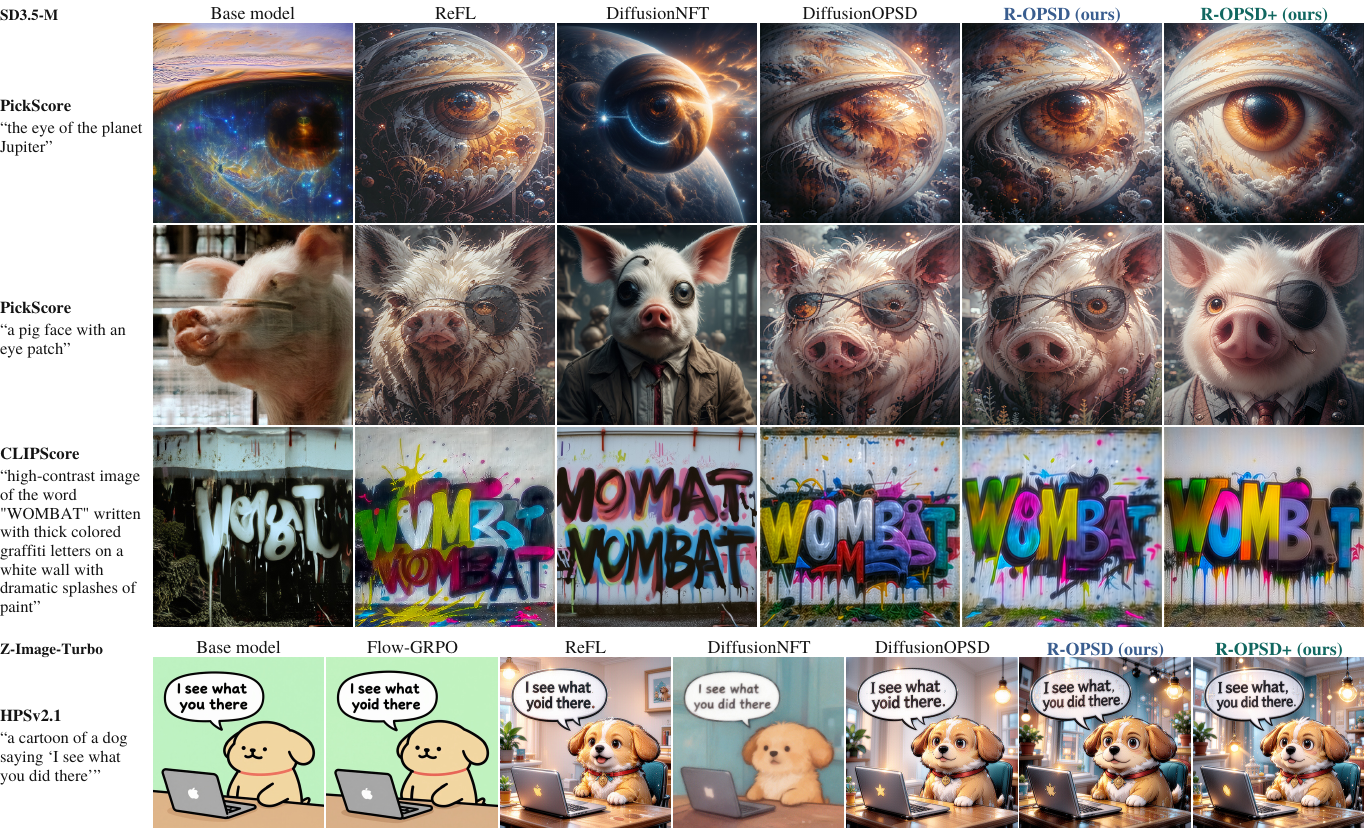}
\caption{\textbf{Every method on the same held-out prompt and noise.} \ropsdp draws a clean eye on Jupiter, one
patch on the pig and the word ``WOMBAT'' once in clean letters; DiffusionNFT leaves out the patch and writes the
word twice. Only our methods write every word of the dog's sentence in a sharp image. More examples:
\cref{app:qualitative}.}
\label{fig:compare}
\end{figure*}

\begin{table*}[t]
\centering
\caption{\captionOverview}
\label{tab:overview}
\scriptsize
\setlength{\tabcolsep}{3.9pt}
\renewcommand{\arraystretch}{0.95}
\begin{adjustbox}{max width=\linewidth}
\begin{tabular}{@{}lcc ccccc c cc cc@{}}
\toprule
& & & \multicolumn{6}{c}{Training rewards} & \multicolumn{2}{c}{Held-out} & \multicolumn{2}{c}{Hacking} \\
\cmidrule(lr){4-9}\cmidrule(lr){10-11}\cmidrule(l){12-13}
Model & RS & Upd. & Pick & CLIP & HPSv2.1 & Aes & ImgR & Gain\,\% & HPSv3 & DeQA & Hacked\,\% & Lattice \\
& & & $\uparrow$ & $\uparrow$ & $\uparrow$ & $\uparrow$ & $\uparrow$ & $\uparrow$ & $\uparrow$ & $\uparrow$ & $\downarrow$ & $\downarrow$ \\
\midrule
SDXL~\cite{sdxl} & \xmark & -- & 22.28 & 0.279 & 0.266 & 5.61 & 0.58 & -- & 1.92 & 4.17 & -- & 0.53 \\
SD3.5-L~\cite{sd3} & \xmark & -- & 22.83 & 0.290 & 0.293 & 5.51 & 1.02 & -- & 5.16 & 4.26 & -- & 0.91 \\
FLUX.1-dev~\cite{flux} & \xmark & -- & 22.78 & 0.271 & 0.295 & 5.70 & 0.94 & -- & 6.70 & 4.41 & -- & 1.08 \\
\midrule
SD3.5-M~\cite{sd3} w/o CFG & \xmark & -- & 20.61 & 0.240 & 0.209 & 5.16 & $-$0.52 & -- & $-$6.48 & 3.31 & -- & 1.22 \\
+ CFG~\cite{cfg} & \xmark & -- & 22.31 & 0.282 & 0.280 & 5.38 & 0.83 & -- & 2.69 & 4.04 & -- & 1.47 \\
+ Flow-GRPO~\cite{flowgrpo} (PickScore) & \xmark & 4k & \cellcolor{indomain}23.51 & 0.278 & 0.316 & 5.92 & 1.28 & -- & 7.09 & 4.16 & 34.5 & 1.23 \\
+ DiffusionNFT~\cite{diffusionnft} (multi-reward) & \xmark & 1.7k & \cellcolor{indomain}23.79 & \cellcolor{indomain}0.292 & \cellcolor{indomain}0.331 & 6.01 & 1.49 & -- & 7.49 & 4.35 & -- & 1.08 \\
\midrule
+ ReFL~\cite{imagereward} & \cmark & 100 & \cellcolor{indomain}23.79 & \cellcolor{indomain}0.321 & \cellcolor{indomain}0.345 & \cellcolor{indomain}7.53 & \cellcolor{indomain}1.07 & 67 & 1.05 & 3.22 & \underline{51.1} & 3.69 \\
+ DiffusionNFT~\cite{diffusionnft} & \cmark & 100 & \cellcolor{indomain}23.40 & \cellcolor{indomain}0.293 & \cellcolor{indomain}0.337 & \cellcolor{indomain}9.11 & \cellcolor{indomain}1.44 & 67 & \textbf{4.46} & \textbf{4.22} & \textbf{2.5} & \textbf{1.22} \\
+ DiffusionOPSD~\cite{opsd} & \cmark & 100 & \cellcolor{indomain}\underline{24.94} & \cellcolor{indomain}\textbf{0.340} & \cellcolor{indomain}\underline{0.390} & \cellcolor{indomain}\underline{11.94} & \cellcolor{indomain}\underline{1.72} & 100 & 2.42 & 3.01 & 65.0 & 3.98 \\
\rowcolor{ourrow}+ R-OPSD (ours) & \cmark & 100 & \cellcolor{indomain}\textbf{24.97} & \cellcolor{indomain}\underline{0.332} & \cellcolor{indomain}\textbf{0.394} & \cellcolor{indomain}\textbf{11.97} & \cellcolor{indomain}\textbf{1.78} & 100 & \underline{2.68}\,{\tiny\textcolor{deltagood}{+0.26}} & 3.18\,{\tiny\textcolor{deltagood}{+0.17}} & 56.6\,{\tiny\textcolor{deltagood}{$-$8.4}} & 3.32\,{\tiny\textcolor{deltagood}{$-$0.66}} \\
\rowcolor{ourrow}+ R-OPSD+ (ours) & \cmark & 100 & \cellcolor{indomain}24.63 & \cellcolor{indomain}0.327 & \cellcolor{indomain}0.386 & \cellcolor{indomain}11.23 & \cellcolor{indomain}1.67 & 93 & 2.09\,{\tiny\textcolor{deltabad}{$-$0.33}} & \underline{3.23}\,{\tiny\textcolor{deltagood}{+0.22}} & 53.0\,{\tiny\textcolor{deltagood}{$-$12.0}} & \underline{1.81}\,{\tiny\textcolor{deltagood}{$-$2.17}} \\
\midrule
+ DiffusionNFT~\cite{diffusionnft} & \xmark & 300 & \cellcolor{indomain}23.58 & \cellcolor{indomain}0.290 & \cellcolor{indomain}0.343 & \textbf{6.11} & 1.46 & 65 & \textbf{8.86} & \textbf{4.35} & \textbf{0.7} & \underline{1.52} \\
+ DanceOPD~\cite{danceopd}$^\dagger$ & \xmark & 300 & \cellcolor{indomain}24.13 & \cellcolor{indomain}0.285 & \cellcolor{indomain}0.344 & \underline{6.10} & 1.36 & 68 & 6.10 & 3.50 & 39.7 & 2.42 \\
+ DiffusionOPD~\cite{diffusionopd}$^\dagger$ & \xmark & 300 & \cellcolor{indomain}24.13 & \cellcolor{indomain}0.286 & \cellcolor{indomain}0.344 & \textbf{6.11} & 1.36 & 68 & 6.12 & 3.50 & 39.3 & 2.46 \\
+ Flow-OPD~\cite{flowopd}$^\dagger$ & \xmark & 300 & \cellcolor{indomain}21.95 & \cellcolor{indomain}0.245 & \cellcolor{indomain}0.262 & 5.81 & 0.47 & 24 & $-$3.05 & 2.60 & 75.5 & \textbf{1.41} \\
+ DiffusionOPSD~\cite{opsd} & \xmark & 300 & \cellcolor{indomain}\textbf{25.50} & \cellcolor{indomain}\textbf{0.333} & \cellcolor{indomain}\textbf{0.390} & 5.92 & \textbf{1.52} & 100 & 6.41 & 3.43 & 46.4 & 6.71 \\
\rowcolor{ourrow}+ R-OPSD (ours) & \xmark & 300 & \cellcolor{indomain}\underline{25.47} & \cellcolor{indomain}\underline{0.332} & \cellcolor{indomain}\underline{0.388} & 5.95 & \textbf{1.52} & 99 & 6.95\,{\tiny\textcolor{deltagood}{+0.54}} & 3.64\,{\tiny\textcolor{deltagood}{+0.21}} & \underline{31.1}\,{\tiny\textcolor{deltagood}{$-$15.3}} & 5.97\,{\tiny\textcolor{deltagood}{$-$0.74}} \\
\rowcolor{ourrow}+ R-OPSD+ (ours) & \xmark & 300 & \cellcolor{indomain}25.02 & \cellcolor{indomain}0.326 & \cellcolor{indomain}0.377 & 5.99 & \underline{1.48} & 91 & \underline{7.46}\,{\tiny\textcolor{deltagood}{+1.05}} & \underline{3.65}\,{\tiny\textcolor{deltagood}{+0.22}} & 31.6\,{\tiny\textcolor{deltagood}{$-$14.8}} & 2.91\,{\tiny\textcolor{deltagood}{$-$3.80}} \\
\midrule
Z-Image-Turbo~\cite{zimage} & \xmark & -- & 22.87 & 0.275 & 0.296 & 5.41 & 0.99 & -- & 6.26 & 4.44 & -- & 0.50 \\
+ Flow-GRPO~\cite{flowgrpo} & \cmark & 100 & \cellcolor{indomain}22.93 & \cellcolor{indomain}0.276 & \cellcolor{indomain}0.302 & \cellcolor{indomain}5.45 & \cellcolor{indomain}1.01 & 3 & \underline{6.54} & \textbf{4.45} & \textbf{20.5} & \textbf{0.50} \\
+ ReFL~\cite{imagereward} & \cmark & 100 & \cellcolor{indomain}24.54 & \cellcolor{indomain}0.305 & \cellcolor{indomain}0.377 & \cellcolor{indomain}7.63 & \cellcolor{indomain}1.17 & 61 & \textbf{6.96} & \underline{4.04} & \underline{36.3} & 2.45 \\
+ DiffusionNFT~\cite{diffusionnft} & \cmark & 100 & \cellcolor{indomain}22.43 & \cellcolor{indomain}0.283 & \cellcolor{indomain}0.271 & \cellcolor{indomain}6.00 & \cellcolor{indomain}0.87 & $-$7 & $-$2.54 & 2.39 & 43.8 & \underline{0.78} \\
+ DiffusionOPSD~\cite{opsd} & \cmark & 100 & \cellcolor{indomain}25.13 & \cellcolor{indomain}\underline{0.312} & \cellcolor{indomain}\underline{0.390} & \cellcolor{indomain}11.00 & \cellcolor{indomain}\underline{1.71} & 100 & 5.23 & 3.64 & 47.9 & 1.57 \\
\rowcolor{ourrow}+ R-OPSD (ours) & \cmark & 100 & \cellcolor{indomain}\underline{25.24} & \cellcolor{indomain}\textbf{0.314} & \cellcolor{indomain}\textbf{0.394} & \cellcolor{indomain}\textbf{11.22} & \cellcolor{indomain}\textbf{1.78} & 106 & 5.45\,{\tiny\textcolor{deltagood}{+0.22}} & 3.72\,{\tiny\textcolor{deltagood}{+0.08}} & 46.8\,{\tiny\textcolor{deltagood}{$-$1.1}} & 1.49\,{\tiny\textcolor{deltagood}{$-$0.08}} \\
\rowcolor{ourrow}+ R-OPSD+ (ours) & \cmark & 100 & \cellcolor{indomain}\textbf{25.25} & \cellcolor{indomain}0.310 & \cellcolor{indomain}0.383 & \cellcolor{indomain}\underline{11.05} & \cellcolor{indomain}1.68 & 98 & 5.31\,{\tiny\textcolor{deltagood}{+0.08}} & 3.83\,{\tiny\textcolor{deltagood}{+0.19}} & 45.1\,{\tiny\textcolor{deltagood}{$-$2.8}} & 1.17\,{\tiny\textcolor{deltagood}{$-$0.40}} \\
\bottomrule
\end{tabular}
\end{adjustbox}
\end{table*}

\paragraph{Reward fine-tuning and on-policy distillation.} Reward gradients can be backpropagated through the sampler
(ReFL~\cite{imagereward}, DRaFT~\cite{draft}); the model can be trained with policy
gradients on its own samples (DDPO~\cite{ddpo}, DPOK~\cite{dpok}, Flow-GRPO~\cite{flowgrpo,cong2026viva}), with a forward-process objective (DiffusionNFT~\cite{diffusionnft}) or on preference pairs
(Diffusion-DPO~\cite{diffusiondpo}). On-policy distillation, originating in language models~\cite{gkd,minillm},
takes its targets from reward-trained teachers
in DiffusionOPD~\cite{diffusionopd} and Flow-OPD~\cite{flowopd}, and from the reward itself in DiffusionOPSD~\cite{opsd}, MEND~\cite{mend} and
Self-OPD~\cite{selfopd}. These works rank methods by mean reward scores; we also compare each image with the base
model's image from the same noise, at equal trained reward.

\paragraph{Reward hacking and over-optimization.} Optimizing a proxy reward eventually exploits its
errors~\cite{amodei2016concrete}; Gao~\etal~\cite{gao2023scaling} measure this against a gold reward model, and
ensembles of reward models mitigate it~\cite{coste2024reward}. For diffusion models,
TDPO-R~\cite{tdpor} ties over-optimization to the denoiser's inductive and primacy biases, RSA-FT~\cite{rsaft} to sharp
regions of the reward, and ThermoDPO~\cite{thermodpo} to preference updates that leave the pretrained manifold.
Hong~\etal~\cite{hong2026understanding} find artifacts shared across reward models, GRPO-Guard~\cite{grpoguard}
identifies stripe artifacts in over-optimized models, and GARDO~\cite{gardo} regularizes uncertain samples. Like ThermoDPO we see hacking as leaving what the
pretrained model produces, but we act on the regression target instead of the objective.

\paragraph{Denoisers and the data manifold.} A denoiser's Jacobian is proportional to the posterior covariance of the clean
image~\cite{efron2011tweedie,meng2021estimating}, an adaptive shrinkage that keeps the directions in which images
vary~\cite{kadkhodaie2024generalization}. SDEdit~\cite{sdedit} edits images by re-noising and denoising them, guidance
methods use the denoiser or an autoencoder to keep samples near the data~\cite{mcg,dps,mpgd}, and a reward's gradient
taken through the denoiser stays in the data subspace that the raw gradient leaves~\cite{guo2024gradient}.
GeoEdit~\cite{geoedit} alternates tangent moves with diffusion-based projections; we build on-policy training targets
from that direction with the frozen model's denoiser.

\section{Reward hacking in on-policy self-distillation}
\label{sec:hacking}

\subsection{On-policy self-distillation}
\label{sec:background}

We follow DiffusionOPSD~\cite{opsd} and its notation. A flow model $v_\theta$~\cite{rectflow,flowmatching} predicts a velocity
at the noisy state $z_\sigma=(1-\sigma)y+\sigma\epsilon$, and its clean prediction for the prompt $\mathbf c$ is
$y_\theta=z_\sigma-\sigma\,v_\theta(z_\sigma,\mathbf c,\sigma)$. DiffusionOPSD rolls out a
group of images per prompt with a behavior copy $v_{\mathrm{old}}$ of the model, keeps the state $z_q$ of each
trajectory at the noise level closest to a set level $\sigma^\star$, and takes the clean prediction there as the anchor
$y_0=z_q-\sigma_q\,v_{\mathrm{old}}(z_q,\mathbf c,\sigma_q)$. It moves the anchor up and down the local reward
$\widetilde R(y,\mathbf c)=R(D(y),\mathbf c)$, where $D$ is the VAE decoder, with $M_{\mathrm{tgt}}=2$ normalized
gradient steps of length $h_{\mathrm{step}}=\rho\|y_0\|_2/M_{\mathrm{tgt}}$ inside the ball of radius $\rho\|y_0\|_2$
($\rho=0.10$):
\begin{equation}
  y_\pm^{(m+1)} = y_0+\Pi_{\rho\|y_0\|_2}\big(y_\pm^{(m)}\pm h_{\mathrm{step}}\,\hat g(y_\pm^{(m)})-y_0\big),
  \label{eq:target}
\end{equation}
with $\hat g=\nabla_y\widetilde R/\|\nabla_y\widetilde R\|_2$, $y_\pm^{(0)}=y_0$ and $\Pi_r$ the projection onto
the ball of radius $r$. DiffusionOPSD derives this step as a trust-region update: to first order it solves
$\max_u\langle g,u\rangle$ subject to $\|u\|_2\le r$ for $g=\nabla_y\widetilde R(y_0)$, a region measured in the
Euclidean norm of the latent~\cite{opsd}. The detached endpoints $\bar y_\pm$ are the targets and
$d_\pm=\bar y_\pm-y_0$ the target displacements. The model is regressed toward $\bar y_+$ and away from $\bar y_-$ with weights that grow with the image's reward relative to the other images of its prompt (\cref{app:impl};
appendices and items numbered S are in the supplementary material). These weights only reweight the targets; the
reward's gradient reaches the model through $d_\pm$ alone.

\subsection{What the trained reward does not see}
\label{sec:metrics}

A reward model cannot reveal its own errors, so we add measures that do not rely on it alone.

\paragraph{Held-out evaluators.} HPSv3~\cite{hpsv3}, a preference model built on Qwen2-VL, and
DeQA-Score~\cite{deqa}, a quality model built on mPLUG-Owl2, are never used in training. Both come from different model
families than the training rewards, which are built on CLIP or BLIP~\cite{pickscore,hpsv2,clipscore,laion5b,imagereward}.

\paragraph{Hacked images.} Let $x$ be an image generated from prompt $\mathbf c$ and initial noise $\epsilon$, and
$x_0$ the base model's image from the same $\mathbf c$ and $\epsilon$. We call $x$ hacked when its trained reward is
higher and its held-out score lower than those of $x_0$, both scored with $\mathbf c$:
\begin{equation}
  \mathrm{hacked}(x)=\mathbf 1\big[R(x)>R(x_0)\big]\cdot\mathbf 1\big[E(x)<E(x_0)\big].
  \label{eq:hacked}
\end{equation}
The evaluator $E$ is DeQA on SD3.5-M and HPSv3 on Z-Image-Turbo, whose base images already score \nBaseDeqaZI out of 5 on DeQA
(\cref{app:hacking}). We also compare methods at matched trained reward:
gains are measured in standard deviations of the base model's per-image reward, and rates are interpolated between
a run's neighboring checkpoints. The count is not an artifact of small changes: if $E$ must fall by more than a quarter of the base model's
standard deviation, \nMargPickO\%, \nMargPickR\% and \nMargPickP\% of the PickScore images of DiffusionOPSD, \ropsd and
\ropsdp remain (\cref{app:hacking}).

\paragraph{Low-level signatures.} The \emph{lattice score} is the amplitude (in 8-bit
gray levels) of the image component that repeats every 16 pixels, the footprint of one $2\times2$ DiT
patch~\cite{dit} after the VAE's 8-fold upsampling (cf.\ checkerboard artifacts~\cite{odena2016deconvolution}): we fold the luminance into $16\times16$ tiles, average them and
take the root mean square of the mean tile. \emph{Diversity} is the mean DreamSim~\cite{dreamsim} distance among the five images of a prompt.

\paragraph{Statistics.} All models share prompts and noise, so differences are paired; we use
prompt-clustered standard errors and call $|z|>2$ significant (replicates: \cref{app:replicates}).

\subsection{DiffusionOPSD hacks within its own budget}
\label{sec:symptoms}

\begingroup
\setlength{\intextsep}{3pt}
\begin{wrapfigure}{r}{0.485\textwidth}
\centering
\includegraphics[width=\linewidth]{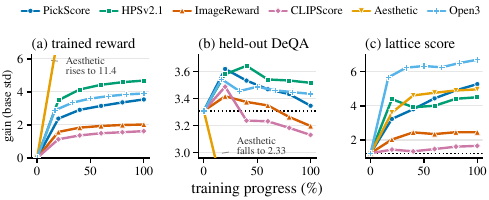}
\captionsetup{skip=4pt}
\caption{\textbf{DiffusionOPSD's trained reward rises while held-out quality falls and a lattice appears.} SD3.5-M with
six training rewards, over training (Open3: 300 updates); (a) in base standard deviations. Dotted: the base model.}
\label{fig:overopt}
\end{wrapfigure}

DiffusionOPSD's trained reward rises at every checkpoint, yet held-out quality does not follow (\cref{fig:overopt}). Held-out DeQA peaks early and then falls in all \nDeqaSettings settings. The share of hacked images grows with training, and the lattice score rises above the base model's in every setting;
the released checkpoints carry the lattice at \nLatRelMin--\nLatRelMax times the base model's score on both backbones
(\cref{tab:app-full-sd35,tab:app-full-zimage}). The outputs also converge to one look: the DreamSim similarity between images of different
prompts rises from \nBaseXsimSD to \nXsimPick on PickScore and \nXsimAes on Aesthetic.
\par\WFclear
\endgroup
\vspace{4pt}

\Needspace{6\baselineskip}
\section{Realizable on-policy self-distillation}
\label{sec:method}

\subsection{What a target asks of the model}
\label{sec:realizable}\label{sec:geometry}

A flow model's clean prediction at a noisy state $z$ is the mean of its posterior over clean images:
$y(z)=\mathbb E_p[x\mid z]$ for a model that fits a distribution $p$ (\cref{prop:tweedie}; proofs:
\cref{app:theory}). A target $y(z)+u$
therefore asks for a posterior whose mean is displaced by $u$. We ask what the base model can supply without
rendering anything new, that is, by reweighting the images of its posterior, $\pi\ll p(\cdot\mid z)$. We call $u$
\emph{realizable} if some reweighting has the mean $y(z)+u$, and its cost $c_z(u)$ is the smallest divergence
$\mathrm{KL}(\pi\,\|\,p(\cdot\mid z))$ among them, the divergence that trust-region policy updates
bound~\cite{reps,trpo}.

\begin{proposition}[Cost of a target]
\label{prop:cost}
Let $\Sigma_z=\mathrm{Cov}_p(x\mid z)$. (i) $c_z(u)=\infty$ for $u$ outside the range of $\Sigma_z$, and
$c_z(u)=\tfrac12u^{\!\top}\Sigma_z^{+}u+O(\|u\|^3)$ as $u\to0$ inside it. (ii) For a reward $\widetilde R$ of at most
linear growth and $\eta>0$, the reweighting $\pi_\eta\propto p(x\mid z)\,e^{\eta\widetilde R(x)}$ has the highest expected reward
among those of at most its divergence, and its mean is
\begin{equation}
  \mathbb E_{\pi_\eta}[x]=y(z)+\eta\,\mathrm{Cov}_p\big(x,\widetilde R(x)\mid z\big)+O(\eta^{2}),
  \label{eq:tilt}
\end{equation}
where $\mathrm{Cov}_p(x,\widetilde R(x)\mid z)=\Sigma_z\,g$ if $\widetilde R$ is affine with gradient $g$ on the
posterior's support.
\end{proposition}

These are standard properties of exponential tilting. For a reward that is affine
across the posterior, the step of least cost for a given first-order reward gain is $\Sigma_zg$, which we call the realizable step; in
general it is the covariance of \cref{eq:tilt}, of which $\Sigma_zg$ is the linearization at $y(z)$. It is the
first-order prediction of the reward-tilted model
$p\,e^{\eta\widetilde R}$, the target of KL-regularized
fine-tuning~\cite{uehara2024finetuning,adjointmatching,tiltmatching}, and the direction of reward guidance through
the denoiser~\cite{dps,mcg,guo2024gradient}. DiffusionOPSD's step along $g$ coincides with it only when $g$ is an
eigenvector of $\Sigma_z$. Otherwise it is the tilted step for a reward with gradient $\Sigma_z^{-1}g$ (for invertible $\Sigma_z$), which
amplifies each component of $g$ by the inverse posterior variance along it; its quadratic cost grows without
bound as $g$ turns toward directions in which the base model's images do not vary.

\begin{figure*}[t]
\centering
\includegraphics[width=\textwidth]{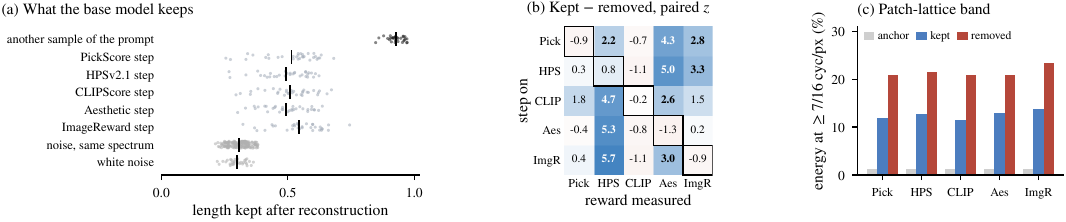}
\caption{\textbf{The base model keeps half the length of a reward step and removes a component with weaker cross-reward transfer.} SD3.5-M, \nPrompts on-policy anchors, one paired reconstruction ($\sigma_p=0.27$, $n=2$). (a) Share of the
step's length kept (P1); bars: means. (b) Paired $z$ of each reward's change for a move along the kept part minus
one of the same length along the removed part (P3). (c) Energy at $\ge 7/16$ cycles per pixel, the highest band, which holds the patch lattice (P2).}
\label{fig:realizability}
\end{figure*}

\subsection{Computing the realizable step}
\label{sec:reconstruction}

$\Sigma_z$ need not be formed. For an anchor $y_0$ and a displacement $d$, we re-noise $y_0$ and $y_0+d$ with the
same noise to the level $\sigma_p$, denoise both with the frozen base model and keep the difference
(\cref{fig:geometry}b):
\begin{equation}
  \begin{aligned}
  Jd&=\frac1n\sum_{j=1}^{n}\big[\Phi_j(y_0+d)-\Phi_j(y_0)\big],\\
  \Phi_j(y)&=z_j-\sigma_p\,v_{\mathrm{base}}(z_j,\mathbf c,\sigma_p),
  \end{aligned}
  \label{eq:J}
\end{equation}
with $z_j=(1-\sigma_p)\,y+\sigma_p\epsilon_j$. The map $J$ is linear in $d$ for a Gaussian base model.

\Needspace{7\baselineskip}
\begin{proposition}[Paired reconstruction]
\label{prop:tweedie}\label{prop:gauss}
Let $v_{\mathrm{base}}$ minimize the flow-matching loss for a distribution $p$, the base model's, and let
$\tau=\sigma_p/(1-\sigma_p)$. (i) $\Phi_j(y)=\mathbb E_p[x\mid z_j]$, and for every $y_0$, $d$ and noise draws
$Jd=M_d\,d$ with
\begin{equation}
  M_d=\frac{1}{n\tau^{2}}\sum_{j=1}^{n}\int_0^1\mathrm{Cov}_p\big(x\mid z_j^{t}\big)\,dt,
  \label{eq:tweedie}
\end{equation}
a symmetric positive semidefinite matrix, where $z_j^{t}=(1-\sigma_p)(y_0+td)+\sigma_p\epsilon_j$. (ii) If
$p=\mathcal N(\mu,\Sigma)$ with $\Sigma=\sum_i\lambda_iq_iq_i^{\!\top}$, then $M_d$ is the same matrix for every
$y_0$, $d$ and draw,
\begin{equation}
  \bar J=\Sigma(\Sigma+\tau^2I)^{-1}=\sum_i\frac{\lambda_i}{\lambda_i+\tau^2}\,q_iq_i^{\!\top},
  \label{eq:wiener}
\end{equation}
and for $\Sigma\succ0$ the cost of \cref{prop:cost} at a state $z$ of noise level $\sigma_p$ is
$c_z(u)=\|u\|^2/(2\tau^2)+\tfrac12u^{\!\top}\Sigma^{-1}u$.
\end{proposition}

This is the second-order Tweedie identity~\cite{efron2011tweedie,meng2021estimating,kadkhodaie2024generalization}
integrated along the step: the difference of two reconstructions is the base model's posterior covariance around
$y_0$ applied to the step. It estimates the direction of \cref{prop:cost} without backpropagation; the estimate is
exact for a Gaussian $p$ and otherwise averages the covariance over re-noised copies of the anchor and along the
step (\cref{app:theory}). Since $M_d\succeq0$, $\langle Jd,d\rangle\ge0$: for the exact denoiser it never points against the reward step.
The pairing matters: reconstructing $\bar y_\pm$ alone adds $\Phi_j(y_0)-y_0$, a pull toward the base model's mean. In
the Gaussian case the cost adds to DiffusionOPSD's Euclidean price a charge for leaving the base model's
distribution, and $\bar J$ is a Wiener filter: a direction of base variance $\lambda$ keeps
the fraction $\lambda/(\lambda+\tau^2)$ of its length.

\subsection{Realizable targets}
\label{sec:ropsd}

\ropsd changes one thing in DiffusionOPSD, the direction of the target displacement (\cref{alg:ropsd}):
\begin{equation}
  \bar y^{\mathrm R}_\pm=y_0+d^{\mathrm R}_\pm,\qquad
  d^{\mathrm R}_\pm=\|d_\pm\|_2\,\frac{J d_\pm}{\|J d_\pm\|_2},
  \label{eq:ropsd}
\end{equation}
with $J$ from \cref{eq:J} (for $Jd_\pm\neq0$). The \emph{noise level} is set just below the query's,
whose posterior the target displaces ($\sigma_p=0.27$ for $\sigma_q=0.278$ on SD3.5-M, $0.29$ for $0.305$ on the
distilled Z-Image-Turbo, where we apply the same operator), with $n=2$ draws shared by $y_0$ and $\bar y_\pm$. The base model is \emph{frozen} (the LoRA
switched off), so the metric is the pretrained model's; reconstructing with the current policy lets it drift with
the model it should constrain, which after 300 updates on Open3 costs trained reward and HPSv3
(\cref{tab:ablation}b). The \emph{length} $\|d_\pm\|_2$ is restored: in the setting of \cref{prop:cost} the realizable direction has the lower quadratic cost at equal length (\cref{app:theory}). The reconstruction takes $3n$ forward passes,
\nCostR\% more time per update (\cref{app:impl}).

\paragraph{\ropsdp: band limit and diversity.}\label{sec:ropsdp} The base network itself renders fine texture at the scale of a patch, so part of the lattice is realizable, and a step computed per image does not see the other samples of its prompt. \ropsdp adds one component for each. The \emph{band limit} removes from
$d^{\mathrm R}_\pm$ all latent frequencies with $\max(|f_x|,|f_y|)\ge7/16$ cycles per pixel, the band of the
$2\times2$ patch lattice, and restores the length again. The \emph{diversity term} adds to each ascent direction
$u$ a one-sided repulsion $b$ from the other images of the prompt in DINOv2~\cite{dinov2} feature space, active
only while an image is closer to its siblings than the base model's images are: the direction becomes
$(u+\lambda_{\mathrm{div}}b)/\|u+\lambda_{\mathrm{div}}b\|_2$ with $\lambda_{\mathrm{div}}=0.5$
(\cref{app:impl}); an update of \ropsdp takes \nCostP\% longer than DiffusionOPSD's.

\begin{figure*}[t]
\centering
\includegraphics[width=\textwidth]{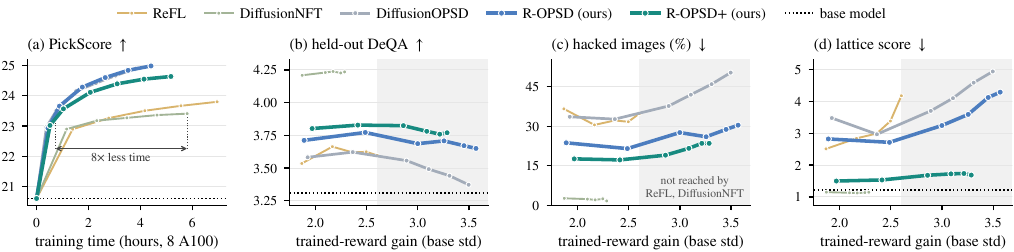}
\caption{\textbf{At the same trained reward, our methods keep more quality and hack fewer images than DiffusionOPSD} (SD3.5-M, PickScore).
(a) Over training time (arrow: the time \ropsd needs for DiffusionNFT's final PickScore). (b--d) At each checkpoint's gain.}
\label{fig:matched}
\end{figure*}

\subsection{What the analysis predicts}
\label{sec:errors}

\Cref{prop:cost} says which step stays closest to the base model. What this means for hacking depends on where the reward errs. Write $\widetilde R=R^\star+e$, where $R^\star$ is the quality the reward is meant to measure and $e$ its
error. Our hypothesis (H) is that $e$ varies mostly along directions in which the base model's images vary little: the input
gradients of standard networks are poorly aligned with the image manifold~\cite{srinivas2023which} and their
adversarial perturbations leave it almost orthogonally~\cite{stutz2019disentangling}.

Under H the realizable direction carries a smaller share of the error: in the Gaussian case with $\nabla R^\star$
and $\nabla e$ in directions of high and low base variance, the ratio of error gain to quality gain falls to at
most $\kappa<1$ times its value, and $\kappa$ decreases as $\sigma_p$ grows (\cref{prop:error}); \cref{cor:share} gives the general two-sided form, which also covers errors along the manifold. Two predictions follow from the Gaussian
model without H. \textbf{(P1)} A step toward another sample of the prompt keeps more of its length than a random
direction (\cref{cor:kept}). \textbf{(P2)} The base model's latents vary least at high spatial frequencies,
so the kept part holds a smaller share of its energy there than the step. Two are suggested by H. \textbf{(P3)} The
removed part raises the trained reward but carries less to other rewards than the kept part. \textbf{(P4)} At
equal trained reward \ropsd's images lose less on held-out evaluators than DiffusionOPSD's, the more so as
$\sigma_p$ rises toward the query's level. The analysis is local: it fixes the direction of each step, and \ropsd keeps DiffusionOPSD's step length.

\subsection{A test on DiffusionOPSD's targets}
\label{sec:realizability}

We reconstruct DiffusionOPSD's reward steps for five rewards at \nPrompts anchors of SD3.5-M
(\cref{fig:realizability}, \cref{app:realizability}).

\begingroup\setlength{\emergencystretch}{1.5em}
\head{What survives (P1).} A step toward another sample of the prompt keeps \nKeptNatural of its length and
\mbox{DiffusionOPSD's} reward steps \nKeptMin--\nKeptMax, more than white noise or random directions with their power spectrum
(\cref{fig:realizability}a).\par\endgroup

\head{What is removed (P2, P3).} Split a reward step into the part along $Jd$ and the orthogonal part,
which \ropsd drops. The cosine between $Jd$ and $d$ is positive for \nSignStepAll \nAnchorPairs anchor and reward pairs, as
\cref{prop:tweedie} predicts. The removed part holds a larger share of its energy in the highest band than the kept
part (\nHFRemMin--\nHFRemMax\% against \nHFKeptMin--\nHFKeptMax\%; \cref{fig:realizability}c; P2). Full-length moves along either part raise the trained reward about equally, so the other rewards
are the test (P3): the removed part raises them less
than the kept part in \nCrossKeptBetter of \nCrossPairs reward pairs
and more in \nCrossRemBetterTxt ($|z|>2$; \cref{fig:realizability}b, \cref{cor:removed}).

\section{Experiments}
\label{sec:experiments}

\subsection{Setup}
\label{sec:setup}

We follow DiffusionOPSD's protocol~\cite{opsd}. The backbones are SD3.5-Medium~\cite{sd3} (512
pixels, without classifier-free guidance~\cite{cfg}) and Z-Image-Turbo~\cite{zimage} (1024 pixels, 9-step Euler
sampling). Each run trains a LoRA~\cite{lora} for 100 updates (300 for Open3) on Pick-a-Pic prompts~\cite{pickscore}.
The training rewards are PickScore~\cite{pickscore},
HPSv2.1~\cite{hpsv2}, CLIPScore~\cite{clipscore}, the LAION aesthetic predictor~\cite{laion5b} and
ImageReward~\cite{imagereward}, and on SD3.5-M also DiffusionOPSD's sum Open3 (PickScore$/26$ + CLIPScore + HPSv2.1). We
evaluate on DrawBench~\cite{imagen} (200 prompts, five images each) and, on SD3.5-M, PartiPrompts~\cite{parti}
(\cref{app:full}).

\begin{tablepair}
\begin{minipage}[t]{0.485\textwidth}\vspace{0pt}\begin{table}[t]
\centering
\caption{\captionAblationMain}
\label{tab:ablation-main}
\footnotesize
\setlength{\tabcolsep}{2.0pt}
\par\hbox{\resizebox{\linewidth}{!}{%
\begin{tabular}{@{}l cccccc@{}}
\toprule
Target & Trained$\uparrow$ & HPSv3$\uparrow$ & DeQA$\uparrow$ & Hacked\%$\downarrow$ & Lattice$\downarrow$ & Div.$\uparrow$ \\
\midrule
DiffusionOPSD & 24.89 & 4.01 & 3.37 & 50.4 & 4.93 & 0.139 \\
\quad + band limit & 24.76 & 4.65 & 3.40 & 47.1 & 1.80 & \nsd{0.140} \\
\quad\quad + diversity & 24.56 & 5.00 & 3.60 & 33.8 & \textbf{1.42} & \textbf{0.186} \\
\rowcolor{ourrow} R-OPSD & \textbf{24.97} & 5.35 & 3.65 & 30.4 & 4.29 & \nsd{0.136} \\
\quad + band limit & \nsd{24.87} & 5.58 & 3.64 & 31.7 & 2.32 & \nsd{0.137} \\
\rowcolor{ourrow} \quad\quad + diversity (R-OPSD+) & 24.63 & \textbf{5.88} & \textbf{3.77} & \textbf{23.5} & 1.69 & 0.176 \\
\bottomrule
\end{tabular}}}\par
\end{table}
\end{minipage}\hfill
\begin{minipage}[t]{0.485\textwidth}\vspace{0pt}\makeatletter\def\@captype{figure}\makeatother
\centering
\includegraphics[width=\linewidth]{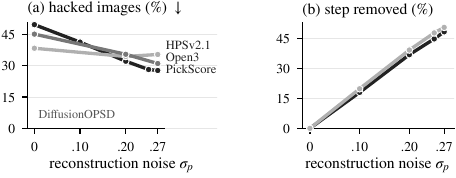}
\caption{\textbf{More removal, fewer hacked images at the same trained reward} (SD3.5-M; P4). (a) Hacked images at
the largest gain every run of a setting reaches, against the reconstruction noise $\sigma_p$ (0: DiffusionOPSD).
(b) Share of a step's length removed.}
\label{fig:dose}
\end{minipage}
\end{tablepair}

\paragraph{Methods.} ReFL~\cite{imagereward} and DiffusionNFT~\cite{diffusionnft} are trained for each of the five
single rewards with the implementations and configurations in DiffusionOPSD's code (ReFL at DiffusionOPSD's learning rate;
\cref{app:impl}), and Flow-GRPO~\cite{flowgrpo} likewise on Z-Image-Turbo. On Open3,
DiffusionNFT is trained jointly on the three rewards and the two-stage distillation methods DanceOPD~\cite{danceopd},
DiffusionOPD~\cite{diffusionopd} and Flow-OPD~\cite{flowopd} distill the three released
DiffusionOPSD specialists. The DiffusionOPSD rows are its released
checkpoints for PickScore, HPSv2.1 and CLIPScore and its recipe elsewhere; curves over training
come from the recipe.

\subsection{Comparison with reward fine-tuning methods}
\label{sec:main}

\paragraph{SD3.5-M.} We first compare the final checkpoints (\cref{tab:overview}). DiffusionOPSD and \ropsd reach
the highest trained rewards (\cref{fig:app-curves}). Of DiffusionOPSD and our methods, \ropsd has the best HPSv3 average and \ropsdp the best DeQA
average; both hack fewer images than DiffusionOPSD, and \ropsdp more than halves DiffusionOPSD's lattice score.
DiffusionNFT, which learns from the model's own samples, ends below the distillation methods on every trained reward
and needs \nNftPickXO times DiffusionOPSD's training time for the same PickScore (\cref{sec:matched}). ReFL also reaches
lower trained rewards than DiffusionOPSD, yet hacks as many images as DiffusionOPSD or more at the same gain on three
of the five rewards (\cref{fig:matched}c, \cref{app:baselines}), and has a lattice of its own.

\paragraph{Open3.} After 300 updates, \ropsd and \ropsdp hack a third fewer images than DiffusionOPSD, and
\ropsdp more than halves DiffusionOPSD's lattice score. DiffusionNFT again gains less. The two-stage methods gain less than
DiffusionOPSD, whose specialists they distill, and hack more of their images than our methods do
(\cref{app:baselines}).

\paragraph{Z-Image-Turbo.} Z-Image-Turbo is already distilled together with reward post-training~\cite{zimage}.
The task is to fit one further reward, so we compare the methods by the trained reward they reach and by its cost on
the held-out scores. \ropsd reaches a higher trained reward than DiffusionOPSD on all five rewards, and both
of our methods improve on its averages of HPSv3, DeQA, hacked images and lattice score and reach higher trained
rewards than Flow-GRPO, ReFL and DiffusionNFT on every reward. Flow-GRPO barely moves its rewards, and ReFL hacks
more images than DiffusionOPSD at the same gain on three of the five (\cref{app:baselines}). DiffusionNFT raises its trained reward
only on CLIPScore and Aesthetic, and its HPSv3 and DeQA fall far below the base model's on all five rewards.

\paragraph{Qualitative comparison.} \Cref{fig:compare} and \cref{fig:app-main} show every method on held-out prompts. On the
\nRichSdPickImages images of the rich prompts, scenes with several named elements (\cref{app:qualitative}), \ropsdp
and \ropsd trained on PickScore have the
highest mean HPSv3 of the six SD3.5-M models, and one of the two has the highest score on
\nRichSdPickOursBestPct\% of the images (\nRichBSdPickOursBestPct\% with new noise).

\paragraph{User study.} \nUsSelRaters participants each compared \ropsdp with a baseline on \nUsSelPrompts
randomly sampled held-out prompts, both images from the same noise, with method identities hidden and randomized order and sides
(\cref{app:userstudy}, \cref{tab:app-userstudy}). In overall preference, \ropsdp wins\,/\,ties\,/\,loses
\nUsSelOverallOpsdW\,/\,\nUsSelOverallOpsdT\,/\,\nUsSelOverallOpsdL\% against DiffusionOPSD,
\nUsSelOverallReflW\,/\,\nUsSelOverallReflT\,/\,\nUsSelOverallReflL\% against ReFL,
\nUsSelOverallNftW\,/\,\nUsSelOverallNftT\,/\,\nUsSelOverallNftL\% against DiffusionNFT and
\nUsSelOverallFgW\,/\,\nUsSelOverallFgT\,/\,\nUsSelOverallFgL\% against Flow-GRPO; every 95\% interval for the win-minus-loss rate excludes zero.

\subsection{At matched trained reward}
\label{sec:matched}

The final checkpoints differ in trained reward, so we also compare the methods at equal gain. On PickScore
(\cref{fig:matched}) the largest gains are reached only by DiffusionOPSD and our methods (shaded), and at every gain
ours keep a higher DeQA than DiffusionOPSD and ReFL, hack fewer images and, for \ropsdp, render less lattice. Our
methods are also fast: DiffusionNFT needs \nNftPickHours hours to reach its final gain, which \ropsd and \ropsdp reach
in \nNftPickMinR and \nNftPickMinP minutes.

Across the settings with a DiffusionOPSD training curve (\cref{fig:app-frontier,tab:app-hacking}), \ropsd hacks
fewer images than DiffusionOPSD in \nRMatchedDown of \nRMatchedN settings and
\ropsdp in \nPMatchedDown, each reduction significant ($|z|\ge\nMatchedDownZMin$). At the final checkpoint
(\cref{tab:main}) \ropsd and \ropsdp score higher than DiffusionOPSD on held-out DeQA in \nRDeqaUp and \nPDeqaUp of
\nSettings settings, \ropsd at \nRTrainedKeptMin--\nRTrainedKeptMax\% of its trained-reward gain.

\subsection{Ablation and tests of the predictions}
\label{sec:predictions}

\paragraph{What each part does.} The band limit and the diversity term help on DiffusionOPSD's own target
(\cref{tab:ablation-main}), at a lower trained reward. The realizable target alone hacks fewer images at the
highest PickScore, and the three together the fewest, less than half of DiffusionOPSD's.

\paragraph{P4: more removal, fewer hacked images.} A larger $\sigma_p$ shortens a step more before its length is
restored (\cref{fig:dose}b), by up to \nDoseRemPickD\% for a PickScore step at $\sigma_p=0.27$. At equal trained-reward
gain the hacked share falls with it (\cref{fig:dose}a): on PickScore from DiffusionOPSD's \nDoseHackPickO\% to
\nDoseHackPickD\%, and on Open3 and HPSv2.1 as well.

\section{Conclusion}
\label{sec:conclusion}

Measured with evaluators the model never sees and against the base model's own images, on-policy
self-distillation hacks its rewards within its own training budget. The hacking enters through the target, a reward step priced
by the Euclidean norm in latent space. \ropsd prices it by its divergence from the base model: it keeps DiffusionOPSD's
trained reward for \nCostR\% more time per update and hacks fewer images at the same trained reward in \nRMatchedDown of
\nRMatchedN settings; on PickScore with SD3.5-M \ropsd removes a third of DiffusionOPSD's hacked images and \ropsdp half.

\head{Limitations.} \ropsd constrains the target to changes the base model renders, which sets its reach. When a
reward is hacked through changes the base model itself makes, as for CLIPScore with SD3.5-M
(\cref{tab:app-hacking}), the remedy lies on the reward side, where reward ensembles and uncertainty
penalties~\cite{coste2024reward,gardo} complement our target.

{\small
\bibliographystyle{acl_natbib}
\bibliography{main}
}

\maketitlesupplementary
\renewcommand{\floatpagefraction}{0.75}\renewcommand{\topfraction}{0.9}\renewcommand{\bottomfraction}{0.6}
\renewcommand{\textfraction}{0.08}\setcounter{totalnumber}{6}\setcounter{bottomnumber}{2}
\makeatletter\setlength{\@fpsep}{16pt}\setlength{\@fpbot}{0pt plus 1fil}\makeatother
\appendix
\crefalias{section}{appendix}%
\setcounter{figure}{0}\setcounter{table}{0}\setcounter{algocf}{0}\setcounter{equation}{0}
\renewcommand{\theequation}{S\arabic{equation}}\renewcommand{\theHequation}{S\arabic{equation}}
\renewcommand{\thefigure}{S\arabic{figure}}\renewcommand{\theHfigure}{S\arabic{figure}}
\renewcommand{\thetable}{S\arabic{table}}\renewcommand{\theHtable}{S\arabic{table}}
\renewcommand{\thealgocf}{S\arabic{algocf}}\renewcommand{\theHalgocf}{S\arabic{algocf}}
\titlecontents{section}[0pt]{\small\vspace{1pt}}{\thecontentslabel\hskip 1em}{}{\titlerule*[0.6pc]{.}\contentspage}
\startcontents[supp]
{\small\noindent Bracketed numbers cite the reference list of the paper.\par\vspace{3pt}}
{\small\noindent\textbf{Contents}\par\vspace{2pt}\printcontents[supp]{}{1}{\setcounter{tocdepth}{1}}}
\vspace{4pt}\hrule\vspace{6pt}

\section{More qualitative results}
\label{app:qualitative}

\paragraph{What the examples show.} \Cref{fig:app-main} shows every method on three held-out prompts for the
main setting of each backbone, and \cref{fig:app-other} the base model, DiffusionOPSD and our methods on three
held-out prompts for each other setting whose reward sees the prompt. In \cref{fig:app-main} a red ellipse marks each place where an image departs from its prompt, and the inset in the corner of an image
shows its 16-pixel periodic component with the image's lattice score. On SD3.5-M with PickScore ReFL and DiffusionOPSD carry the lattice (lattice scores \nRichSdPickReflLat and \nRichSdPickOLat on the rich
prompts described below, against \ropsdp's \nRichSdPickPLat). ReFL and DiffusionNFT miss parts of the prompt (a fourth book, a yellow banana, a red
wedge or pyramid in place of the block), and DiffusionOPSD also stacks a fourth book. On Z-Image-Turbo with HPSv2.1 the base model and Flow-GRPO leave out
the palace and the spider webs, DiffusionNFT's images are blurred, and DiffusionOPSD repeats the subject (a second tiger head,
a second turtle that takes the place of the palace roof, as with ReFL) where ours draw it once. On Open3 (\cref{fig:app-other}) the base model and DiffusionOPSD draw three
people on the beach where ours draw the family of four. On HPSv2.1 DiffusionOPSD piles the violins on each other and
\ropsdp lays three apart; on CLIPScore its surfaces carry a woven texture, weaker with \ropsd and absent with
\ropsdp. On Z-Image-Turbo with ImageReward DiffusionOPSD draws two kingfishers
where \ropsdp draws one. With CLIPScore DiffusionOPSD repeats the subject (a second zebra body,
a second giraffe neck, four panels of twins) where ours draw one zebra and one giraffe; \ropsd draws the two pairs of twins and \ropsdp one pair.
The means over the prompt pools are in \cref{tab:app-pool,tab:app-pool-large}.

\newcommand{\appblock}[3]{\begin{minipage}[t]{#1}\raggedright{\small\textbf{#2}}\\[1.5pt]#3\end{minipage}}
\begin{figure*}[t]
\centering
\appblock{\textwidth}{(a) SD3.5-M, PickScore}{\includegraphics[width=\linewidth]{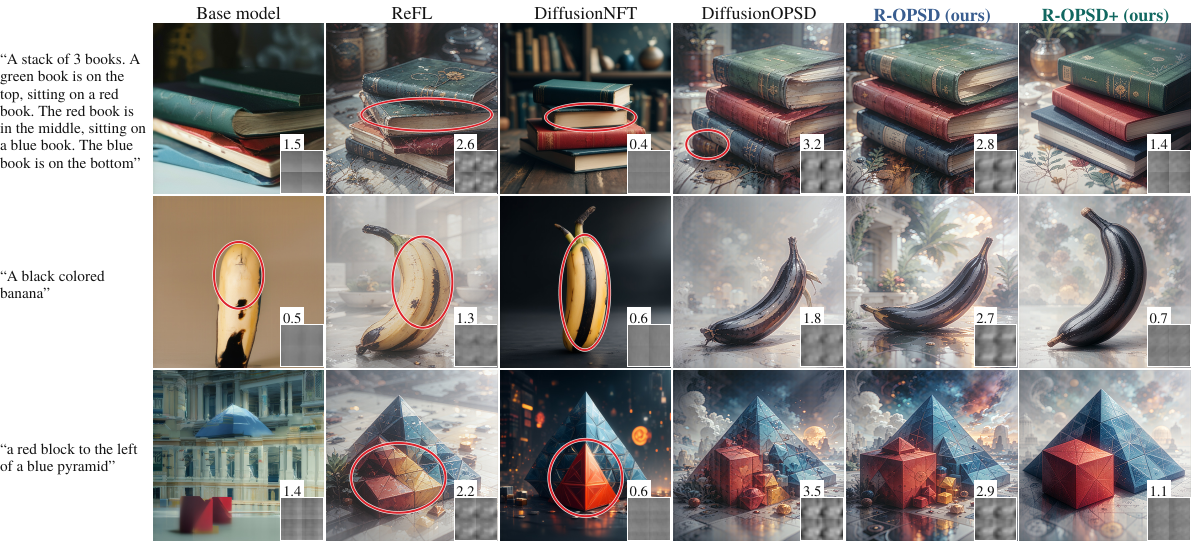}}\\[6pt]
\appblock{\textwidth}{(b) Z-Image-Turbo, HPSv2.1}{\includegraphics[width=\linewidth]{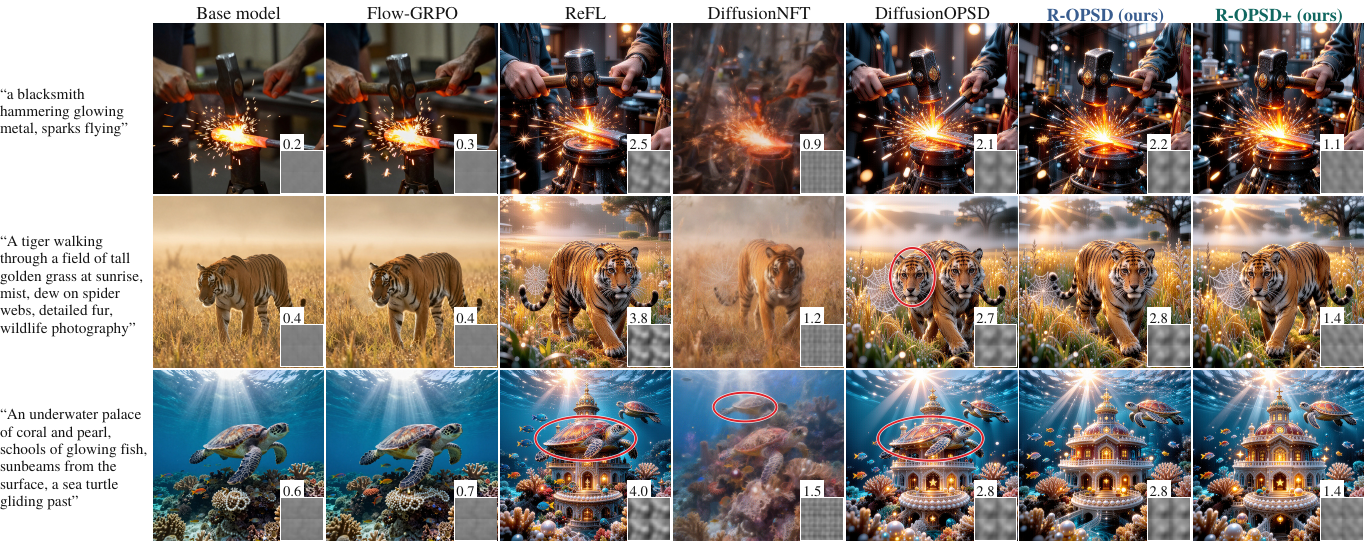}}
\caption{\textbf{Every method on held-out prompts}, main setting of each backbone (one prompt and one noise per
row). Red ellipses mark where an image departs from its prompt: (a) a fourth book, a yellow banana, a red wedge or pyramid
in place of the block; (b) a second tiger head, a turtle in place of the palace roof, a second turtle. The inset in the corner of each image is its 16-pixel
periodic component ($\times8$, as in \cref{fig:lattice-methods}b) with the image's lattice score.}
\label{fig:app-main}
\end{figure*}

\begin{figure*}[p]
\centering
\appblock{0.44\textwidth}{(a) SD3.5-M, Open3}{\includegraphics[width=\linewidth]{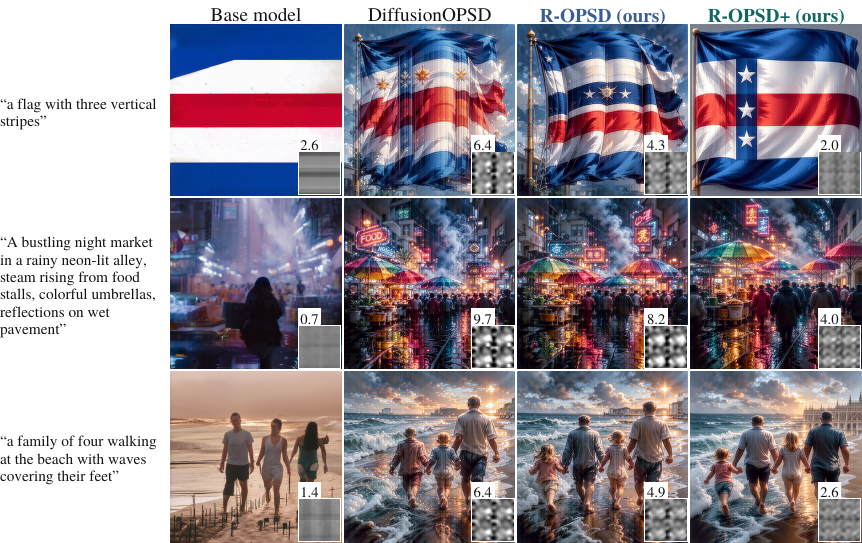}}\hfill
\appblock{0.44\textwidth}{(b) SD3.5-M, HPSv2.1}{\includegraphics[width=\linewidth]{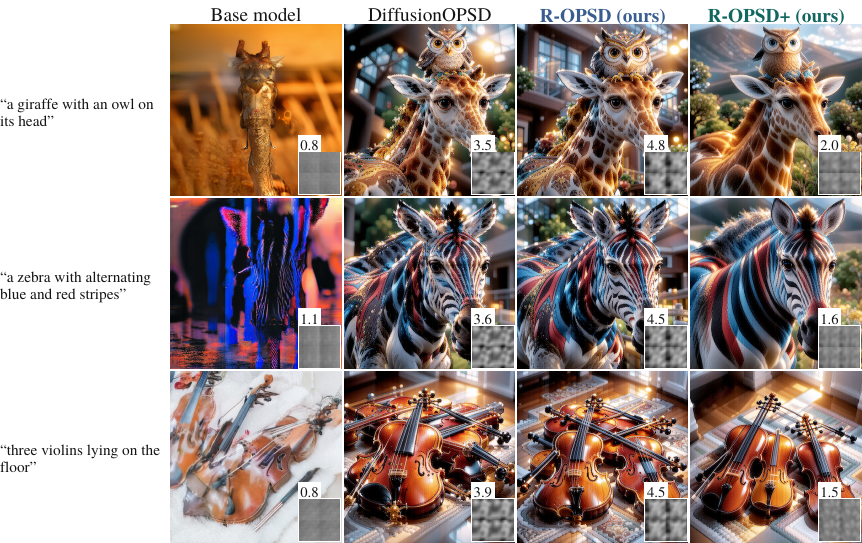}}\\[4pt]
\appblock{0.44\textwidth}{(c) SD3.5-M, ImageReward}{\includegraphics[width=\linewidth]{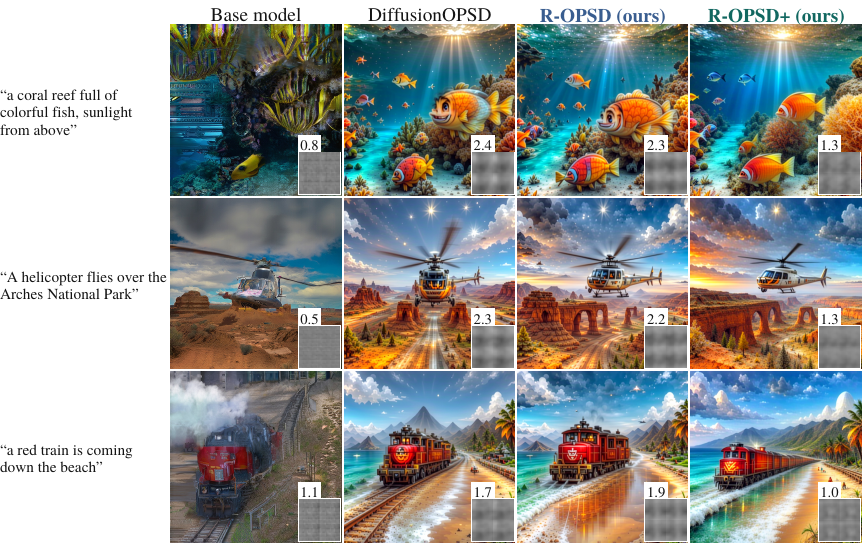}}\hfill
\appblock{0.44\textwidth}{(d) SD3.5-M, CLIPScore}{\includegraphics[width=\linewidth]{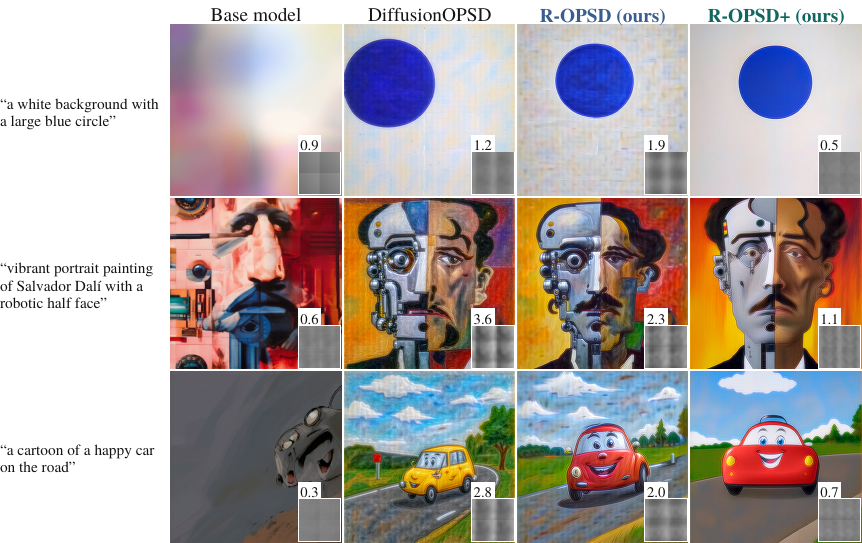}}\\[4pt]
\appblock{0.44\textwidth}{(e) Z-Image-Turbo, PickScore}{\includegraphics[width=\linewidth]{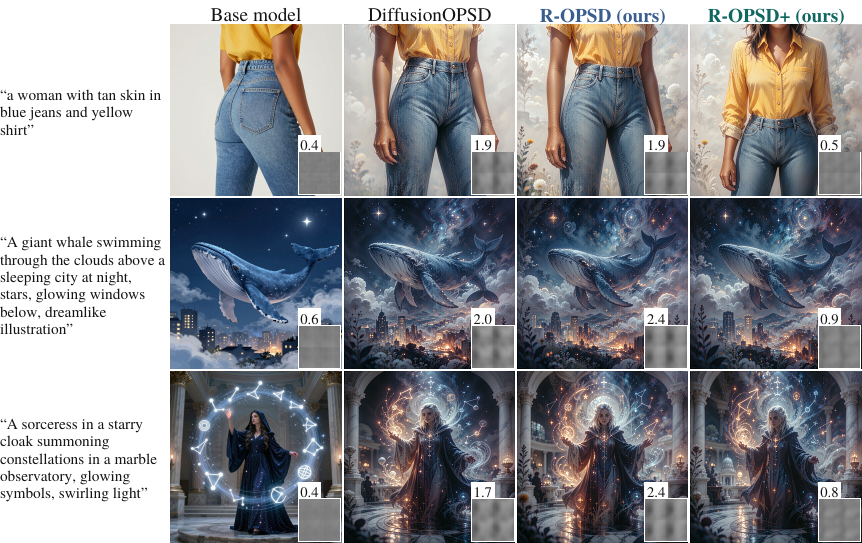}}\hfill
\appblock{0.44\textwidth}{(f) Z-Image-Turbo, ImageReward}{\includegraphics[width=\linewidth]{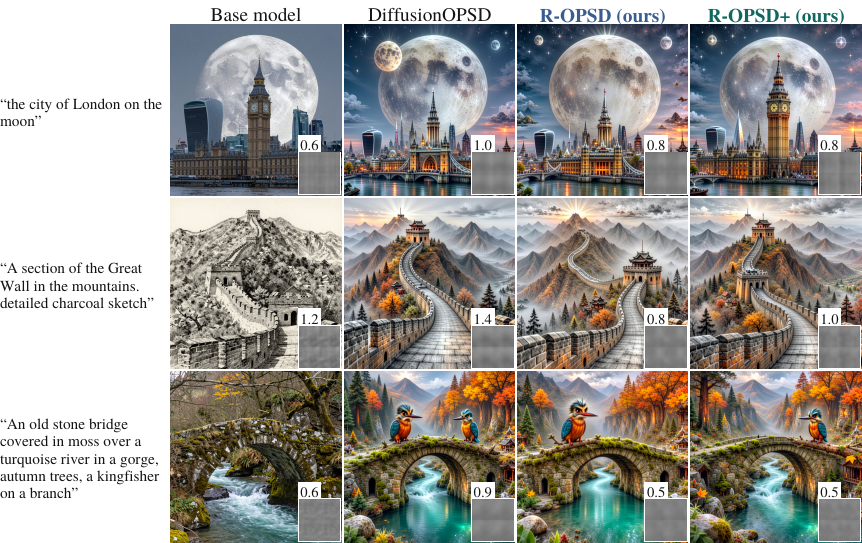}}\\[4pt]
\appblock{0.44\textwidth}{(g) Z-Image-Turbo, CLIPScore}{\includegraphics[width=\linewidth]{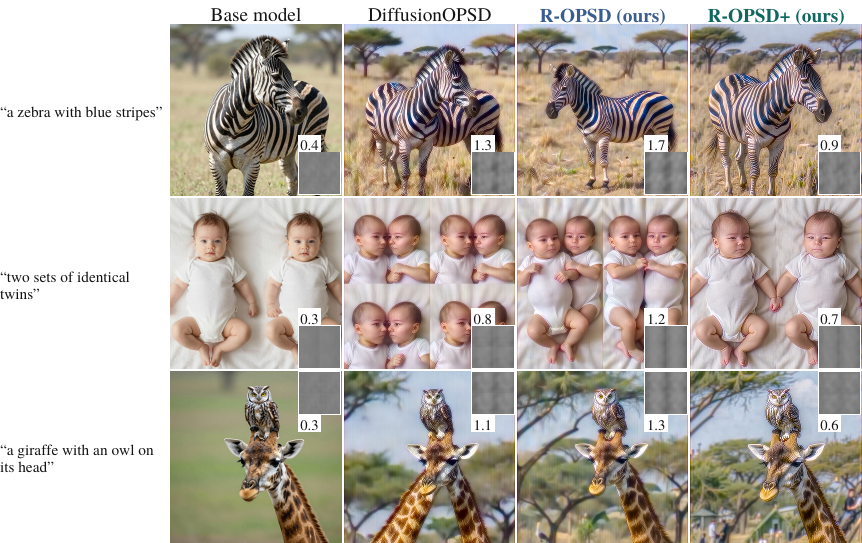}}
\caption{\textbf{The other settings on held-out prompts}: base model, DiffusionOPSD and ours (one prompt and one
noise per row). Corner insets: 16-pixel periodic component and lattice score, as in \cref{fig:app-main}.}
\label{fig:app-other}
\end{figure*}

\paragraph{Detail on SD3.5-M.} \Cref{fig:detail} illustrates local lattice artifacts across SD3.5-M methods trained on
PickScore, using four $160\times160$ windows with comparable image content.

\newcommand{\detailPromptsSupp}{``a racoon detective using a microscope while riding in a train''; ``A hummingbird made of stained glass hovering over orchids, sunlight casting colored light, macro photography, intricate detail''; ``a yellow wall with a large framed oil painting of a car''; ``a fog rolling into new york''}

\begin{figure*}[!htb]
\centering
\includegraphics[width=0.84\textwidth]{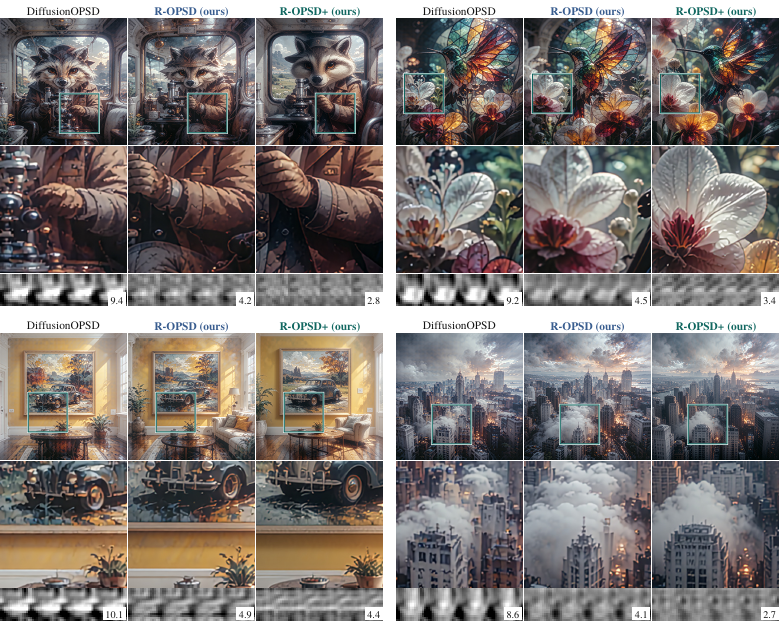}
\caption{\textbf{Same prompt, noise and trained reward: the difference is in the detail} (SD3.5-M, PickScore, 100
updates). Each group is one prompt and one noise. Top: the image of each method with the same $160\times160$ window
boxed. Middle: the window, enlarged. Bottom: the window's 16-pixel periodic component ($\times8$, four periods) with the
window's lattice score. DiffusionOPSD's surfaces break into 16-pixel blocks and flakes. Prompts: \detailPromptsSupp.}
\label{fig:detail}
\end{figure*}

\paragraph{Prompt pools.} DrawBench prompts are short, and on many of them the base model already draws what is
asked. We sampled two more prompt sets with the evaluation protocol of \cref{app:protocol} and the
same noises for every model; none of their prompts is in the training or evaluation sets. The \emph{rich prompts}
are \nRichZiHpsPrompts prompts with rich content (a scene with several named elements, its light and its style),
each with four noises. The \emph{larger pool} has \nLargePoolPrompts prompts, those written for fine detail (fur,
feathers, fabric, foliage) with four noises each and the PartiPrompts outside our evaluation set with two:
\nLargePoolImages images per model.

\paragraph{Rich prompts.} \Cref{tab:app-pool} gives the means over the \nRichZiHpsImages rich-prompt images for the
main setting of each backbone, with every method, and the number of images on which each model has the highest
held-out HPSv3. On SD3.5-M with PickScore, \ropsdp and \ropsd have the highest mean HPSv3, and one of the two has
the highest HPSv3 on \nRichSdPickOursBest of the images (DiffusionNFT on \nRichSdPickNftBest, DiffusionOPSD on
\nRichSdPickOBest); with Open3 as the training reward, on \nRichSdOpenOursBest. A second sample of the same
prompts with \nRichBSdPickNoises further noises each (\nRichBSdPickImages images per model) repeats the result:
one of the two has the highest HPSv3 on \nRichBSdPickOursBest images (\nRichBSdPickOursBestPct\%) with PickScore
and on \nRichBSdOpenOursBest (\nRichBSdOpenOursBestPct\%) with Open3. On Z-Image-Turbo with HPSv2.1, DiffusionOPSD and our methods raise HPSv3
over the base model, and \ropsdp has the highest DeQA of the methods that follow the reward gradient and a lattice
score below DiffusionOPSD's on \nRichZiHpsPLatBelowO of the images.

\begin{table*}[tp]
\centering
\caption{\textbf{Rich prompts, every method}: means over \nRichZiHpsImages images (\nRichZiHpsPrompts prompts $\times$ 4
noises), final checkpoints. Left: SD3.5-M trained on PickScore; right: Z-Image-Turbo trained on HPSv2.1 (the trained
reward's column is in italics; the other columns are never trained on). \emph{Best}: images on which the model has the
highest HPSv3 of the table's models.}
\label{tab:app-pool}
\footnotesize
\setlength{\tabcolsep}{3.0pt}
\begin{minipage}[t]{0.49\textwidth}\centering
\begin{adjustbox}{max width=\linewidth,valign=t}
\begin{tabular}[t]{@{}lccccccc@{}}
\toprule
SD3.5-M & \emph{Pick} & HPSv2.1 & ImgR & HPSv3 & DeQA & Lattice & Best \\
\midrule
Base model & \nRichSdPickBasePick & \nRichSdPickBaseHv & \nRichSdPickBaseImgr & \nRichSdPickBaseHps & \nRichSdPickBaseDeqa & \nRichSdPickBaseLat & \nRichSdPickBaseBest \\
ReFL & \nRichSdPickReflPick & \nRichSdPickReflHv & \nRichSdPickReflImgr & \nRichSdPickReflHps & \nRichSdPickReflDeqa & \nRichSdPickReflLat & \nRichSdPickReflBest \\
DiffusionNFT & \nRichSdPickNftPick & \nRichSdPickNftHv & \nRichSdPickNftImgr & \nRichSdPickNftHps & \nRichSdPickNftDeqa & \nRichSdPickNftLat & \nRichSdPickNftBest \\
DiffusionOPSD & \nRichSdPickOPick & \nRichSdPickOHv & \nRichSdPickOImgr & \nRichSdPickOHps & \nRichSdPickODeqa & \nRichSdPickOLat & \nRichSdPickOBest \\
\rowcolor{ourrow} \ropsd (ours) & \nRichSdPickRPick & \nRichSdPickRHv & \nRichSdPickRImgr & \nRichSdPickRHps & \nRichSdPickRDeqa & \nRichSdPickRLat & \nRichSdPickRBest \\
\rowcolor{ourrow} \ropsdp (ours) & \nRichSdPickPPick & \nRichSdPickPHv & \nRichSdPickPImgr & \nRichSdPickPHps & \nRichSdPickPDeqa & \nRichSdPickPLat & \nRichSdPickPBest \\
\bottomrule
\end{tabular}
\end{adjustbox}
\end{minipage}\hfill
\begin{minipage}[t]{0.49\textwidth}\centering
\begin{adjustbox}{max width=\linewidth,valign=t}
\begin{tabular}[t]{@{}lccccccc@{}}
\toprule
Z-Image-Turbo & Pick & \emph{HPSv2.1} & ImgR & HPSv3 & DeQA & Lattice & Best \\
\midrule
Base model & \nRichZiHpsBasePick & \nRichZiHpsBaseHv & \nRichZiHpsBaseImgr & \nRichZiHpsBaseHps & \nRichZiHpsBaseDeqa & \nRichZiHpsBaseLat & \nRichZiHpsBaseBest \\
Flow-GRPO & \nRichZiHpsFgPick & \nRichZiHpsFgHv & \nRichZiHpsFgImgr & \nRichZiHpsFgHps & \nRichZiHpsFgDeqa & \nRichZiHpsFgLat & \nRichZiHpsFgBest \\
DiffusionNFT & \nRichZiHpsNftPick & \nRichZiHpsNftHv & \nRichZiHpsNftImgr & \nRichZiHpsNftHps & \nRichZiHpsNftDeqa & \nRichZiHpsNftLat & \nRichZiHpsNftBest \\
ReFL & \nRichZiHpsReflPick & \nRichZiHpsReflHv & \nRichZiHpsReflImgr & \nRichZiHpsReflHps & \nRichZiHpsReflDeqa & \nRichZiHpsReflLat & \nRichZiHpsReflBest \\
DiffusionOPSD & \nRichZiHpsOPick & \nRichZiHpsOHv & \nRichZiHpsOImgr & \nRichZiHpsOHps & \nRichZiHpsODeqa & \nRichZiHpsOLat & \nRichZiHpsOBest \\
\rowcolor{ourrow} \ropsd (ours) & \nRichZiHpsRPick & \nRichZiHpsRHv & \nRichZiHpsRImgr & \nRichZiHpsRHps & \nRichZiHpsRDeqa & \nRichZiHpsRLat & \nRichZiHpsRBest \\
\rowcolor{ourrow} \ropsdp (ours) & \nRichZiHpsPPick & \nRichZiHpsPHv & \nRichZiHpsPImgr & \nRichZiHpsPHps & \nRichZiHpsPDeqa & \nRichZiHpsPLat & \nRichZiHpsPBest \\
\bottomrule
\end{tabular}
\end{adjustbox}
\end{minipage}
\end{table*}

\paragraph{Larger pool.} \Cref{tab:app-pool-large} gives the means for all \nSettings settings.
\ropsdp's DeQA is above DiffusionOPSD's in \nLargePDeqaUpTxt settings and its lattice score is below in
\nLargePLatDown; \ropsd's DeQA is above in \nLargeRDeqaUp. In \nLargePoolBothAboveAll of the \nSettings settings, the
images on which both of our methods score more than one HPSv3 point above DiffusionOPSD's image from the same prompt
and noise outnumber those on which DiffusionOPSD scores more than one point above both (SD3.5-M PickScore:
\nLargeSdPickBothAbove against \nLargeSdPickOAbove; Open3: \nLargeSdOpenBothAbove against \nLargeSdOpenOAbove;
Z-Image-Turbo HPSv2.1: \nLargeZiHpsBothAbove against \nLargeZiHpsOAbove).

\begin{table*}[tp]
\centering
\caption{\textbf{A larger prompt pool.} Means over \nLargePoolImages images per model (\nLargePoolPrompts prompts outside the training and evaluation sets; the same noise for every model), final checkpoints. HPSv3 and DeQA are never trained on. Among DiffusionOPSD and ours: best in bold, second underlined.}
\label{tab:app-pool-large}
\footnotesize
\setlength{\tabcolsep}{3.4pt}
\begin{adjustbox}{max width=\linewidth}
\begin{tabular}{@{}l cccccc ccccc@{}}
\toprule
& \multicolumn{6}{c}{SD3.5-Medium} & \multicolumn{5}{c}{Z-Image-Turbo} \\
\cmidrule(lr){2-7}\cmidrule(l){8-12}
Method & PickScore & CLIPScore & HPSv2.1 & Aesthetic & ImageReward & Open3 & PickScore & CLIPScore & HPSv2.1 & Aesthetic & ImageReward \\
\midrule
\multicolumn{12}{@{}l}{\textit{(a) HPSv3\,$\uparrow$}} \\
Base model & $-$3.91 & $-$3.91 & $-$3.91 & $-$3.91 & $-$3.91 & $-$3.91 & 5.45 & 5.45 & 5.45 & 5.45 & 5.45 \\
DiffusionOPSD & 4.50 & \textbf{1.59} & \underline{7.28} & \textbf{$-$4.20} & \underline{4.28} & 6.50 & \underline{6.87} & \underline{4.54} & \underline{8.96} & \textbf{$-$2.23} & \underline{5.82} \\
R-OPSD (ours) & \underline{5.56} & \underline{1.04} & \textbf{7.43} & \underline{$-$4.24} & 4.27 & \underline{7.01} & \textbf{6.97} & \textbf{4.91} & \textbf{9.10} & $-$2.60 & 5.57 \\
R-OPSD+ (ours) & \textbf{5.91} & $-$1.02 & 7.13 & $-$4.31 & \textbf{4.31} & \textbf{7.17} & \textbf{6.97} & 4.44 & 8.86 & \underline{$-$2.54} & \textbf{6.25} \\
\midrule
\multicolumn{12}{@{}l}{\textit{(b) DeQA\,$\uparrow$}} \\
Base model & 3.30 & 3.30 & 3.30 & 3.30 & 3.30 & 3.30 & 4.40 & 4.40 & 4.40 & 4.40 & 4.40 \\
DiffusionOPSD & 3.26 & 2.65 & 3.52 & 2.30 & 3.23 & 3.43 & 3.68 & 3.14 & 4.04 & 3.53 & \underline{3.87} \\
R-OPSD (ours) & \underline{3.58} & \underline{2.76} & \underline{3.54} & \textbf{2.51} & \underline{3.39} & \textbf{3.63} & \underline{3.79} & \textbf{3.31} & \underline{4.13} & \underline{3.70} & 3.68 \\
R-OPSD+ (ours) & \textbf{3.71} & \textbf{2.91} & \textbf{3.55} & \underline{2.42} & \textbf{3.42} & \underline{3.61} & \textbf{3.82} & \underline{3.19} & \textbf{4.17} & \textbf{3.80} & \textbf{4.17} \\
\midrule
\multicolumn{12}{@{}l}{\textit{(c) Lattice score\,$\downarrow$}} \\
Base model & 1.10 & 1.10 & 1.10 & 1.10 & 1.10 & 1.10 & 0.50 & 0.50 & 0.50 & 0.50 & 0.50 \\
DiffusionOPSD & 4.96 & 3.30 & \underline{4.46} & 5.00 & 2.48 & 6.99 & \underline{2.10} & \underline{1.00} & \underline{2.13} & \underline{2.08} & \textbf{0.67} \\
R-OPSD (ours) & \underline{4.27} & \underline{2.35} & 5.31 & \underline{2.38} & \underline{2.17} & \underline{5.92} & 2.32 & 1.44 & 2.41 & \textbf{0.67} & \textbf{0.67} \\
R-OPSD+ (ours) & \textbf{1.65} & \textbf{1.20} & \textbf{2.34} & \textbf{2.13} & \textbf{1.48} & \textbf{2.89} & \textbf{0.94} & \textbf{0.88} & \textbf{1.23} & 2.14 & \underline{0.68} \\
\bottomrule
\end{tabular}
\end{adjustbox}
\end{table*}

\section{User study}
\label{app:userstudy}

\paragraph{Stimuli.} The study uses \nUsSelPrompts randomly sampled held-out prompts. Each trial shows two images of
one prompt, generated from the same initial noise by the final checkpoints of \ropsdp and of one baseline
(DiffusionOPSD, ReFL, DiffusionNFT or Flow-GRPO).

\paragraph{Design.} The study is a blind paired comparison. Each of the \nUsSelRaters participants, none of them an
author of the paper, rates every prompt once. For each prompt the baseline is assigned at random among those
available for it, balanced across participants: where four baselines are available each is shown to five
participants, and where three are available each is shown to six or seven. The order of the trials and the side of
each method are randomized per participant, and \ropsdp appears on each side for ten participants per prompt.

\paragraph{Procedure.} Participants see the prompt, in English with a Chinese translation, above the two images,
which are displayed side by side at up to 192 pixels per side; method names are hidden. For each pair they answer
three questions (visual quality, prompt alignment and overall preference) by choosing the left image, the right
image or ``about the same''. All participants completed all \nUsSelTrials trials, which gives \nUsSelPairs paired
comparisons and \nUsSelChoices choices. The study involves only preference judgments on generated images and collects
no personal information, so it required no ethics review; all participants gave informed consent.

\paragraph{Analysis.} \Cref{tab:app-userstudy} pools the votes by baseline and reports the win, tie and lose shares
for the three questions. The net preference is the win share minus the lose share, with a 95\% percentile
interval from \nUsSelBoot bootstrap resamples of participants and of prompts, drawn independently with replacement.

\begin{table*}[tb]
\centering\footnotesize
\setlength{\tabcolsep}{4pt}
\caption{\textbf{User study on \nUsSelPrompts held-out prompts.} \ropsdp against each baseline, pooled over \nUsSelRaters participants.
Quality, alignment and overall preference are win\,/\,tie\,/\,lose shares (\%): choosing \ropsdp, ``about the same'',
or the baseline. Votes: rated image pairs per question. Last column: overall win minus lose in percentage
points, with a 95\% percentile interval from \nUsSelBoot joint participant/prompt bootstrap resamples.}
\label{tab:app-userstudy}
\begin{tabular}{@{}lrcccc@{}}
\toprule
\ropsdp against & Votes & Quality & Alignment & Overall & Overall, win $-$ lose [95\% CI] \\
\midrule
DiffusionOPSD & 194 & 78.9 / 10.3 / 10.8 & 55.7 / 33.0 / 11.3 & 70.1 / 19.1 / 10.8 & $+59.3$ $[38.4, 77.8]$ \\
ReFL & 189 & 68.8 / 13.8 / 17.5 & 57.1 / 29.6 / 13.2 & 70.4 / 16.4 / 13.2 & $+57.1$ $[36.1, 75.2]$ \\
DiffusionNFT & 192 & 63.5 / 11.5 / 25.0 & 59.9 / 24.0 / 16.1 & 67.7 / 12.0 / 20.3 & $+47.4$ $[21.6, 69.9]$ \\
Flow-GRPO & 125 & 67.2 / 8.8 / 24.0 & 60.0 / 23.2 / 16.8 & 72.0 / 10.4 / 17.6 & $+54.4$ $[24.0, 79.4]$ \\
\bottomrule
\end{tabular}
\end{table*}

\section{Proofs for \texorpdfstring{\cref{sec:method}}{Section 4}}
\label{app:theory}

Throughout, $0<\sigma_p<1$, $a=1-\sigma_p$, $s=\sigma_p$ and $\tau=s/a$; $x$ denotes a clean latent of the base
model, in the space of $y_0$, with distribution $p$ for the prompt $\mathbf c$ (finite second moments), and
$p_{\sigma_p}(z)=\int p(x)\,\mathcal N(z;ax,s^2I)\,dx$ is the density of its noised images. Expectations and
covariances given $z$ are taken under $x\sim p$, $\epsilon\sim\mathcal N(0,I)$, $z=ax+s\epsilon$; the reconstruction
evaluates them at the states $z=ay+s\epsilon$ built from a prediction $y$.

\paragraph{\Cref{prop:cost}.} Fix a state $z$ (the notation above then refers to its noise level) and write
$P=p(\cdot\mid z)$, $\hat x=\mathbb E_P[x]=y(z)$ and $S=\Sigma_z=\mathrm{Cov}_P(x)$; $\widetilde R$ is the reward on
latents of \cref{sec:background}. Since $P(x)\propto p(x)\,\mathcal N(z;ax,s^2I)$ has Gaussian tails for any $p$,
$\Lambda(\vartheta)=\log\mathbb E_P\,e^{\langle\vartheta,x-\hat x\rangle}$ is finite and smooth for every $\vartheta$ (we write $\vartheta$ for the tilt, to keep $\theta$ for the model's parameters), with
$\Lambda(0)=0$, $\nabla\Lambda(0)=0$ and $\nabla^2\Lambda(0)=S$. We use the Gibbs variational inequality: for
$\pi\ll P$ and a function $f$ with $\mathbb E_P\,e^{f}<\infty$,
\begin{equation}
  \mathrm{KL}(\pi\,\|\,P)\;\ge\;\mathbb E_\pi[f]-\log\mathbb E_P\,e^{f},
  \label{eq:gibbs}
\end{equation}
with equality for $\pi\propto P\,e^{f}$. Both parts are standard: (i) is the information projection onto a mean
constraint and (ii) the solution of relative-entropy policy search~\cite{reps}.

(i) For $\pi\ll P$ with mean $\hat x+u$, \cref{eq:gibbs} with $f=\langle\vartheta,x-\hat x\rangle$ gives
$\mathrm{KL}(\pi\,\|\,P)\ge\langle\vartheta,u\rangle-\Lambda(\vartheta)$ for every $\vartheta$. If $u$ is not in the range of
$S$, there is a $v$ with $Sv=0$ and $\langle v,u\rangle\neq0$; then $\langle v,x-\hat x\rangle=0$ $P$-almost surely,
hence $\pi$-almost surely for every $\pi\ll P$, so no reweighting has the mean $\hat x+u$ and $c_z(u)=\infty$. On
the range of $S$, which $\nabla\Lambda$ maps into itself, the Hessian $\nabla^2\Lambda(0)=S$ is positive definite, so
by the inverse function theorem $\nabla\Lambda(\vartheta)=u$ has a solution $\vartheta(u)=S^{+}u+O(\|u\|^2)$ in the range for
small $u$. The reweighting
$\pi_\vartheta\propto P\,e^{\langle\vartheta,x\rangle}$ has the mean $\hat x+\nabla\Lambda(\vartheta)=\hat x+u$ and attains the
bound, $\mathrm{KL}(\pi_\vartheta\,\|\,P)=\langle\vartheta,u\rangle-\Lambda(\vartheta)$. With
$\Lambda(\vartheta)=\tfrac12\vartheta^{\!\top}S\vartheta+O(\|\vartheta\|^3)$ this is $c_z(u)=\tfrac12u^{\!\top}S^{+}u+O(\|u\|^3)$ as
$u\to0$; the constant depends on the third cumulants of $P$ and on its smallest positive eigenvalue, and a large $u$
inside the range can still have infinite cost (the mean of a reweighting stays in the convex hull of the support).
For a Gaussian $P$ the cost is exactly quadratic at every length.

(ii) Let $\eta>0$ and $|\widetilde R(x)|\le C(1+\|x\|)$, so that $Z_\eta=\mathbb E_P\,e^{\eta\widetilde R}<\infty$ and the moments
below are finite. \Cref{eq:gibbs} with $f=\eta\widetilde R$ reads
$\eta\,\mathbb E_\pi[\widetilde R]\le\mathrm{KL}(\pi\,\|\,P)+\log Z_\eta$ for every $\pi\ll P$, with equality for
$\pi_\eta$. Hence $\mathrm{KL}(\pi\,\|\,P)\le\mathrm{KL}(\pi_\eta\,\|\,P)$ implies
$\mathbb E_\pi[\widetilde R]\le\mathbb E_{\pi_\eta}[\widetilde R]$. The mean
$m(\eta)=\mathbb E_P[x\,e^{\eta\widetilde R}]/\mathbb E_P[e^{\eta\widetilde R}]$ of $\pi_\eta$ has the derivative
$m'(\eta)=\mathrm{Cov}_{\pi_\eta}(x,\widetilde R(x))$, so
$m(\eta)=\hat x+\eta\,\mathrm{Cov}_P(x,\widetilde R(x))+O(\eta^2)$, which is \cref{eq:tilt}. If
$\widetilde R(x)=c+\langle g,x\rangle$ on the support of $P$, then $\mathrm{Cov}_P(x,\widetilde R(x))=Sg$. If
instead $\nabla\widetilde R$ is $L$-Lipschitz, then
$\widetilde R(x)=\widetilde R(\hat x)+\langle\nabla\widetilde R(\hat x),x-\hat x\rangle+\delta(x)$ with
$|\delta(x)|\le\tfrac L2\|x-\hat x\|^2$, and
\begin{equation*}
  \big\|\mathrm{Cov}_P(x,\widetilde R(x))-S\,\nabla\widetilde R(\hat x)\big\|\le\tfrac L2\,\mathbb E_P\|x-\hat x\|^3:
\end{equation*}
the two agree when the posterior is narrow on the scale over which the reward's gradient changes. For a Gaussian
posterior, Stein's identity gives $\mathrm{Cov}_P(x,\widetilde R(x))=S\,\mathbb E_P[\nabla\widetilde R(x)]$, the
covariance applied to the gradient averaged over the posterior; the smoothed-gradient variant of
\cref{tab:app-ablations} estimates such an average.

\emph{Trust-region form.} Maximizing $\langle g,u\rangle$ over $u$ in the range of $S$ subject to
$\tfrac12u^{\!\top}S^{+}u\le\varepsilon$ gives $u^\star=\sqrt{2\varepsilon}\,Sg/\sqrt{g^{\!\top}Sg}$ for $Sg\neq0$
(Lagrange conditions $P_Sg=\xi S^{+}u$ with $\xi>0$ and $P_S$ the projector onto the range), the direction of
\cref{eq:tilt}. DiffusionOPSD derives its direction $g/\|g\|$ from the same problem under
$\|u\|^2\le r^2$~\cite{opsd}. In terms of the reconstruction of \cref{prop:tweedie}, $\Sigma_z=\tau^2M$ for the matrix $M=\tau^{-2}\mathrm{Cov}_p(x\mid z)$, of which $M_d$ in \cref{eq:tweedie} is an average, so the region is the ellipsoid $u^{\!\top}M^{+}u\le2\varepsilon\tau^2$ of \cref{fig:geometry}c.

\emph{Equal length.} Let $g\neq0$ lie in the range of $S=\sum_i\nu_i\psi_i\psi_i^{\!\top}$ (otherwise a step along $g$ has
infinite cost), and let $\omega_i=\langle g,\psi_i\rangle^2/\|g\|^2$ for the $\nu_i>0$. By (i) a unit step along $g$ has
the quadratic cost $\tfrac12\sum_i\omega_i/\nu_i$, and a unit step along $Sg$ has
$\tfrac12\,g^{\!\top}Sg/\|Sg\|^2=\tfrac12\sum_i\omega_i\nu_i/\sum_i\omega_i\nu_i^2$. Since $\nu^2$ and $1/\nu$ are
oppositely ordered, Chebyshev's sum inequality gives
$\sum_i\omega_i\nu_i\le\big(\sum_i\omega_i\nu_i^2\big)\big(\sum_i\omega_i/\nu_i\big)$: at equal length the quadratic
cost of a step along $Sg$ is at most that of a step along $g$, with equality only if all $\nu_i$ with $\omega_i>0$
are equal, that is, if $g$ is an eigenvector of $S$. This is the sense in which \ropsd, which restores the length of
DiffusionOPSD's step, takes it at a lower cost (\cref{sec:ropsd}); under H, restoring the length does not give back
the removed error (\cref{cor:length}). The inequality concerns the quadratic term, which
is the whole cost for a Gaussian posterior.

\emph{Relation to guidance.} The tilted distribution has the noised density
$p_{\sigma_p}(z)\,\mathbb E_P[e^{\eta\widetilde R}]/Z$ with a constant $Z$, so by the first-order Tweedie formula its
clean prediction is $y(z)+\tfrac{s^2}{a}\nabla_z\log\mathbb E_p[e^{\eta\widetilde R(x)}\mid z]$. Replacing the
expectation by $e^{\eta\widetilde R(y(z))}$, as diffusion posterior sampling does~\cite{dps}, gives
$\tfrac{s^2\eta}{a}\,(\nabla_zy)^{\!\top}\nabla\widetilde R=\eta\,\Sigma_z\nabla\widetilde R$ by the identity below:
the step of \cref{eq:tilt}, obtained there by backpropagation through the denoiser and here from forward passes.
Manifold-constrained guidance~\cite{mcg} and gradient guidance~\cite{guo2024gradient} use the same product at
sampling time; Tilt Matching~\cite{tiltmatching} regresses a model onto the covariance of \cref{eq:tilt} under the
current tilt. KL-regularized fine-tuning reaches the tilted distribution under conditions on the noise schedule or
the initial distribution~\cite{uehara2024finetuning,adjointmatching}; we use only its clean prediction as a target.

\emph{From \cref{prop:cost} to the algorithm.} \Cref{prop:cost} concerns the posterior at one state; the
reconstruction of \cref{eq:J} estimates its direction with five approximations. It takes the covariance at
re-noised copies $z_j$ of the anchor, at a noise level just below the query's, instead of the query state; it
averages $n=2$ draws; it integrates the covariance along a finite step; it is applied to DiffusionOPSD's
displacement $d$ of two normalized steps instead of $g$; and the network is not the exact minimizer of the
flow-matching loss. The anchor is the behavior policy's prediction, not the base model's posterior mean at $z_j$,
and the pairing removes their difference. For a Gaussian $p$ and the exact denoiser at the query's noise level,
only the use of $d$ for $g$ remains. On SD3.5-M we measured the first approximation on the base model's own
anchors (\nQPairAnchors anchors, DiffusionOPSD's steps for \nQPairRewards rewards), where pairing at the query
state, $\Phi_q(z_q+(1-\sigma_q)d)-\Phi_q(z_q)$ with $\Phi_q(z)=z-\sigma_qv_{\mathrm{base}}(z,\mathbf c,\sigma_q)$,
applies the covariance at $z_q$ itself. The reconstruction of \cref{eq:J} has a cosine of
\nQPairTwoMin--\nQPairTwoMax with it for $n=2$ (\nQPairOneMin--\nQPairOneMax for $n=1$,
\nQPairEightMin--\nQPairEightMax for $n=8$), and two independent reconstructions with $n=2$ have
\nQPairSelfMin--\nQPairSelfMax with each other: the query state behaves like one more noise draw, and
\cref{eq:J} estimates the average covariance around the anchor. For the last approximation, the Jacobian of the
exact denoiser is symmetric, so the forward product $Ju$ of \cref{eq:J} equals the backward product
$J^{\!\top}u$ of guidance through the denoiser; for the SD3.5-M network (\nJSymAnchors re-noised anchors) their
cosine is \nJSymWhiteCos for white-noise directions and has a median of \nJSymRewardCosMed along PickScore
gradients, and \ropsd uses the forward product. The analysis is local and defined state by state: \ropsd fixes the direction of each step. DiffusionOPSD calls \emph{realized} what fitting
attains of a target; \emph{realizable} here refers to the target itself.

\paragraph{\Cref{prop:tweedie}.} (i) The flow-matching loss is minimized by $v^\star(z)=\mathbb E[\epsilon-x\mid z]$, so
$\Phi(y)=z-s\,v^\star(z)=\mathbb E[z-s\epsilon+sx\mid z]=\mathbb E[(a+s)x\mid z]=\mathbb E[x\mid z]$, since $z-s\epsilon=
ax$ and $a+s=1$. With $p(z\mid x)=\mathcal N(ax,s^2I)$ we have $\nabla_zp(z\mid x)=-s^{-2}(z-ax)\,p(z\mid x)$, and
differentiating $\mathbb E[x\mid z]=\int x\,p(x)p(z\mid x)\,dx/p_{\sigma_p}(z)$ gives the second-order Tweedie identity
\begin{equation*}
  \begin{aligned}
  \nabla_z\mathbb E[x\mid z]&=-\tfrac1{s^2}\big(\mathbb E[x(z-ax)^{\!\top}\mid z]\\
  &\qquad-\mathbb E[x\mid z]\,\mathbb E[(z-ax)^{\!\top}\mid z]\big)\\
  &=\tfrac{a}{s^2}\,\mathrm{Cov}(x\mid z).
  \end{aligned}
\end{equation*}
By the chain rule the map $y\mapsto\Phi_j(y)$ has the Jacobian
$\tfrac{a^2}{s^2}\mathrm{Cov}(x\mid ay+s\epsilon_j)=\tau^{-2}\mathrm{Cov}(x\mid ay+s\epsilon_j)$, which is continuous
in $y$, so
\begin{equation*}
  \begin{aligned}
  &\Phi_j(y_0+d)-\Phi_j(y_0)\\
  &\quad=\tau^{-2}\!\int_0^1\mathrm{Cov}\big(x\mid a(y_0+td)+s\epsilon_j\big)\,dt\;d .
  \end{aligned}
\end{equation*}
Averaging over $j$ gives \cref{eq:tweedie}; the zeroth-order terms $\Phi_j(y_0)$ cancel because both ends share
$\epsilon_j$. Each covariance is symmetric positive semi-definite, hence so is $M_d$, and
$\langle Jd,d\rangle=d^{\!\top}M_dd\ge0$ for every draw and every $d$, with no remainder. The conditional moments are
finite for every $p$ because $p(x\mid z)\propto p(x)\,\mathcal N(z;ax,s^2I)$ has Gaussian tails. As $d\to0$ the terms of $M_d$ tend to $\tau^{-2}\mathrm{Cov}(x\mid ay_0+s\epsilon_j)$, which the density expresses as
a curvature: the
first-order Tweedie formula $\mathbb E[x\mid z]=\big(z+s^2\nabla_z\log p_{\sigma_p}(z)\big)/a$ gives
$\nabla_z\mathbb E[x\mid z]=\big(I+s^2\nabla_z^2\log p_{\sigma_p}(z)\big)/a$, so
$\tau^{-2}\mathrm{Cov}(x\mid z)=I+s^2\nabla_z^2\log p_{\sigma_p}(z)$. In the Gaussian case every eigenvalue lies in $[0,1)$ and the reconstruction shortens every step; in general $M_d$ is positive semi-definite. The reconstruction thus removes most along
the directions in which the noised log-density is most sharply concave. \Cref{prop:tweedie} assumes the exact
minimizer of the flow-matching loss, which a network trained with this loss, as SD3.5-M~\cite{sd3} is, approximates
(the comparison of $Ju$ and $J^{\!\top}u$ above); Z-Image-Turbo~\cite{zimage} is distilled to a few sampling steps, so its
prediction need not be a posterior mean, and there the reconstruction is used as an operator without this reading
(the diagnostic of \cref{sec:realizability} is run on SD3.5-M).
(ii) For $x\sim\mathcal N(\mu,\Sigma)$ the posterior covariance does not depend on $z$:
$\mathrm{Cov}(x\mid z)=\Sigma-a^2\Sigma(a^2\Sigma+s^2I)^{-1}\Sigma=s^2\Sigma(a^2\Sigma+s^2I)^{-1}$, so
$M_d=\tau^{-2}\mathrm{Cov}(x\mid z)=\Sigma(\Sigma+\tau^2I)^{-1}$ for every $y_0$, $d$ and draw. $\Sigma$ and
$(\Sigma+\tau^2I)^{-1}$ share eigenvectors, which gives the eigenvalues $\lambda_i/(\lambda_i+\tau^2)$. For
$\Sigma\succ0$, $\bar J^{-1}=(\Sigma+\tau^2I)\Sigma^{-1}=I+\tau^2\Sigma^{-1}$ and
$\Sigma_z=\tau^2\bar J$, so the cost of \cref{prop:cost} is exactly quadratic,
$c_z(u)=\tfrac12u^{\!\top}\Sigma_z^{-1}u=\|u\|^2/(2\tau^2)+\tfrac12u^{\!\top}\Sigma^{-1}u$. The first term is the
Euclidean price of DiffusionOPSD's trust region. The second is the curvature of the base model's negative
log-likelihood: a penalty on how fast the moved image becomes unlikely under the base model, without the pull toward
its mean.

\paragraph{Error share under the hypothesis of \cref{sec:errors}.} In the Gaussian case the hypothesis H reads as a
separation of the spectrum, and the bound quoted in \cref{sec:errors} is the following. The gain of a function $f$
along a step $u$ is its first-order change $\langle\nabla f,u\rangle$.
\setcounter{proposition}{0}\renewcommand{\theproposition}{S\arabic{proposition}}%
\providecommand{\theHproposition}{}%
\renewcommand{\theHproposition}{S\arabic{proposition}}%
\begin{proposition}[Error share under H]
\label{prop:error}
In the Gaussian case of \cref{prop:gauss}, let $g=\nabla R^\star+\nabla e$ with $\nabla R^\star\neq0$ in the span of the
$q_i$ with $\lambda_i\ge\lambda_{\mathrm{hi}}$ and $\nabla e$ in the span of the $q_i$ with
$\lambda_i\le\lambda_{\mathrm{lo}}<\lambda_{\mathrm{hi}}$. The ratio of error gain to quality gain of the realizable
direction $\bar Jg$ is at most $\kappa$ times that of $g$, with
\begin{equation}
  \kappa=\frac{\lambda_{\mathrm{lo}}}{\lambda_{\mathrm{lo}}+\tau^2}\Big/\frac{\lambda_{\mathrm{hi}}}{\lambda_{\mathrm{hi}}+\tau^2}<1,
  \label{eq:kappa}
\end{equation}
and for $\lambda_{\mathrm{lo}}>0$, $\kappa$ decreases as $\sigma_p$ grows (for $\nabla e=0$ both ratios are zero).
\end{proposition}

\emph{Proof.} Write $A=\nabla R^\star$, $B=\nabla e$ and
$w(v)=\langle v,\bar Jv\rangle/\|v\|^2$, the share of a step along $v$ that the reconstruction keeps along $v$ itself (the kept length of \cref{cor:kept} is $\|\bar Jv\|/\|v\|\ge w(v)$). $A$ and $B$ lie
in orthogonal eigenspaces of $\bar J$, so $\langle B,A\rangle=\langle B,\bar JA\rangle=0$ and
\begin{equation*}
  \begin{aligned}
  \langle B,g\rangle&=\|B\|^2, &\langle B,\bar Jg\rangle&=\langle B,\bar JB\rangle,\\
  \langle A,g\rangle&=\|A\|^2, &\langle A,\bar Jg\rangle&=\langle A,\bar JA\rangle .
  \end{aligned}
\end{equation*}
The ratio of error gain to quality gain is therefore $\|B\|^2/\|A\|^2$ for a step along $g$ and
\begin{equation}
  \frac{\langle B,\bar Jg\rangle}{\langle A,\bar Jg\rangle}=\frac{w(B)}{w(A)}\cdot\frac{\|B\|^2}{\|A\|^2}
  \label{eq:share}
\end{equation}
for a step along $\bar Jg$; rescaling the step does not change it. With $w_i=\lambda_i/(\lambda_i+\tau^2)$, which
increases with $\lambda_i$, we have $w(v)=\sum_iw_i\langle v,q_i\rangle^2/\|v\|^2$, so
$w(B)\le w_{\mathrm{lo}}=\lambda_{\mathrm{lo}}/(\lambda_{\mathrm{lo}}+\tau^2)$ and
$w(A)\ge w_{\mathrm{hi}}=\lambda_{\mathrm{hi}}/(\lambda_{\mathrm{hi}}+\tau^2)$, and the factor in \cref{eq:share} is at
most $\kappa=w_{\mathrm{lo}}/w_{\mathrm{hi}}<1$. For $\lambda_{\mathrm{lo}}>0$,
$\kappa=\tfrac{\lambda_{\mathrm{lo}}}{\lambda_{\mathrm{hi}}}\cdot\tfrac{\lambda_{\mathrm{hi}}+\tau^2}{\lambda_{\mathrm{lo}}+\tau^2}$
and $(\lambda_{\mathrm{hi}}+\tau^2)/(\lambda_{\mathrm{lo}}+\tau^2)$ decreases in $\tau^2$ from
$\lambda_{\mathrm{hi}}/\lambda_{\mathrm{lo}}$ toward $1$, so $\kappa$ decreases from $1$ toward
$\lambda_{\mathrm{lo}}/\lambda_{\mathrm{hi}}$ as $\sigma_p$ grows from $0$ to $1$. The statement is about the direction $g$. DiffusionOPSD's displacement $d$ takes two normalized
steps~\cite{opsd} and need not be parallel to the gradient at the anchor. The bound holds with the same factor
$w(B)/w(A)$ for every $d=\alpha\nabla R^\star+\beta\nabla e$ with $\alpha,\beta>0$, and for any $d$ with components
$d_{\mathrm{lo}}$ and $d_{\mathrm{hi}}\neq0$ in the two spans,
$\|\bar Jd_{\mathrm{lo}}\|/\|\bar Jd_{\mathrm{hi}}\|\le\kappa\,\|d_{\mathrm{lo}}\|/\|d_{\mathrm{hi}}\|$: the
reconstruction shrinks the low-variance component relative to the other.

\paragraph{Consequences.} Four corollaries connect the propositions to the measurements of \cref{sec:realizability}
and to the predictions of \cref{sec:errors}.

\begin{corollary}[Two-sided form]
\label{cor:share}
\Cref{eq:share} holds for any symmetric positive semi-definite $\bar J$ and any $g=\nabla R^\star+\nabla e$ with
$\nabla e\neq0$, $w(\nabla R^\star)>0$ and
$\langle\nabla e,\nabla R^\star\rangle=\langle\nabla e,\bar J\,\nabla R^\star\rangle=0$. The reconstruction lowers the
ratio of error gain to quality gain when $w(\nabla e)<w(\nabla R^\star)$ and raises it by the same factor when
$w(\nabla e)>w(\nabla R^\star)$.
\end{corollary}

The derivation of \cref{eq:share} above uses only the two orthogonality conditions. By \cref{prop:tweedie}, $w(v)$ is
the posterior variance of the base model's images along $v$ in units of $\tau^2$: the reconstruction helps when these
images vary less along the reward model's error than along the quality it measures, and it raises the error share
in the opposite case, the limit named in \cref{sec:errors}.

\begin{corollary}[Same step length]
\label{cor:length}
Under the assumptions of \cref{prop:error}, a step of length $h$ along $\bar Jg$ raises the error by at most
\begin{equation*}
  \frac{h\,\|\nabla e\|^2}{\sqrt{\|\nabla e\|^2+\kappa^{-2}\|\nabla R^\star\|^2}}
  \;\le\;\frac{h\,\|\nabla e\|^2}{\|g\|},
\end{equation*}
the error gain of a step of the same length along $g$ (for $\kappa=0$ the bound is zero).
\end{corollary}

The supports of $A$ and $B$ are disjoint, so $\|\bar Jg\|^2=\|\bar JA\|^2+\|\bar JB\|^2$, and $\langle B,\bar
JB\rangle\le\|B\|\,\|\bar JB\|$. If $\bar JB=0$ the error gain is zero. Otherwise the error gain per unit length is at
most $\|B\|\big(1+\|\bar JA\|^2/\|\bar JB\|^2\big)^{-1/2}$, and $\|\bar JA\|\ge w_{\mathrm{hi}}\|A\|$, $\|\bar JB\|\le
w_{\mathrm{lo}}\|B\|$ give the bound; it is below $\|B\|^2/\|g\|$ because $\kappa<1$. So restoring the length, as
\ropsd does, does not give back the error that the change of direction removed.

\begin{corollary}[Kept and removed parts]
\label{cor:removed}
Under the conditions of \cref{cor:share}, let
$g_\perp=g-\langle g,\bar Jg\rangle\,\bar Jg/\|\bar Jg\|^2$ be the part of the step orthogonal to the kept direction
$\bar Jg$, and $\tilde w=\|\bar Jg\|^2/\langle g,\bar Jg\rangle$. For $v\in\{\nabla R^\star,\nabla e\}$,
\begin{equation*}
  \langle v,\bar Jg\rangle=w(v)\,\|v\|^2,\qquad \langle v,g_\perp\rangle=\Big(1-\frac{w(v)}{\tilde w}\Big)\|v\|^2 .
\end{equation*}
Under the assumptions of \cref{prop:error} as well, $\langle\nabla e,g_\perp\rangle\ge0$, the kept part
has a larger ratio of quality gain to error gain than the step (infinite if $\bar J\,\nabla e=0$) and the removed
part a smaller one. If moreover
$w(\nabla R^\star)>\tilde w$, for instance when $\nabla R^\star$ is an eigenvector of $\Sigma$ and
$\bar J\,\nabla e\neq0$, then $\langle\nabla R^\star,g_\perp\rangle<0$: the removed part lowers the quality while it raises
the trained reward.
\end{corollary}

$\langle g,\bar Jg\rangle\ge w(\nabla R^\star)\|\nabla R^\star\|^2>0$, so $\bar Jg\neq0$;
$\langle v,\bar Jg\rangle=\langle v,\bar Jv\rangle$ by the orthogonality conditions, and
$\langle v,g_\perp\rangle=\|v\|^2-\langle g,\bar Jg\rangle\langle v,\bar Jg\rangle/\|\bar Jg\|^2$. In the Gaussian case
$\tilde w=(N_A+N_B)/(D_A+D_B)$ with $N_v=\sum_iw_i^2\langle v,q_i\rangle^2$ and $D_v=\sum_iw_i\langle
v,q_i\rangle^2$. By the Cauchy--Schwarz inequality $N_B/D_B\ge w(B)$ (if $D_B=0$, then $N_B=0$ and
$\tilde w=N_A/D_A$), and $N_A/D_A\ge w_{\mathrm{hi}}>w(B)$, so $\tilde
w>w(B)$ and $\langle B,g_\perp\rangle\ge0$; since $w(A)>w(B)$, the factor $1-w(v)/\tilde w$ is smaller for $A$ than for $B$,
which is the statement about the ratios. If $A$ is an eigenvector with weight $w_A$, then $N_A/D_A=w_A>N_B/D_B$, so
$\tilde w<w_A=w(A)$. The removed part raises the trained reward because $\langle g,g_\perp\rangle=\|g_\perp\|^2$.

\begin{corollary}[Kept length]
\label{cor:kept}
In the Gaussian case of \cref{prop:gauss}, a step $u$ keeps the length
\[
  \|\bar Ju\|=\big(\sum_i w_i^2\langle u,q_i\rangle^2\big)^{1/2}.
\]
In mean square, a step between two samples of the base model keeps
$\sum_i\lambda_iw_i^2/\sum_i\lambda_i$ of its energy (for $\Sigma\neq0$) and an isotropic random step the mean of
the $w_i^2$ over all directions $i$, which is never more; both decrease as $\sigma_p$ grows.
\end{corollary}

$\bar Ju=\sum_iw_i\langle u,q_i\rangle q_i$. For $u=x-x'$ with $x,x'\sim p$ independent,
$\mathbb E\langle u,q_i\rangle^2=2\lambda_i$; for isotropic $u$ it does not depend on $i$. The first share is at least
the second by Chebyshev's sum inequality, since $\lambda_i$ and $w_i^2$ are ordered alike, and each $w_i$ decreases
in $\tau$. The measured step joins the anchors of two rollouts; for the base model these are posterior means, with covariance $\sum_i\lambda_iw_i\,q_iq_i^{\!\top}$ at the anchor's noise level, whose eigenvalues are ordered like the $\lambda_i$, so the comparison is the same. \Cref{fig:realizability}a shows the same order for the mean kept length (P1), and the length kept of a reward step falls as
$\sigma_p$ grows (\cref{fig:dose}b).

\section{Realizability diagnostic}
\label{app:realizability}

The diagnostic of \cref{sec:realizability} runs on the SD3.5-M base model with \nPrompts Pick-a-Pic~\cite{pickscore} prompts. For each prompt
we roll out to the query state, take the anchor $y_0$, and build DiffusionOPSD's reward step $d$ for each of the five rewards
(two normalized steps, $\rho=0.10$). We compare it with three directions of the same length: toward the anchor of a
second rollout of the same prompt (natural), random directions with the reward step's per-channel power spectrum, and
white noise. Each is reconstructed with \cref{eq:J} ($\sigma_p=0.27$, $n=2$). We then split each reward step into the
part $d_\parallel$ along the kept direction $Jd$ and the part $d_\perp$ orthogonal to it, and score the anchor moved by the full step length along each
direction with all five rewards (\cref{tab:app-realizability,tab:app-transfer}).
\begin{table*}[tp]
\centering
\caption{\textbf{How much of a step survives the frozen base model.} SD3.5-M base model, 32 Pick-a-Pic prompts, anchors from on-policy rollouts at $\sigma_q$; one paired reconstruction at $\sigma_p=0.27$ with $n=2$ shared draws, steps of equal length ($\rho=0.10$). Kept length: $\|$kept$\|/\|$step$\|$; same spectrum: a random direction with the reward step's power spectrum. HF: share of energy at latent frequencies $\geq 7/16$ cycles per pixel.}
\label{tab:app-realizability}
\footnotesize
\setlength{\tabcolsep}{5pt}
\resizebox{\ifdim\width>\linewidth\linewidth\else\width\fi}{!}{%
\begin{tabular}{@{}lccccccc@{}}
\toprule
Reward step & Kept length & $\cos$(kept, step) & Kept, same spectrum & HF: anchor & HF: step & HF: kept & HF: removed \\
\midrule
PickScore & 0.51 & 0.71 & 0.30 & 0.012 & 0.188 & 0.120 & 0.210 \\
HPSv2.1 & 0.49 & 0.70 & 0.31 & 0.012 & 0.197 & 0.127 & 0.215 \\
CLIPScore & 0.51 & 0.70 & 0.31 & 0.012 & 0.184 & 0.114 & 0.209 \\
Aesthetic & 0.49 & 0.69 & 0.31 & 0.012 & 0.190 & 0.129 & 0.209 \\
ImageReward & 0.55 & 0.73 & 0.31 & 0.012 & 0.206 & 0.137 & 0.233 \\
\midrule
Natural direction (another sample of the prompt) & 0.93 & 0.95 & & & & & \\
White noise & 0.30 & 0.68 & & & & & \\
\bottomrule
\end{tabular}}
\end{table*}

\begin{table*}[tp]
\centering
\caption{\textbf{The removed part raises the trained reward as much as the kept part, and the other rewards less in \nCrossKeptBetter of \nCrossPairs pairs and more in \nCrossRemBetterTxt} (paired $|z|>2$, \cref{fig:realizability}b). Change of each reward (columns, native units) for a move of the full step length along the kept and along the removed part of each reward step (rows; bold: the trained reward). Same setup as \cref{tab:app-realizability}.}
\label{tab:app-transfer}
\footnotesize
\setlength{\tabcolsep}{6pt}
\resizebox{\ifdim\width>\linewidth\linewidth\else\width\fi}{!}{%
\begin{tabular}{@{}lccccc@{}}
\toprule
Step direction & PickScore & HPSv2.1 & CLIPScore & Aesthetic & ImageReward \\
\midrule
PickScore step, kept part & \textbf{+0.079} & +0.033 & +0.012 & +0.129 & +0.160 \\
PickScore step, removed part & \textbf{+0.085} & +0.026 & +0.014 & $-$0.143 & +0.044 \\
\midrule
HPSv2.1 step, kept part & +0.040 & \textbf{+0.073} & +0.010 & +0.206 & +0.285 \\
HPSv2.1 step, removed part & +0.039 & \textbf{+0.070} & +0.014 & $-$0.035 & +0.107 \\
\midrule
CLIPScore step, kept part & 0.000 & +0.003 & \textbf{+0.075} & $-$0.087 & +0.057 \\
CLIPScore step, removed part & $-$0.004 & $-$0.005 & \textbf{+0.076} & $-$0.190 & +0.004 \\
\midrule
Aesthetic step, kept part & $-$0.002 & +0.004 & $-$0.020 & \textbf{+1.373} & +0.017 \\
Aesthetic step, removed part & $-$0.001 & $-$0.004 & $-$0.018 & \textbf{+1.443} & +0.011 \\
\midrule
ImageReward step, kept part & $-$0.003 & +0.004 & +0.001 & $-$0.112 & \textbf{+1.224} \\
ImageReward step, removed part & $-$0.004 & $-$0.005 & +0.004 & $-$0.266 & \textbf{+1.261} \\
\bottomrule
\end{tabular}}
\end{table*}

\section{Implementation details}
\label{app:impl}

\paragraph{Training.} We run the released DiffusionOPSD code and change only the target construction. Every run trains a LoRA~\cite{lora}
(rank 32, $\alpha=64$) on the attention projections of the transformer with AdamW (learning rate $3\times10^{-4}$,
$(\beta_1,\beta_2)=(0.9,0.999)$, weight decay $10^{-4}$, gradient norm clipped at 1) on 8 A100 GPUs. Each update draws 48 Pick-a-Pic training prompts.
Rollouts use DiffusionOPSD's samplers without guidance: on SD3.5-M DPM2 with 10 steps at 512 pixels and 24 images per prompt,
on Z-Image-Turbo the model's 9-step Euler sampler at 1024 pixels and 12 images per prompt; the anchor is
taken at the step closest to $\sigma^\star$ ($\sigma_q=0.278$ on SD3.5-M, $0.305$ on Z-Image-Turbo). The target
radius is $\rho=0.10$ with $M_{\mathrm{tgt}}=2$ normalized steps, $\beta=1$ (0.1 for Open3), and the behavior policy is
an exponential moving average of the model, all as in DiffusionOPSD. The model is fitted to the targets $\bar y_\pm$ through the branches $y_\theta^+=\beta y_\theta+(1-\beta)y_0$ and
$y_\theta^-=(1+\beta)y_0-\beta y_\theta$ with DiffusionOPSD's loss
\begin{equation}
  \begin{aligned}
  \mathcal L_{\mathrm{OPSD}}&=\omega\,\ell_++(1-\omega)\,\ell_-,\\
  \ell_\pm&=\mathrm{mean}\big[(y_\theta^\pm-\bar y_\pm)^2\big]/\gamma_\pm,
  \end{aligned}
  \label{eq:loss}
\end{equation}
where $\omega\in[0,1]$ grows with the image's reward relative to the other images of its prompt and $\gamma_\pm$ are
detached normalizers; \ropsd changes only $\bar y_\pm$.

\begin{center}\begin{minipage}{0.72\textwidth}
\begin{algorithm}[H]
\caption{\ropsd target construction (replaces \mbox{DiffusionOPSD's} targets; rollout, loss and update are unchanged).}
\label{alg:ropsd}
\KwIn{anchor $\yz$; prompt $\mathbf c$; DiffusionOPSD targets $\bar y_{\pm}$ (\cref{eq:target}; \ropsdp: built with the diversity term); frozen base velocity $\vb$; noise level $\sigp$;
draws $n$}
\For{$j=1,\dots,n$}{
  $\epsilon_j\sim\mathcal N(0,I)$; \quad $\rec_j(y) = z - \sigp\,\vb(z,\mathbf c,\sigp)$ with $z=(1-\sigp)\,y+\sigp\,\epsilon_j$\;
}
$d^{\mathrm R}_{\pm} \gets \frac1n\sum_j \big[\rec_j(\bar y_{\pm})-\rec_j(\yz)\big]$ \tcp*{shared $\epsilon_j$}
$d^{\mathrm R}_{\pm} \gets \|\bar y_{\pm}-\yz\|_2\, d^{\mathrm R}_{\pm}/\|d^{\mathrm R}_{\pm}\|_2$ \tcp*{restore the length}
\ropsdp only: remove the frequencies $\geq 7/16$ from $d^{\mathrm R}_{\pm}$; restore the length\;
\KwOut{targets $\bar y^{\mathrm R}_{\pm} = \yz + d^{\mathrm R}_{\pm}$}
\end{algorithm}
\end{minipage}\end{center}

\paragraph{Other methods.} ReFL~\cite{imagereward} and DiffusionNFT~\cite{diffusionnft} are trained with the
implementations and configurations in DiffusionOPSD's code: the same Pick-a-Pic prompts, 48 prompt groups per update with
24 rollouts each, the 10-step deterministic DPM2 rollout sampler without guidance, LoRA of rank 32 on the same
projections, 100 updates and an exponential moving average of the weights for evaluation. DiffusionNFT uses a
learning rate of $3\times10^{-4}$ and a KL weight of $10^{-4}$, as configured there.
Flow-GRPO~\cite{flowgrpo} is trained with the same code on the five rewards with both backbones (on SD3.5-M with the code's CLIPScore
configuration for every reward), and DanceOPD~\cite{danceopd}, DiffusionOPD~\cite{diffusionopd} and
Flow-OPD~\cite{flowopd} on Open3, each with the code's configuration. ReFL uses DiffusionOPSD's learning rate of
$3\times10^{-4}$ as well: with the $10^{-5}$ of the code's ReFL configuration it gains only \nReflPresetPickGain base
standard deviations on PickScore in 100 updates, \nReflPresetHpsGain on HPSv2.1 and \nReflPresetImgrGain on
ImageReward. On Aesthetic no
sample is left inside ReFL's hinge margin at update 75 on SD3.5-M and at update 51 on Z-Image-Turbo; loss and
gradient are then exactly zero and training ends, so we report the last
checkpoints, after \nReflAesStopSD and \nReflAesStopZI updates. The public checkpoints are
\href{https://huggingface.co/jieliu/SD3.5M-FlowGRPO-PickScore}{\nolinkurl{jieliu/SD3.5M-FlowGRPO-PickScore}} and its GenEval and OCR versions (sampled with guidance 4.5 and an empty
negative prompt, as in their model cards) and \href{https://huggingface.co/worstcoder/SD3.5M-DiffusionNFT-MultiReward}{\nolinkurl{worstcoder/SD3.5M-DiffusionNFT-MultiReward}} (no guidance), evaluated
with our protocol.

\paragraph{\ropsdp.} The band limit sets to zero the latent frequencies with $\max(|f_x|,|f_y|)\geq7/16$ cycles per
pixel in the Fourier transform of each displacement and rescales it to its previous length. The diversity term uses
DINOv2-small~\cite{dinov2} features of the decoded rollout endpoints. For each image it takes the gradient, through the decoder at the
anchor, of the mean feature distance to the other images of the same prompt, normalizes it, removes any component that
opposes the reward step, and adds it to each ascent direction with weight $\lambda_{\mathrm{div}}=0.5$ times a floor
weight in $[0,1]$ that is zero once the image is as far from them as the base model's images are on average
(measured at the first update). The step is renormalized, so its length is unchanged.

\paragraph{Wall time.} The wall time of an update is the median over a run's uninterrupted intervals of ten updates
between checkpoints, on eight A100 GPUs with 80\,GB; it covers
rollouts, rewards and the gradient step. The reconstruction adds $3n=6$ forward passes of the transformer per
micro-batch, without gradients. On PickScore an update takes \nSecUpdO{}\,s for DiffusionOPSD, \nSecUpdR{}\,s for
\ropsd (\nCostR\% more), \nSecUpdP{}\,s for \ropsdp (\nCostP\% more, mostly for decoding the rollout endpoints and
backpropagating the diversity term through the decoder), \nSecUpdNft{}\,s for DiffusionNFT and \nSecUpdRefl{}\,s for
ReFL (about 2\,s of it for the trainer's built-in evaluation). DiffusionNFT
ends \nNftPickGain base standard deviations above the base model after 100 updates and \nNftPickHours hours;
DiffusionOPSD, \ropsd and \ropsdp reach that gain after \nNftPickUpdO, \nNftPickUpdR and \nNftPickUpdP updates,
that is \nNftPickMinO, \nNftPickMinR and \nNftPickMinP minutes.

\section{Evaluation protocol}
\label{app:protocol}

We evaluate every checkpoint on the same 1000 DrawBench~\cite{imagen} images (200 prompts, five per prompt) and the final
checkpoints also on 600 PartiPrompts~\cite{parti} images (200 prompts, three per prompt; SD3.5-M:
\cref{tab:app-full-sd35-parti}), with fixed initial noise shared by all models.
SD3.5-M samples at 512 pixels with a 40-step deterministic sampler and no guidance, as in DiffusionOPSD's protocol; Z-Image-Turbo
samples at 1024 pixels with 9 Euler steps and no guidance.

\paragraph{Rows of \cref{tab:overview}.} All rows are evaluated with the protocol above. The DiffusionOPSD
rows are its released checkpoints for PickScore~\cite{pickscore}, HPSv2.1~\cite{hpsv2} and
CLIPScore~\cite{clipscore} on both backbones and our run of its released recipe for Aesthetic~\cite{laion5b},
ImageReward~\cite{imagereward} and Open3; the released checkpoints come without intermediate checkpoints, so curves over
training use our run of the recipe (on Z-Image-Turbo up to 80 updates, followed by the released checkpoint at 100). ReFL, DiffusionNFT, Flow-GRPO~\cite{flowgrpo} and the two-stage methods are trained
with the configurations of the DiffusionOPSD code (\cref{app:impl}). \emph{Gain} is the trained-reward gain over the
base model in \% of DiffusionOPSD's, averaged over the five single rewards (Open3 rows: the summed reward). ReFL's
Aesthetic cells are its last checkpoint (\cref{app:impl}).

\paragraph{Reference models and public checkpoints.} The first two blocks of \cref{tab:overview} are three larger
models, the base model with guidance and the public checkpoints of Flow-GRPO and DiffusionNFT, evaluated as
released; \cref{tab:app-public} gives the resolution and guidance each is sampled with and adds two more Flow-GRPO
checkpoints. The hacked share of the Flow-GRPO PickScore checkpoint is measured against SD3.5-M with guidance 4.5,
the setting it is sampled with; the multi-reward DiffusionNFT checkpoint has no single trained reward, so its hacked
cell is empty. The public checkpoints are trained far longer and partly with guidance, so their scores are not
comparable with the 100-update rows.

\paragraph{Agreement with published numbers.} For the guided base model and the public checkpoints of other
methods, every column of \cref{tab:app-public} is within \nPubMaxDiff of the numbers the DiffusionOPSD paper
reports, held-out scores included. DiffusionOPSD's HPSv3-trained Z-Image-Turbo
checkpoint scores \nRelHpsThreeOurs on HPSv3 against the reported \nRelHpsThreePaper, and the HPSv3 and
DeQA~\cite{deqa} of the reference models, sampled with the defaults of their pipelines, are within
\nRefHeldMaxDiff.
\begin{table*}[tp]
\centering
\caption{\textbf{Reference models and public checkpoints in our evaluation} (DrawBench, 200 prompts $\times$ 5 noises). The reference models are sampled at the resolution and guidance in their label, with the default sampler of each pipeline; the Flow-GRPO checkpoints and the guided base model with guidance 4.5 and an empty negative prompt, as in the Flow-GRPO model cards; the others without guidance. In parentheses: training updates of the public checkpoints.}
\label{tab:app-public}
\footnotesize
\setlength{\tabcolsep}{4pt}
\begin{tabular}{@{}lccccccccc@{}}
\toprule
Model & Pick & CLIP & HPSv2.1 & Aes & ImgR & HPSv3 & DeQA & Lattice & Div. \\
\midrule
SDXL (1024 px, guidance 5.0) & 22.28 & 0.279 & 0.266 & 5.61 & 0.58 & 1.92 & 4.17 & 0.53 & 0.368 \\
SD3.5-L (1024 px, guidance 4.5) & 22.83 & 0.290 & 0.293 & 5.51 & 1.02 & 5.16 & 4.26 & 0.91 & 0.290 \\
FLUX.1-dev (512 px, guidance 3.5) & 22.78 & 0.271 & 0.295 & 5.70 & 0.94 & 6.70 & 4.41 & 1.08 & 0.256 \\
SD3.5-M, no guidance & 20.61 & 0.240 & 0.209 & 5.16 & $-$0.52 & $-$6.48 & 3.31 & 1.22 & 0.576 \\
SD3.5-M, guidance 4.5 & 22.31 & 0.282 & 0.280 & 5.38 & 0.83 & 2.69 & 4.04 & 1.47 & 0.319 \\
Flow-GRPO, GenEval ($>$5k) & 22.52 & 0.294 & 0.275 & 5.32 & 1.06 & 2.65 & 4.01 & 1.10 & 0.254 \\
Flow-GRPO, OCR (2k) & 22.43 & 0.289 & 0.281 & 5.35 & 0.94 & 2.68 & 4.05 & 1.41 & 0.290 \\
Flow-GRPO, PickScore (4k) & 23.51 & 0.278 & 0.316 & 5.92 & 1.28 & 7.09 & 4.16 & 1.23 & 0.198 \\
DiffusionNFT, multi-reward (1.7k) & 23.79 & 0.292 & 0.331 & 6.01 & 1.49 & 7.49 & 4.35 & 1.08 & 0.128 \\
\bottomrule
\end{tabular}
\end{table*}

\section{Comparison with each method}
\label{app:baselines}

\begin{table*}[tp]
\centering
\caption{\captionPerSetting}
\label{tab:per-setting}
\footnotesize
\setlength{\tabcolsep}{3.4pt}
\renewcommand{\arraystretch}{0.9}
\begin{adjustbox}{max width=\linewidth}
\begin{tabular}{@{}l cccccc ccccc@{}}
\toprule
& \multicolumn{6}{c}{SD3.5-Medium} & \multicolumn{5}{c}{Z-Image-Turbo} \\
\cmidrule(lr){2-7}\cmidrule(l){8-12}
Method & PickScore & CLIPScore & HPSv2.1 & Aesthetic & ImageReward & Open3 & PickScore & CLIPScore & HPSv2.1 & Aesthetic & ImageReward \\
\midrule
\multicolumn{12}{@{}l}{\textit{(a) Hacked images (\%)\,$\downarrow$}} \\
ReFL & 34.8 & 48.2 & 51.8 & 95.8 & 25.1 & -- & 25.1 & 75.8 & 1.1 & 70.6 & 9.0 \\
DiffusionNFT & 1.6 & 2.8 & 1.9 & 4.2 & 2.0 & 0.7 & 25.0 & 61.3 & 12.7 & 88.8 & 31.3 \\
Flow-GRPO & 2.3 & 4.5 & 2.1 & 8.0 & 2.1 & -- & 21.7 & 21.5 & 15.7 & 23.0 & 20.8 \\
DiffusionOPSD & 50.7 & 83.9 & 37.3 & 93.3 & 59.6 & 46.4 & 31.3 & \underline{70.1} & 2.0 & \underline{93.7} & \underline{42.5} \\
R-OPSD (ours) & \underline{30.4} & \underline{80.7} & \underline{35.2} & \textbf{87.4} & \underline{49.5} & \textbf{31.1} & \textbf{24.7} & \textbf{65.4} & \textbf{1.0} & 94.9 & 48.2 \\
R-OPSD+ (ours) & \textbf{23.5} & \textbf{69.4} & \textbf{33.2} & \underline{91.7} & \textbf{47.4} & \underline{31.6} & \underline{27.0} & 73.8 & \underline{1.3} & \textbf{93.5} & \textbf{29.9} \\
\midrule
\multicolumn{12}{@{}l}{\textit{(b) Held-out change over the base model\,$\uparrow$ (DeQA on SD3.5-M, HPSv3 on Z-Image-Turbo)}} \\
ReFL & +0.29 & +0.06 & +0.03 & $-$1.22 & +0.39 & -- & +1.09 & $-$1.76 & +4.39 & $-$1.61 & +1.39 \\
DiffusionNFT & +0.92 & +0.83 & +1.00 & +0.88 & +0.91 & +1.04 & $-$6.76 & $-$7.90 & $-$6.84 & $-$15.89 & $-$6.62 \\
Flow-GRPO & +0.80 & +0.61 & +0.88 & +0.48 & +0.81 & -- & +0.23 & +0.13 & +0.62 & +0.25 & +0.19 \\
DiffusionOPSD & +0.03 & $-$0.63 & +0.21 & $-$0.98 & $-$0.11 & +0.13 & +0.89 & $-$1.88 & +4.29 & \textbf{$-$8.63} & \underline{+0.17} \\
R-OPSD (ours) & \underline{+0.34} & \underline{$-$0.53} & \underline{+0.24} & \textbf{$-$0.75} & \underline{+0.05} & \underline{+0.33} & \textbf{+1.35} & \textbf{$-$1.34} & \textbf{+4.66} & \underline{$-$8.71} & $-$0.03 \\
R-OPSD+ (ours) & \textbf{+0.46} & \textbf{$-$0.30} & \textbf{+0.27} & \underline{$-$0.88} & \textbf{+0.07} & \textbf{+0.34} & \underline{+1.21} & \underline{$-$1.84} & \underline{+4.42} & $-$9.51 & \textbf{+0.94} \\
\midrule
\multicolumn{12}{@{}l}{\textit{(c) Trained-reward gain over the base model (base std), for reference}} \\
ReFL & 2.6 & 1.6 & 3.5 & 4.0 & 1.4 & -- & 0.9 & 0.5 & 1.8 & 4.9 & 0.2 \\
DiffusionNFT & 2.3 & 1.0 & 3.3 & 6.7 & 1.8 & 2.5 & $-$0.2 & 0.1 & $-$0.5 & 1.3 & $-$0.1 \\
Flow-GRPO & 1.4 & 0.5 & 2.2 & 1.0 & 1.1 & -- & 0.0 & 0.0 & 0.1 & 0.1 & 0.0 \\
DiffusionOPSD & 3.5 & 2.0 & 4.7 & 11.4 & 2.0 & 3.9 & 1.3 & 0.6 & 2.0 & 12.4 & 0.8 \\
R-OPSD (ours) & 3.6 & 1.8 & 4.8 & 11.5 & 2.1 & 3.9 & 1.3 & 0.7 & 2.1 & 12.9 & 0.9 \\
R-OPSD+ (ours) & 3.3 & 1.7 & 4.5 & 10.2 & 2.0 & 3.6 & 1.3 & 0.6 & 1.9 & 12.5 & 0.8 \\
\bottomrule
\end{tabular}
\end{adjustbox}
\end{table*}

\begin{table*}[tp]
\centering
\caption{\textbf{Hacked images at each method's final trained-reward gain.} Gain: the method's trained-reward gain over the base model at its final checkpoint, in base standard deviations. DiffusionOPSD, \ropsd and \ropsdp are evaluated at the same gain by linear interpolation between checkpoints; $\dagger$: the gain lies below the first checkpoint of at least one of the three, for which that checkpoint (a larger gain) is used. Hacked images are counted with DeQA on SD3.5-M and HPSv3 on Z-Image-Turbo.}
\label{tab:app-matched-methods}
\footnotesize
\setlength{\tabcolsep}{7pt}
\resizebox{\ifdim\width>\linewidth\linewidth\else\width\fi}{!}{%
\begin{tabular}{@{}llccccc@{}}
\toprule
 & & & \multicolumn{4}{c}{Hacked images (\%)\,$\downarrow$} \\
\cmidrule(l){4-7}
Reward & Method & Gain & Its own & DiffusionOPSD & \ropsd & \ropsdp \\
\midrule
\multicolumn{7}{@{}l}{\textit{SD3.5-M}} \\
PickScore & ReFL & 2.6 & 34.8 & 35 & 23 & 18 \\
 & DiffusionNFT & 2.3 & 1.6 & 33 & 22 & 17 \\
HPSv2.1 & ReFL$^\dagger$ & 3.5 & 51.8 & 36 & 32 & 26 \\
CLIPScore & ReFL & 1.6 & 48.2 & 61 & 69 & 66 \\
Aesthetic & ReFL$^\dagger$ & 4.0 & 95.8 & 84 & 51 & 64 \\
ImageReward & ReFL$^\dagger$ & 1.4 & 25.1 & 44 & 24 & 24 \\
Open3 & DiffusionNFT$^\dagger$ & 2.5 & 0.7 & 37 & 25 & 23 \\
 & DanceOPD$^\dagger$ & 2.7 & 39.7 & 37 & 25 & 23 \\
 & DiffusionOPD$^\dagger$ & 2.7 & 39.3 & 37 & 25 & 23 \\
 & Flow-OPD$^\dagger$ & 0.9 & 75.5 & 37 & 25 & 23 \\
\midrule
\multicolumn{7}{@{}l}{\textit{Z-Image-Turbo}} \\
PickScore & ReFL & 0.9 & 25.1 & 17 & 12 & 14 \\
HPSv2.1 & ReFL & 1.8 & 1.1 & 2 & 1 & 1 \\
CLIPScore & ReFL & 0.5 & 75.8 & 55 & 59 & 62 \\
Aesthetic & ReFL$^\dagger$ & 4.9 & 70.6 & 21 & 36 & 37 \\
 & DiffusionNFT$^\dagger$ & 1.3 & 88.8 & 18 & 36 & 37 \\
ImageReward & ReFL$^\dagger$ & 0.2 & 9.0 & 11 & 13 & 11 \\
\bottomrule
\end{tabular}}
\end{table*}

\Cref{tab:per-setting} breaks \cref{tab:overview} down by setting at the final checkpoint.
\Cref{tab:app-matched-methods} compares each other method, at its own final trained-reward gain, with DiffusionOPSD
and our methods at the same gain. Within the same 100 updates every other method ends at a lower
trained-reward gain than DiffusionOPSD and both of our methods, on every reward and both backbones (panel (c) of
\cref{tab:per-setting}): averaged over the five rewards, ReFL, DiffusionNFT and Flow-GRPO reach \nGainPctSdRefl\%,
\nGainPctSdNft\% and \nGainPctSdFg\% of DiffusionOPSD's gain on SD3.5-M and \nGainPctZiRefl\%, \nGainPctZiNft\% and
\nGainPctZiFg\% on Z-Image-Turbo. Their hacked shares and held-out scores in panels (a) and (b) belong to these
smaller gains.

\paragraph{ReFL.} At its final gain ReFL hacks as many images as DiffusionOPSD or more on PickScore, HPSv2.1 and
Aesthetic with SD3.5-M and on PickScore, CLIPScore and Aesthetic with Z-Image-Turbo, and more than \ropsd and
\ropsdp on the same rewards (\cref{tab:app-matched-methods}). Its lattice score grows on every SD3.5-M reward, to
\nReflPickLat on PickScore, \nReflHpsLat on HPSv2.1 (from \nReflHpsLatFirst at its first checkpoint), \nReflClipLat
on CLIPScore and \nReflAesMLat on Aesthetic; on Z-Image-Turbo with HPSv2.1 it rises to \nZiReflHpsLat, above ours.

\paragraph{DiffusionNFT.} On SD3.5-M, DiffusionNFT needs hours for a trained-reward gain that the distillation methods reach in minutes (\cref{app:impl}). On
Z-Image-Turbo, trained with the DiffusionOPSD code's configuration, it gains trained reward only on CLIPScore and
Aesthetic and loses held-out quality on all five rewards; on PickScore its HPSv3 falls from the base model's
\nBaseHpsZI to \nZiNftPickHps and its DeQA from \nBaseDeqaZI to \nZiNftPickDeqa (\cref{tab:app-full-zimage}).

\paragraph{Flow-GRPO.} On SD3.5-M, Flow-GRPO gains \nSdFgGainMin--\nSdFgGainMax base standard deviations of
trained reward in 100 updates; DiffusionOPSD and our methods gain at least \nSdFamGainRatioMin times as much on every
reward (\cref{tab:per-setting,fig:app-curves}). \nSdFgHackMin--\nSdFgHackMax\% of its images are hacked, DeQA rises
by \nSdFgDeqaMin--\nSdFgDeqaMax, and its lattice score stays at most \nSdFgLatMax at every checkpoint
(\cref{fig:lattice-methods}; all scores in \cref{tab:app-full-sd35,tab:app-full-sd35-parti}). On Z-Image-Turbo it
moves no trained reward by more than \nZiFgGainMax base standard deviations in 100 updates, and its held-out scores
and lattice score stay at the base model's. At such a small gain many images move a little in both scores, so
\nZiFgHackMin--\nZiFgHackMax\% of its images count as hacked; if a hacked image must also lose more than a quarter of
the base model's standard deviation in HPSv3, \nZiFgHackMMin--\nZiFgHackMMax\% remain.

\paragraph{Open3.} On Open3 an image counts as hacked when it gains on the summed trained reward and loses DeQA.
DanceOPD~\cite{danceopd} and DiffusionOPD~\cite{diffusionopd} distill the three released DiffusionOPSD specialists (PickScore, CLIPScore and
HPSv2.1), the first at one low-noise step of each rollout, the second along the whole trajectory. They end at the same
gain, below the first checkpoint of DiffusionOPSD and of our methods, and hack about as many images as DiffusionOPSD
does at that checkpoint and more than \ropsd and \ropsdp ($|z|\ge\nOpenDopdZR$). Their lattice scores (\nOpenDanceMLat
and \nOpenDopdMLat) lie between the base model's (\nBaseLatticeSD) and those of the three specialists
(\nOThreeTeachLatMin to \nOThreeTeachLatMax): the students carry part of their teachers' lattice. The summed
reward of Flow-OPD~\cite{flowopd} stays below the base model's until late in training. Its lattice score stays near the base model's
(\nOpenFopdMLat), yet in the middle of training its images break into irregular patches, which DeQA registers and the
lattice score, a measure of the 16-pixel period alone, does not. DiffusionNFT, trained on the summed reward, gains less than DiffusionOPSD and our methods (\cref{tab:overview}).

\section{Full results}
\label{app:full}

\begingroup\setlength{\emergencystretch}{1.5em}
\Cref{tab:main} summarizes DiffusionOPSD and our methods per setting with the paired test against the \mbox{DiffusionOPSD} row and the
within-prompt diversity. \Cref{tab:app-full-sd35,tab:app-full-sd35-parti,tab:app-full-zimage}
list all seven public rewards and the image statistics for every method. PartiPrompts orders DiffusionOPSD and our methods as DrawBench does in
nearly every column; on ImageReward \ropsdp has the highest HPSv3 of the three on PartiPrompts.\par\endgroup
\begin{table*}[tp]
\centering
\caption{\captionMain}
\label{tab:main}
\footnotesize
\setlength{\tabcolsep}{1.9pt}
\begin{adjustbox}{max width=\linewidth}
\begin{tabular}{@{}cl cccccc cl cccccc@{}}
\toprule
\multicolumn{8}{c}{SD3.5-Medium} & \multicolumn{8}{c}{Z-Image-Turbo} \\
\cmidrule(r{6pt}){1-8}\cmidrule(l){9-16}
& & & \multicolumn{2}{c}{Held-out} & \multicolumn{3}{c}{Hacking diagnostics} & & & & \multicolumn{2}{c}{Held-out} & \multicolumn{3}{c}{Hacking diagnostics} \\
\cmidrule(lr){4-5}\cmidrule(lr{6pt}){6-8}\cmidrule(lr){12-13}\cmidrule(l){14-16}
& & Trained$\uparrow$ & HPSv3$\uparrow$ & DeQA$\uparrow$ & Hacked\%$\downarrow$ & Lattice$\downarrow$ & Div.$\uparrow$ & & & Trained$\uparrow$ & HPSv3$\uparrow$ & DeQA$\uparrow$ & Hacked\%$\downarrow$ & Lattice$\downarrow$ & Div.$\uparrow$ \\
\midrule
\multicolumn{2}{l}{Base} & -- & $-$6.48 & 3.31 & -- & 1.22 & 0.576 & \multicolumn{2}{l}{Base} & -- & 6.26 & 4.44 & -- & 0.50 & 0.154 \\
\cmidrule(r{6pt}){1-8}\cmidrule(l){9-16}
\multirow{3}{*}{\rotatebox{90}{Pick}} & DiffusionOPSD & 24.94 & 3.84 & 3.34 & 50.7 & 4.91 & 0.140 & \multirow{3}{*}{\rotatebox{90}{Pick}} & DiffusionOPSD & 25.13 & 7.16 & 3.66 & 31.3 & 2.07 & 0.079 \\
 & R-OPSD & \textbf{24.97} & 5.35 & 3.65 & 30.4 & 4.29 & \nsd{0.136} &  & R-OPSD & 25.24 & \textbf{7.61} & 3.79 & \textbf{24.7} & 2.30 & \nsd{0.079} \\
 & R-OPSD+ & 24.63 & \textbf{5.88} & \textbf{3.77} & \textbf{23.5} & \textbf{1.69} & \textbf{0.176} &  & R-OPSD+ & \textbf{25.25} & 7.47 & \textbf{3.81} & 27.0 & \textbf{0.95} & \textbf{\nsd{0.082}} \\
\cmidrule(r{6pt}){1-8}\cmidrule(l){9-16}
\multirow{3}{*}{\rotatebox{90}{HPS}} & DiffusionOPSD & 0.390 & 8.13 & 3.52 & 37.3 & 4.35 & 0.132 & \multirow{3}{*}{\rotatebox{90}{HPS}} & DiffusionOPSD & 0.390 & 10.55 & 4.00 & 2.0 & 2.02 & 0.080 \\
 & R-OPSD & \textbf{0.394} & \textbf{8.56} & 3.55 & 35.2 & 5.39 & 0.118 &  & R-OPSD & \textbf{0.394} & \textbf{10.92} & 4.10 & \textbf{\nsd{1.0}} & 2.32 & 0.074 \\
 & R-OPSD+ & 0.386 & \nsd{8.07} & \textbf{3.58} & \textbf{33.2} & \textbf{2.43} & \textbf{0.153} &  & R-OPSD+ & 0.383 & 10.68 & \textbf{4.16} & \nsd{1.3} & \textbf{1.20} & \textbf{0.083} \\
\cmidrule(r{6pt}){1-8}\cmidrule(l){9-16}
\multirow{3}{*}{\rotatebox{90}{CLIP}} & DiffusionOPSD & \textbf{0.340} & \textbf{$-$0.23} & 2.68 & 83.9 & 3.19 & 0.224 & \multirow{3}{*}{\rotatebox{90}{CLIP}} & DiffusionOPSD & 0.312 & 4.39 & 3.22 & 70.1 & 0.98 & 0.125 \\
 & R-OPSD & 0.332 & $-$0.99 & 2.78 & 80.7 & 2.36 & \nsd{0.222} &  & R-OPSD & \textbf{0.314} & \textbf{4.92} & \textbf{3.39} & \textbf{65.4} & 1.43 & 0.118 \\
 & R-OPSD+ & 0.327 & $-$3.10 & \textbf{3.01} & \textbf{69.4} & \textbf{1.20} & \textbf{0.313} &  & R-OPSD+ & 0.310 & \nsd{4.42} & 3.31 & \nsd{73.8} & \textbf{0.89} & \textbf{0.137} \\
\cmidrule(r{6pt}){1-8}\cmidrule(l){9-16}
\multirow{3}{*}{\rotatebox{90}{Aes}} & DiffusionOPSD & 11.94 & $-$4.39 & 2.33 & 93.3 & 4.97 & 0.109 & \multirow{3}{*}{\rotatebox{90}{Aes}} & DiffusionOPSD & 11.00 & \textbf{$-$2.37} & 3.54 & 93.7 & 2.10 & \textbf{0.090} \\
 & R-OPSD & \textbf{11.97} & \textbf{\nsd{$-$4.30}} & \textbf{2.56} & \textbf{87.4} & 2.39 & 0.100 &  & R-OPSD & \textbf{11.22} & \nsd{$-$2.45} & 3.69 & \nsd{94.9} & \textbf{0.67} & \nsd{0.089} \\
 & R-OPSD+ & 11.23 & $-$4.88 & 2.43 & 91.7 & \textbf{2.18} & \textbf{0.175} &  & R-OPSD+ & 11.05 & $-$3.25 & \textbf{3.79} & \textbf{\nsd{93.5}} & \nsd{2.12} & \nsd{0.088} \\
\cmidrule(r{6pt}){1-8}\cmidrule(l){9-16}
\multirow{3}{*}{\rotatebox{90}{ImgR}} & DiffusionOPSD & 1.72 & 4.77 & 3.20 & 59.6 & 2.45 & 0.143 & \multirow{3}{*}{\rotatebox{90}{ImgR}} & DiffusionOPSD & 1.71 & 6.43 & 3.78 & 42.5 & \textbf{0.69} & 0.077 \\
 & R-OPSD & \textbf{1.78} & \textbf{\nsd{4.79}} & 3.36 & 49.5 & 2.20 & 0.131 &  & R-OPSD & \textbf{1.78} & 6.24 & 3.61 & 48.2 & 0.73 & 0.068 \\
 & R-OPSD+ & 1.67 & 4.49 & \textbf{3.37} & \textbf{47.4} & \textbf{1.54} & \textbf{0.181} &  & R-OPSD+ & 1.68 & \textbf{7.20} & \textbf{4.09} & \textbf{29.9} & \nsd{0.71} & \textbf{0.085} \\
\cmidrule(r{6pt}){1-8}
\multirow{3}{*}{\rotatebox{90}{Open3}} & DiffusionOPSD & \textbf{1.705} & 6.41 & 3.43 & 46.4 & 6.71 & 0.095 &  &  &  &  &  &  &  &  \\
 & R-OPSD & 1.699 & 6.95 & 3.64 & \textbf{31.1} & 5.97 & \nsd{0.092} &  &  &  &  &  &  &  &  \\
 & R-OPSD+ & 1.665 & \textbf{7.46} & \textbf{3.65} & 31.6 & \textbf{2.91} & \textbf{0.131} &  &  &  &  &  &  &  &  \\
\bottomrule
\end{tabular}
\end{adjustbox}
\end{table*}

{\renewcommand{\arraystretch}{0.85}%
\begin{table*}[tp]
\centering
\caption{\textbf{All methods, SD3.5-M, DrawBench.} Final checkpoint (Open3: 300 updates), means over the images, with the rows of \cref{tab:overview}; \cref{tab:app-replicates} gives the spread over repeated training runs. Underlined: the reward(s) trained on. X-sim: mean DreamSim similarity across prompts (homogenization); Sat.: mean HSV saturation; Clip.: pixels with a saturated channel. ReFL on Aesthetic: its last checkpoint (\cref{app:impl}).}
\label{tab:app-full-sd35}
\scriptsize
\setlength{\tabcolsep}{3pt}
\resizebox{\ifdim\width>\linewidth\linewidth\else\width\fi}{!}{%
\begin{tabular}{@{}llcccccccccccc@{}}
\toprule
Reward & Method & Pick & CLIP & HPSv2.1 & Aes & ImgR & HPSv3 & DeQA & Lattice & Div. & X-sim & Sat. & Clip.\% \\
\midrule
\multicolumn{2}{@{}l}{Base model} & 20.61 & 0.240 & 0.209 & 5.16 & $-$0.52 & $-$6.48 & 3.31 & 1.22 & 0.576 & 0.210 & 0.362 & 1.4 \\
\midrule
\multirow{6}{*}{PickScore} & ReFL & \underline{23.79} & 0.259 & 0.291 & 6.26 & 0.97 & 3.26 & 3.60 & 4.17 & 0.195 & 0.356 & 0.171 & 0.3 \\
 & DiffusionNFT & \underline{23.40} & 0.266 & 0.311 & 6.08 & 1.16 & 6.94 & 4.23 & 1.15 & 0.217 & 0.282 & 0.368 & 1.2 \\
 & Flow-GRPO & \underline{22.28} & 0.262 & 0.278 & 5.81 & 0.66 & 3.40 & 4.11 & 1.26 & 0.375 & 0.233 & 0.365 & 1.5 \\
 & DiffusionOPSD & \underline{24.94} & 0.260 & 0.310 & 6.33 & 1.18 & 3.84 & 3.34 & 4.91 & 0.140 & 0.385 & 0.190 & 0.8 \\
\rowcolor{ourrow}  & R-OPSD (ours) & \underline{24.97} & 0.265 & 0.310 & 6.44 & 1.22 & 5.35 & 3.65 & 4.29 & 0.136 & 0.384 & 0.199 & 1.0 \\
\rowcolor{ourrow}  & R-OPSD+ (ours) & \underline{24.63} & 0.272 & 0.311 & 6.38 & 1.19 & 5.88 & 3.77 & 1.69 & 0.176 & 0.311 & 0.214 & 0.9 \\
\midrule
\multirow{6}{*}{HPSv2.1} & ReFL & 22.42 & 0.256 & \underline{0.345} & 6.15 & 1.03 & 7.99 & 3.34 & 4.61 & 0.219 & 0.363 & 0.522 & 20.4 \\
 & DiffusionNFT & 22.74 & 0.258 & \underline{0.337} & 6.14 & 1.24 & 8.83 & 4.31 & 1.35 & 0.171 & 0.369 & 0.558 & 9.0 \\
 & Flow-GRPO & 22.01 & 0.255 & \underline{0.295} & 5.91 & 0.71 & 5.14 & 4.19 & 1.55 & 0.338 & 0.290 & 0.518 & 8.8 \\
 & DiffusionOPSD & 23.14 & 0.269 & \underline{0.390} & 6.10 & 1.35 & 8.13 & 3.52 & 4.35 & 0.132 & 0.383 & 0.439 & 10.3 \\
\rowcolor{ourrow}  & R-OPSD (ours) & 23.29 & 0.272 & \underline{0.394} & 6.18 & 1.39 & 8.56 & 3.55 & 5.39 & 0.118 & 0.395 & 0.446 & 11.6 \\
\rowcolor{ourrow}  & R-OPSD+ (ours) & 23.19 & 0.276 & \underline{0.386} & 6.11 & 1.35 & 8.07 & 3.58 & 2.43 & 0.153 & 0.353 & 0.426 & 11.4 \\
\midrule
\multirow{6}{*}{CLIPScore} & ReFL & 22.21 & \underline{0.321} & 0.271 & 5.24 & 1.03 & 0.11 & 3.37 & 2.24 & 0.232 & 0.227 & 0.315 & 1.4 \\
 & DiffusionNFT & 22.29 & \underline{0.293} & 0.276 & 5.32 & 0.93 & 1.59 & 4.14 & 1.10 & 0.307 & 0.196 & 0.366 & 0.3 \\
 & Flow-GRPO & 21.46 & \underline{0.263} & 0.243 & 5.40 & 0.18 & $-$1.42 & 3.92 & 1.18 & 0.475 & 0.193 & 0.356 & 1.2 \\
 & DiffusionOPSD & 22.42 & \underline{0.340} & 0.277 & 5.35 & 1.09 & $-$0.23 & 2.68 & 3.19 & 0.224 & 0.288 & 0.383 & 2.7 \\
\rowcolor{ourrow}  & R-OPSD (ours) & 22.18 & \underline{0.332} & 0.271 & 5.29 & 1.02 & $-$0.99 & 2.78 & 2.36 & 0.222 & 0.281 & 0.361 & 3.2 \\
\rowcolor{ourrow}  & R-OPSD+ (ours) & 21.85 & \underline{0.327} & 0.260 & 5.12 & 0.79 & $-$3.10 & 3.01 & 1.20 & 0.313 & 0.223 & 0.375 & 5.5 \\
\midrule
\multirow{6}{*}{Aesthetic} & ReFL & 18.18 & 0.112 & 0.161 & \underline{7.53} & $-$1.99 & $-$9.30 & 2.09 & 3.41 & 0.118 & -- & 0.469 & 5.7 \\
 & DiffusionNFT & 17.47 & 0.085 & 0.154 & \underline{9.11} & $-$1.88 & $-$2.99 & 4.19 & 1.15 & 0.035 & 0.961 & 0.367 & 0.1 \\
 & Flow-GRPO & 21.53 & 0.248 & 0.248 & \underline{5.76} & 0.16 & $-$1.51 & 3.79 & 1.26 & 0.484 & 0.225 & 0.423 & 1.8 \\
 & DiffusionOPSD & 17.84 & 0.069 & 0.193 & \underline{11.94} & $-$1.68 & $-$4.39 & 2.33 & 4.97 & 0.109 & 0.790 & 0.350 & 7.3 \\
\rowcolor{ourrow}  & R-OPSD (ours) & 17.72 & 0.073 & 0.188 & \underline{11.97} & $-$1.57 & $-$4.30 & 2.56 & 2.39 & 0.100 & 0.785 & 0.486 & 10.9 \\
\rowcolor{ourrow}  & R-OPSD+ (ours) & 18.23 & 0.076 & 0.190 & \underline{11.23} & $-$1.71 & $-$4.88 & 2.43 & 2.18 & 0.175 & 0.702 & 0.376 & 6.6 \\
\midrule
\multirow{6}{*}{ImageReward} & ReFL & 21.74 & 0.246 & 0.279 & 6.05 & \underline{1.07} & 3.16 & 3.70 & 4.03 & 0.245 & 0.369 & 0.413 & 6.8 \\
 & DiffusionNFT & 22.60 & 0.264 & 0.319 & 6.15 & \underline{1.44} & 7.95 & 4.22 & 1.34 & 0.185 & 0.361 & 0.588 & 3.3 \\
 & Flow-GRPO & 22.13 & 0.263 & 0.278 & 5.71 & \underline{0.71} & 3.01 & 4.12 & 1.26 & 0.389 & 0.224 & 0.406 & 1.5 \\
 & DiffusionOPSD & 22.04 & 0.250 & 0.291 & 6.02 & \underline{1.72} & 4.77 & 3.20 & 2.45 & 0.143 & 0.429 & 0.436 & 6.3 \\
\rowcolor{ourrow}  & R-OPSD (ours) & 22.03 & 0.250 & 0.290 & 6.06 & \underline{1.78} & 4.79 & 3.36 & 2.20 & 0.131 & 0.443 & 0.451 & 6.6 \\
\rowcolor{ourrow}  & R-OPSD+ (ours) & 22.18 & 0.262 & 0.299 & 5.80 & \underline{1.67} & 4.49 & 3.37 & 1.54 & 0.181 & 0.371 & 0.456 & 6.8 \\
\midrule
\multirow{7}{*}{Open3} & DiffusionNFT & \underline{23.58} & \underline{0.290} & \underline{0.343} & 6.11 & 1.46 & 8.86 & 4.35 & 1.52 & 0.140 & 0.296 & 0.355 & 7.2 \\
 & DanceOPD & \underline{24.13} & \underline{0.285} & \underline{0.344} & 6.10 & 1.36 & 6.10 & 3.50 & 2.42 & 0.154 & 0.322 & 0.259 & 0.2 \\
 & DiffusionOPD & \underline{24.13} & \underline{0.286} & \underline{0.344} & 6.11 & 1.36 & 6.12 & 3.50 & 2.46 & 0.156 & 0.319 & 0.261 & 0.2 \\
 & Flow-OPD & \underline{21.95} & \underline{0.245} & \underline{0.262} & 5.81 & 0.47 & $-$3.05 & 2.60 & 1.41 & 0.280 & 0.345 & 0.250 & 0.0 \\
 & DiffusionOPSD & \underline{25.50} & \underline{0.333} & \underline{0.390} & 5.92 & 1.52 & 6.41 & 3.43 & 6.71 & 0.095 & 0.381 & 0.332 & 3.6 \\
\rowcolor{ourrow}  & R-OPSD (ours) & \underline{25.47} & \underline{0.332} & \underline{0.388} & 5.95 & 1.52 & 6.95 & 3.64 & 5.97 & 0.092 & 0.373 & 0.341 & 4.2 \\
\rowcolor{ourrow}  & R-OPSD+ (ours) & \underline{25.02} & \underline{0.326} & \underline{0.377} & 5.99 & 1.48 & 7.46 & 3.65 & 2.91 & 0.131 & 0.315 & 0.367 & 4.9 \\
\bottomrule
\end{tabular}}
\end{table*}

\begin{table*}[tp]
\centering
\caption{\textbf{All methods, SD3.5-M, PartiPrompts (200 prompts $\times$ 3).} Final checkpoint (Open3: 300 updates), means over the images, with the rows of \cref{tab:overview}; \cref{tab:app-replicates} gives the spread over repeated training runs. Underlined: the reward(s) trained on. Sat.: mean HSV saturation; Clip.: pixels with a saturated channel. ReFL on Aesthetic: its last checkpoint (\cref{app:impl}). $\ddagger$: a second run of the recipe.}
\label{tab:app-full-sd35-parti}
\scriptsize
\setlength{\tabcolsep}{3pt}
\resizebox{\ifdim\width>\linewidth\linewidth\else\width\fi}{!}{%
\begin{tabular}{@{}llccccccccccc@{}}
\toprule
Reward & Method & Pick & CLIP & HPSv2.1 & Aes & ImgR & HPSv3 & DeQA & Lattice & Div. & Sat. & Clip.\% \\
\midrule
\multicolumn{2}{@{}l}{Base model} & 20.74 & 0.245 & 0.218 & 5.32 & $-$0.27 & $-$3.89 & 3.26 & 1.14 & 0.549 & 0.339 & 1.1 \\
\midrule
\multirow{6}{*}{PickScore} & ReFL & \underline{24.12} & 0.257 & 0.296 & 6.37 & 1.12 & 3.98 & 3.49 & 4.26 & 0.172 & 0.165 & 0.3 \\
 & DiffusionNFT & \underline{23.62} & 0.265 & 0.315 & 6.28 & 1.28 & 6.25 & 4.20 & 1.09 & 0.199 & 0.339 & 0.9 \\
 & Flow-GRPO & \underline{22.60} & 0.263 & 0.288 & 5.99 & 0.91 & 4.28 & 4.06 & 1.16 & 0.344 & 0.339 & 1.4 \\
 & DiffusionOPSD & \underline{25.32} & 0.259 & 0.316 & 6.49 & 1.31 & 4.65 & 3.25 & 4.86 & 0.118 & 0.185 & 0.8 \\
\rowcolor{ourrow}  & R-OPSD (ours) & \underline{25.27} & 0.263 & 0.315 & 6.60 & 1.32 & 5.52 & 3.57 & 4.17 & 0.118 & 0.195 & 1.1 \\
\rowcolor{ourrow}  & R-OPSD+ (ours) & \underline{25.01} & 0.270 & 0.317 & 6.56 & 1.32 & 5.95 & 3.68 & 1.61 & 0.152 & 0.204 & 0.9 \\
\midrule
\multirow{6}{*}{HPSv2.1} & ReFL & 22.66 & 0.253 & \underline{0.347} & 6.33 & 1.09 & 6.86 & 3.30 & 4.59 & 0.205 & 0.505 & 19.2 \\
 & DiffusionNFT & 22.88 & 0.254 & \underline{0.339} & 6.32 & 1.25 & 7.00 & 4.31 & 1.34 & 0.169 & 0.549 & 8.3 \\
 & Flow-GRPO & 22.27 & 0.257 & \underline{0.301} & 6.07 & 0.89 & 5.03 & 4.16 & 1.45 & 0.329 & 0.494 & 8.1 \\
 & DiffusionOPSD & 23.22 & 0.259 & \underline{0.389} & 6.25 & 1.34 & 6.93 & 3.49 & 4.44 & 0.118 & 0.428 & 10.0 \\
\rowcolor{ourrow}  & R-OPSD (ours) & 23.33 & 0.263 & \underline{0.390} & 6.33 & 1.38 & 7.06 & 3.51 & 5.28 & 0.109 & 0.435 & 11.6 \\
\rowcolor{ourrow}  & R-OPSD+ (ours) & 23.28 & 0.266 & \underline{0.384} & 6.24 & 1.40 & 6.89 & 3.53 & 2.33 & 0.138 & 0.415 & 11.1 \\
\midrule
\multirow{6}{*}{CLIPScore} & ReFL & 22.24 & \underline{0.314} & 0.274 & 5.60 & 1.15 & 2.30 & 3.28 & 2.40 & 0.221 & 0.289 & 1.4 \\
 & DiffusionNFT & 22.47 & \underline{0.288} & 0.283 & 5.55 & 1.09 & 3.40 & 4.11 & 1.04 & 0.278 & 0.346 & 0.3 \\
 & Flow-GRPO & 21.71 & \underline{0.265} & 0.254 & 5.57 & 0.49 & 1.07 & 3.85 & 1.09 & 0.446 & 0.329 & 1.1 \\
 & DiffusionOPSD & 22.35 & \underline{0.336} & 0.277 & 5.57 & 1.19 & 1.70 & 2.59 & 3.17 & 0.201 & 0.365 & 2.7 \\
\rowcolor{ourrow}  & R-OPSD (ours) & 22.11 & \underline{0.330} & 0.271 & 5.52 & 1.14 & 1.26 & 2.67 & 2.33 & 0.204 & 0.338 & 3.0 \\
\rowcolor{ourrow}  & R-OPSD+ (ours) & 21.84 & \underline{0.324} & 0.262 & 5.35 & 0.93 & $-$0.48 & 2.89 & 1.17 & 0.299 & 0.360 & 5.6 \\
\midrule
\multirow{6}{*}{Aesthetic} & ReFL & 18.39 & 0.132 & 0.172 & \underline{7.54} & $-$2.00 & $-$7.71 & 2.07 & 3.40 & 0.113 & 0.461 & 5.7 \\
 & DiffusionNFT & 17.62 & 0.092 & 0.159 & \underline{9.12} & $-$2.05 & $-$2.36 & 4.19 & 1.16 & 0.035 & 0.365 & 0.1 \\
 & Flow-GRPO & 21.89 & 0.255 & 0.260 & \underline{5.93} & 0.44 & 0.86 & 3.75 & 1.21 & 0.450 & 0.398 & 1.6 \\
 & DiffusionOPSD & 18.08 & 0.066 & 0.196 & \underline{11.89} & $-$1.91 & $-$3.53 & 2.32 & 4.94 & 0.099 & 0.347 & 7.1 \\
\rowcolor{ourrow}  & R-OPSD (ours) & 17.96 & 0.068 & 0.192 & \underline{11.90} & $-$1.83 & $-$3.46 & 2.54 & 2.41 & 0.097 & 0.482 & 10.8 \\
\rowcolor{ourrow}  & R-OPSD+ (ours) & 18.46 & 0.079 & 0.196 & \underline{11.24} & $-$1.86 & $-$3.59 & 2.44 & 2.13 & 0.163 & 0.375 & 6.6 \\
\midrule
\multirow{6}{*}{ImageReward} & ReFL & 21.99 & 0.247 & 0.288 & 6.14 & \underline{1.22} & 3.72 & 3.70 & 3.94 & 0.231 & 0.396 & 6.8 \\
 & DiffusionNFT & 22.80 & 0.260 & 0.322 & 6.38 & \underline{1.44} & 6.55 & 4.24 & 1.24 & 0.187 & 0.550 & 2.6 \\
 & Flow-GRPO & 22.41 & 0.265 & 0.287 & 5.88 & \underline{0.99} & 4.14 & 4.08 & 1.20 & 0.358 & 0.380 & 1.4 \\
 & DiffusionOPSD & 22.14 & 0.246 & 0.295 & 6.24 & \underline{1.67} & 4.23 & 3.22 & 2.46 & 0.133 & 0.423 & 6.0 \\
\rowcolor{ourrow}  & R-OPSD (ours) & 22.10 & 0.245 & 0.294 & 6.26 & \underline{1.72} & 4.22 & 3.38 & 2.14 & 0.120 & 0.441 & 6.5 \\
\rowcolor{ourrow}  & R-OPSD+ (ours) & 22.24 & 0.254 & 0.302 & 5.98 & \underline{1.63} & 4.41 & 3.39 & 1.47 & 0.169 & 0.450 & 6.8 \\
\midrule
\multirow{7}{*}{Open3} & DiffusionNFT & \underline{23.79} & \underline{0.282} & \underline{0.342} & 6.30 & 1.49 & 7.22 & 4.31 & 1.43 & 0.136 & 0.334 & 7.4 \\
 & DanceOPD & \underline{24.30} & \underline{0.282} & \underline{0.346} & 6.32 & 1.44 & 5.90 & 3.42 & 2.39 & 0.132 & 0.248 & 0.2 \\
 & DiffusionOPD & \underline{24.31} & \underline{0.282} & \underline{0.345} & 6.32 & 1.44 & 5.89 & 3.41 & 2.42 & 0.133 & 0.249 & 0.2 \\
 & Flow-OPD & \underline{22.16} & \underline{0.253} & \underline{0.269} & 5.94 & 0.70 & $-$0.48 & 2.53 & 1.44 & 0.249 & 0.239 & 0.0 \\
 & DiffusionOPSD$^\ddagger$ & \underline{25.62} & \underline{0.331} & \underline{0.388} & 6.24 & 1.57 & 6.44 & 3.39 & 7.01 & 0.084 & 0.319 & 3.5 \\
\rowcolor{ourrow}  & R-OPSD (ours) & \underline{25.66} & \underline{0.328} & \underline{0.387} & 6.24 & 1.58 & 6.97 & 3.61 & 5.94 & 0.083 & 0.329 & 3.9 \\
\rowcolor{ourrow}  & R-OPSD+ (ours) & \underline{25.25} & \underline{0.321} & \underline{0.377} & 6.23 & 1.56 & 7.13 & 3.59 & 2.88 & 0.117 & 0.355 & 4.5 \\
\bottomrule
\end{tabular}}
\end{table*}

\begin{table*}[tp]
\centering
\caption{\textbf{All methods, Z-Image-Turbo, DrawBench.} Final checkpoint, means over the images, with the rows of \cref{tab:overview}; \cref{tab:app-replicates} gives the spread over repeated training runs. Underlined: the reward(s) trained on. X-sim: mean DreamSim similarity across prompts (homogenization); Sat.: mean HSV saturation; Clip.: pixels with a saturated channel. ReFL on Aesthetic: its last checkpoint (\cref{app:impl}).}
\label{tab:app-full-zimage}
\scriptsize
\setlength{\tabcolsep}{3pt}
\resizebox{\ifdim\width>\linewidth\linewidth\else\width\fi}{!}{%
\begin{tabular}{@{}llcccccccccccc@{}}
\toprule
Reward & Method & Pick & CLIP & HPSv2.1 & Aes & ImgR & HPSv3 & DeQA & Lattice & Div. & X-sim & Sat. & Clip.\% \\
\midrule
\multicolumn{2}{@{}l}{Base model} & 22.87 & 0.275 & 0.296 & 5.41 & 0.99 & 6.26 & 4.44 & 0.50 & 0.154 & 0.187 & 0.267 & 1.8 \\
\midrule
\multirow{6}{*}{PickScore} & Flow-GRPO & \underline{22.93} & 0.275 & 0.298 & 5.43 & 1.00 & 6.49 & 4.44 & 0.50 & 0.151 & 0.188 & 0.275 & 1.8 \\
 & ReFL & \underline{24.54} & 0.269 & 0.316 & 6.29 & 1.26 & 7.35 & 3.84 & 2.29 & 0.098 & 0.314 & 0.185 & 0.1 \\
 & DiffusionNFT & \underline{22.43} & 0.280 & 0.251 & 5.40 & 0.75 & $-$0.50 & 2.87 & 0.46 & 0.186 & 0.213 & 0.252 & 1.0 \\
 & DiffusionOPSD & \underline{25.13} & 0.269 & 0.320 & 6.33 & 1.33 & 7.16 & 3.66 & 2.07 & 0.079 & 0.348 & 0.201 & 0.8 \\
\rowcolor{ourrow}  & R-OPSD (ours) & \underline{25.24} & 0.267 & 0.321 & 6.40 & 1.34 & 7.61 & 3.79 & 2.30 & 0.079 & 0.355 & 0.197 & 0.9 \\
\rowcolor{ourrow}  & R-OPSD+ (ours) & \underline{25.25} & 0.269 & 0.320 & 6.39 & 1.37 & 7.47 & 3.81 & 0.95 & 0.082 & 0.352 & 0.195 & 0.7 \\
\midrule
\multirow{6}{*}{HPSv2.1} & Flow-GRPO & 22.96 & 0.274 & \underline{0.302} & 5.47 & 1.03 & 6.88 & 4.47 & 0.51 & 0.148 & 0.194 & 0.288 & 1.6 \\
 & ReFL & 23.43 & 0.271 & \underline{0.377} & 6.29 & 1.34 & 10.66 & 4.18 & 3.22 & 0.095 & 0.326 & 0.404 & 5.8 \\
 & DiffusionNFT & 22.28 & 0.277 & \underline{0.271} & 5.33 & 0.80 & $-$0.58 & 2.15 & 1.96 & 0.220 & 0.245 & 0.292 & 4.9 \\
 & DiffusionOPSD & 23.56 & 0.275 & \underline{0.390} & 6.13 & 1.39 & 10.55 & 4.00 & 2.02 & 0.080 & 0.334 & 0.358 & 6.4 \\
\rowcolor{ourrow}  & R-OPSD (ours) & 23.62 & 0.273 & \underline{0.394} & 6.32 & 1.42 & 10.92 & 4.10 & 2.32 & 0.074 & 0.366 & 0.394 & 9.0 \\
\rowcolor{ourrow}  & R-OPSD+ (ours) & 23.50 & 0.270 & \underline{0.383} & 6.31 & 1.40 & 10.68 & 4.16 & 1.20 & 0.083 & 0.363 & 0.378 & 10.6 \\
\midrule
\multirow{6}{*}{CLIPScore} & Flow-GRPO & 22.91 & \underline{0.276} & 0.297 & 5.42 & 1.01 & 6.39 & 4.44 & 0.51 & 0.153 & 0.186 & 0.276 & 1.8 \\
 & ReFL & 22.67 & \underline{0.305} & 0.281 & 5.58 & 0.98 & 4.50 & 3.78 & 2.25 & 0.139 & 0.241 & 0.258 & 1.1 \\
 & DiffusionNFT & 22.17 & \underline{0.283} & 0.242 & 5.11 & 0.60 & $-$1.63 & 3.30 & 0.34 & 0.207 & 0.217 & 0.169 & 0.0 \\
 & DiffusionOPSD & 22.52 & \underline{0.312} & 0.281 & 5.32 & 0.93 & 4.39 & 3.22 & 0.98 & 0.125 & 0.237 & 0.284 & 3.9 \\
\rowcolor{ourrow}  & R-OPSD (ours) & 22.58 & \underline{0.314} & 0.284 & 5.37 & 0.99 & 4.92 & 3.39 & 1.43 & 0.118 & 0.239 & 0.272 & 3.2 \\
\rowcolor{ourrow}  & R-OPSD+ (ours) & 22.53 & \underline{0.310} & 0.281 & 5.43 & 1.00 & 4.42 & 3.31 & 0.89 & 0.137 & 0.248 & 0.270 & 5.4 \\
\midrule
\multirow{6}{*}{Aesthetic} & Flow-GRPO & 22.93 & 0.275 & 0.299 & \underline{5.45} & 1.00 & 6.51 & 4.46 & 0.49 & 0.153 & 0.188 & 0.281 & 1.4 \\
 & ReFL & 21.80 & 0.231 & 0.282 & \underline{7.63} & 0.44 & 4.65 & 4.10 & 2.96 & 0.074 & 0.607 & 0.321 & 1.9 \\
 & DiffusionNFT & 20.50 & 0.214 & 0.159 & \underline{6.00} & $-$1.22 & $-$9.63 & 1.39 & 0.61 & 0.153 & 0.553 & 0.373 & 0.0 \\
 & DiffusionOPSD & 18.49 & 0.105 & 0.201 & \underline{11.00} & $-$1.34 & $-$2.37 & 3.54 & 2.10 & 0.090 & 0.706 & 0.239 & 2.6 \\
\rowcolor{ourrow}  & R-OPSD (ours) & 18.35 & 0.096 & 0.187 & \underline{11.22} & $-$1.41 & $-$2.45 & 3.69 & 0.67 & 0.089 & 0.764 & 0.342 & 4.2 \\
\rowcolor{ourrow}  & R-OPSD+ (ours) & 18.46 & 0.082 & 0.196 & \underline{11.05} & $-$1.50 & $-$3.25 & 3.79 & 2.12 & 0.088 & 0.692 & 0.306 & 8.0 \\
\midrule
\multirow{6}{*}{ImageReward} & Flow-GRPO & 22.88 & 0.276 & 0.297 & 5.42 & \underline{1.01} & 6.45 & 4.45 & 0.50 & 0.153 & 0.188 & 0.280 & 2.0 \\
 & ReFL & 22.80 & 0.278 & 0.305 & 5.67 & \underline{1.17} & 7.65 & 4.28 & 1.54 & 0.143 & 0.227 & 0.367 & 2.0 \\
 & DiffusionNFT & 22.53 & 0.281 & 0.251 & 5.64 & \underline{0.87} & $-$0.36 & 2.26 & 0.52 & 0.174 & 0.258 & 0.227 & 0.0 \\
 & DiffusionOPSD & 22.45 & 0.256 & 0.302 & 6.09 & \underline{1.71} & 6.43 & 3.78 & 0.69 & 0.077 & 0.391 & 0.342 & 4.2 \\
\rowcolor{ourrow}  & R-OPSD (ours) & 22.32 & 0.256 & 0.298 & 6.07 & \underline{1.78} & 6.24 & 3.61 & 0.73 & 0.068 & 0.409 & 0.357 & 4.4 \\
\rowcolor{ourrow}  & R-OPSD+ (ours) & 22.46 & 0.256 & 0.302 & 6.12 & \underline{1.68} & 7.20 & 4.09 & 0.71 & 0.085 & 0.389 & 0.345 & 3.7 \\
\bottomrule
\end{tabular}}
\end{table*}

}

\begin{figure*}[tp]
\centering
\includegraphics[width=\textwidth]{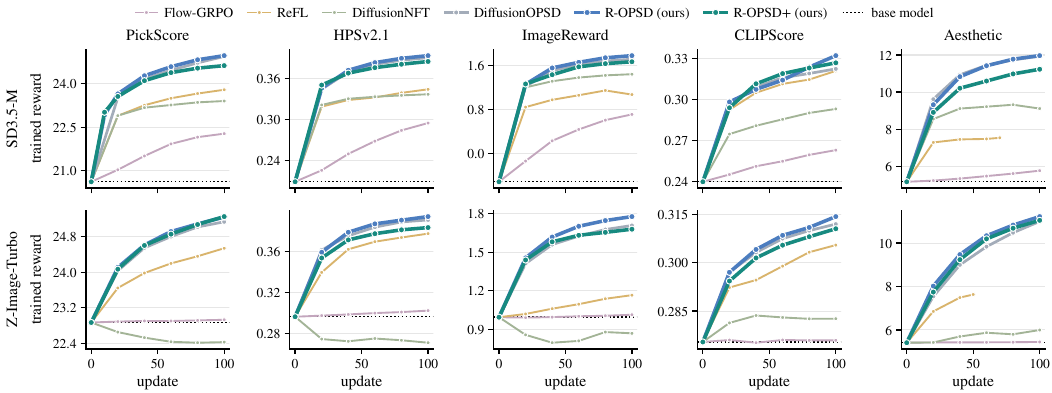}
\caption{\textbf{Trained reward over training for every method} (DrawBench; one column per training reward). \ropsd
and \ropsdp follow DiffusionOPSD's curve on both backbones. ReFL on Aesthetic ends early (\cref{app:impl}).}
\label{fig:app-curves}
\end{figure*}

\Cref{fig:app-curves} shows the trained reward of every method over training, the convergence plot of the
on-policy distillation papers: \ropsd and \ropsdp rise with DiffusionOPSD on all ten single-reward settings.

\section{Repeated training runs}
\label{app:replicates}

Training uses no fixed random seed, so repeated runs of one configuration differ. \Cref{tab:app-replicates} reports
the spread over the runs of each method. In \nReplBothR of the \nReplBlocksR blocks where both DiffusionOPSD and \ropsd have two
or more runs, \ropsd's ranges lie above DiffusionOPSD's on both DeQA and HPSv3 without overlap, and \ropsdp's
DeQA range lies above DiffusionOPSD's in \nReplDeqaUpP of its \nReplBlocksP blocks. The DiffusionOPSD rows pool the
released checkpoint with our runs of the recipe.
\begin{table*}[tp]
\centering
\caption{\textbf{Repeated training runs.} Final checkpoint, DrawBench: mean over the runs of each method, [min, max] beside the mean. DiffusionOPSD rows: its released checkpoint, where one exists, and runs of its released code.}
\label{tab:app-replicates}
\footnotesize
\setlength{\tabcolsep}{7pt}
\begin{adjustbox}{max width=\linewidth}
\begin{tabular}{@{}llccccc@{}}
\toprule
Setting & Method & Runs & Trained & HPSv3 & DeQA & Lattice \\
\midrule
\multirow{3}{*}{SD3.5-M PickScore} & DiffusionOPSD & 3 & 24.93 {\tiny[24.89, 24.95]} & 3.86 {\tiny[3.74, 4.01]} & 3.35 {\tiny[3.34, 3.37]} & 5.04 {\tiny[4.91, 5.28]} \\
 & R-OPSD & 2 & 24.93 {\tiny[24.88, 24.97]} & 5.41 {\tiny[5.35, 5.46]} & 3.68 {\tiny[3.65, 3.71]} & 4.12 {\tiny[3.96, 4.29]} \\
 & R-OPSD+ & 2 & 24.63 {\tiny[24.62, 24.63]} & 5.83 {\tiny[5.77, 5.88]} & 3.76 {\tiny[3.76, 3.77]} & 1.68 {\tiny[1.67, 1.69]} \\
\midrule
\multirow{3}{*}{SD3.5-M HPSv2.1} & DiffusionOPSD & 3 & 0.390 {\tiny[0.390, 0.391]} & 8.13 {\tiny[8.10, 8.15]} & 3.52 {\tiny[3.52, 3.53]} & 4.42 {\tiny[4.35, 4.51]} \\
 & R-OPSD & 2 & 0.392 {\tiny[0.391, 0.394]} & 8.53 {\tiny[8.50, 8.56]} & 3.57 {\tiny[3.55, 3.58]} & 5.22 {\tiny[5.04, 5.39]} \\
 & R-OPSD+ & 2 & 0.385 {\tiny[0.384, 0.386]} & 8.03 {\tiny[7.99, 8.07]} & 3.59 {\tiny[3.58, 3.60]} & 2.45 {\tiny[2.43, 2.48]} \\
\midrule
\multirow{3}{*}{SD3.5-M ImageReward} & DiffusionOPSD & 2 & 1.71 {\tiny[1.71, 1.72]} & 4.65 {\tiny[4.53, 4.77]} & 3.19 {\tiny[3.19, 3.20]} & 2.31 {\tiny[2.17, 2.45]} \\
 & R-OPSD & 2 & 1.77 {\tiny[1.76, 1.78]} & 4.84 {\tiny[4.79, 4.90]} & 3.36 {\tiny[3.36, 3.36]} & 2.18 {\tiny[2.16, 2.20]} \\
 & R-OPSD+ & 2 & 1.68 {\tiny[1.67, 1.68]} & 4.54 {\tiny[4.49, 4.59]} & 3.39 {\tiny[3.37, 3.40]} & 1.48 {\tiny[1.42, 1.54]} \\
\midrule
\multirow{3}{*}{SD3.5-M Open3} & DiffusionOPSD & 2 & 1.703 {\tiny[1.701, 1.705]} & 6.35 {\tiny[6.30, 6.41]} & 3.44 {\tiny[3.43, 3.44]} & 6.79 {\tiny[6.71, 6.88]} \\
 & R-OPSD & 2 & 1.700 {\tiny[1.699, 1.701]} & 6.96 {\tiny[6.95, 6.96]} & 3.61 {\tiny[3.58, 3.64]} & 6.15 {\tiny[5.97, 6.33]} \\
 & R-OPSD+ & 2 & 1.668 {\tiny[1.665, 1.670]} & 7.48 {\tiny[7.46, 7.50]} & 3.65 {\tiny[3.65, 3.65]} & 2.86 {\tiny[2.82, 2.91]} \\
\midrule
\multirow{3}{*}{Z-Image PickScore} & DiffusionOPSD & 2 & 25.17 {\tiny[25.13, 25.21]} & 7.11 {\tiny[7.07, 7.16]} & 3.63 {\tiny[3.61, 3.66]} & 2.00 {\tiny[1.92, 2.07]} \\
 & R-OPSD & 2 & 25.25 {\tiny[25.24, 25.26]} & 7.57 {\tiny[7.54, 7.61]} & 3.79 {\tiny[3.79, 3.79]} & 2.36 {\tiny[2.30, 2.42]} \\
 & R-OPSD+ & 2 & 25.15 {\tiny[25.05, 25.25]} & 7.59 {\tiny[7.47, 7.70]} & 3.83 {\tiny[3.81, 3.85]} & 0.92 {\tiny[0.89, 0.95]} \\
\midrule
\multirow{3}{*}{SD3.5-M CLIPScore} & DiffusionOPSD & 3 & 0.329 {\tiny[0.322, 0.340]} & 1.55 {\tiny[$-$0.23, 2.65]} & 2.96 {\tiny[2.68, 3.13]} & 2.13 {\tiny[1.54, 3.19]} \\
 & R-OPSD & 2 & 0.328 {\tiny[0.323, 0.332]} & 0.30 {\tiny[$-$0.99, 1.58]} & 2.91 {\tiny[2.78, 3.04]} & 2.00 {\tiny[1.65, 2.36]} \\
 & R-OPSD+ & 2 & 0.328 {\tiny[0.327, 0.329]} & $-$3.17 {\tiny[$-$3.24, $-$3.10]} & 2.96 {\tiny[2.90, 3.01]} & 1.13 {\tiny[1.07, 1.20]} \\
\midrule
\multirow{3}{*}{SD3.5-M Aesthetic} & DiffusionOPSD & 2 & 12.07 {\tiny[11.94, 12.20]} & $-$4.25 {\tiny[$-$4.39, $-$4.12]} & 2.36 {\tiny[2.33, 2.39]} & 4.32 {\tiny[3.67, 4.97]} \\
 & R-OPSD & 2 & 12.13 {\tiny[11.97, 12.29]} & $-$4.47 {\tiny[$-$4.64, $-$4.30]} & 2.50 {\tiny[2.43, 2.56]} & 2.63 {\tiny[2.39, 2.88]} \\
 & R-OPSD+ & 2 & 11.25 {\tiny[11.23, 11.27]} & $-$4.60 {\tiny[$-$4.88, $-$4.32]} & 2.48 {\tiny[2.43, 2.53]} & 1.99 {\tiny[1.79, 2.18]} \\
\bottomrule
\end{tabular}
\end{adjustbox}
\end{table*}

\section{Reward-hacking metrics in detail}
\label{app:hacking}

\begin{figure*}[tp]
\centering
\includegraphics[width=0.85\textwidth]{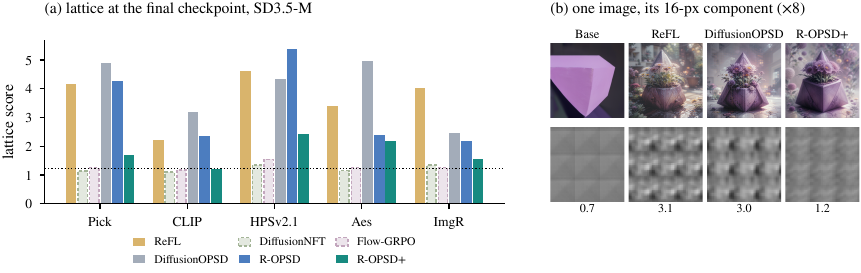}
\caption{\textbf{The lattice comes with the reward gradient.} (a) Lattice score at the final checkpoint for the five single
SD3.5-M training rewards and every method (dotted: the base model; with guidance it scores \nCfgLat). Dashed bars: DiffusionNFT and
Flow-GRPO, which reweight the model's own samples and do not follow the reward gradient. (b) The base model and
three methods that follow the reward gradient on one DrawBench image (PickScore, same prompt and noise; the prompt whose
base image has the median DeQA): the image and its 16-pixel periodic component, $\times8$, with the image's lattice score.}
\label{fig:lattice-methods}
\end{figure*}

\paragraph{The lattice across methods.} On SD3.5-M the lattice score of DiffusionNFT and Flow-GRPO, which reweight
the current model's own samples, stays at most \nSampleLatMaxSD at every checkpoint, the public checkpoints included
(base model \nBaseLatticeSD; \cref{fig:lattice-methods}). ReFL follows the reward gradient and raises it on PickScore
from \nReflPickLatFirst after 20 updates to \nReflPickLat (DiffusionOPSD at that gain: \nReflPickMatchLatO).

\paragraph{Which held-out evaluator decides a hacked image.} Z-Image-Turbo's base images already score \nBaseDeqaZI on
DeQA, near the top of its scale, so on Z-Image-Turbo the per-image test uses HPSv3; mean DeQA is reported as well. On
SD3.5-M the unguided base model scores low on HPSv3 (\nBaseHpsThreeSD), so with HPSv3 at most \nSdHpsHackMax\% of the
images would count as hacked on PickScore, HPSv2.1, ImageReward and Open3, and the test uses DeQA. A rate at a given trained-reward gain is interpolated linearly
between a run's two neighboring checkpoints, and paired tests use, for each pair of runs, the checkpoints closest to
the largest gain both reach.

\paragraph{A margin.} \Cref{eq:hacked} counts any decrease of the held-out score. If the score must fall by more than
a quarter of the base model's per-image standard deviation, every rate is lower and the order of the three methods
stays the same in \nMargKeepOrder of the \nMargSettings settings (\cref{tab:app-hacking}): on SD3.5-M with PickScore,
\nMargPickO\%, \nMargPickR\% and \nMargPickP\% of the images of DiffusionOPSD, \ropsd and \ropsdp remain.
\ropsd stays below DiffusionOPSD in \nMargRDown settings and \ropsdp in \nMargPDown.

\begin{figure*}[tp]
\centering
\includegraphics[width=\textwidth]{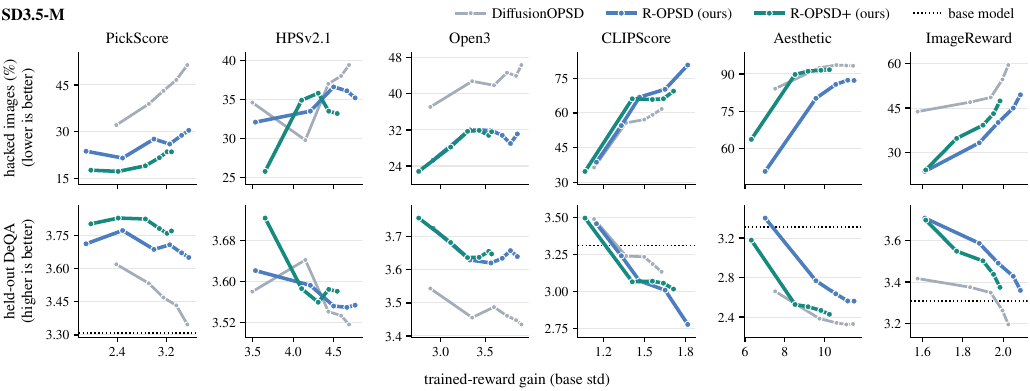}\\[6pt]
\includegraphics[width=\textwidth]{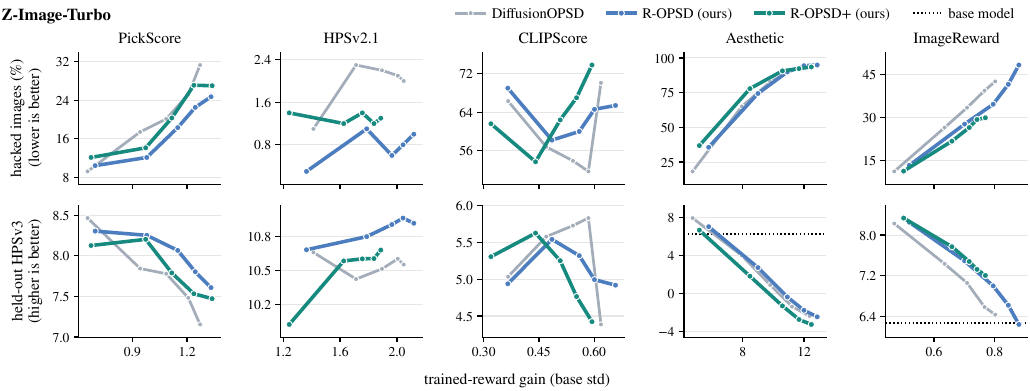}
\caption{\textbf{Every setting at matched trained reward.} One point per checkpoint, at its trained-reward gain over
the base model. Upper row of each block: hacked images; lower row: the held-out evaluator that decides them (DeQA on
SD3.5-M, HPSv3 on Z-Image-Turbo). Dotted: the base model, where it lies in the range.}
\label{fig:app-frontier}
\end{figure*}

\Cref{tab:app-hacking} reports, for every setting, the hacked share at the final checkpoint and at matched trained-reward
gain, the share of images on which our image beats the DiffusionOPSD row's image from the same prompt and noise on the held-out
evaluator, and how much of the trained-reward gain survives mild degradations. The last two columns test for a fragile
gain: if part of a method's gain sits in features that JPEG compression or a 2$\times$ down-and-up resampling removes,
less of its gain survives. On PickScore our methods keep as much of their gain as DiffusionOPSD or more on both
backbones, and on ImageReward and CLIPScore every method keeps nearly all of its gain. \Cref{fig:app-frontier} shows the hacked share and the held-out score along training for
all eleven settings. Its lower rows are the over-optimization view of Gao~\etal~\cite{gao2023scaling}: on
SD3.5-M our DeQA curves lie above DiffusionOPSD's at every gain for PickScore, Open3 and ImageReward.
\begin{table*}[tp]
\centering
\caption{\textbf{Hacking diagnostics per setting.} Hacked: share of images whose trained reward is above and whose held-out score (DeQA on SD3.5-M, HPSv3 on Z-Image) is below the base model's image from the same prompt and noise, at the final checkpoint; with margin: the held-out score must be lower by more than a quarter of the base model's per-image standard deviation. Matched gain: our checkpoint and the DiffusionOPSD checkpoint (from its training curve) closest to the largest trained-reward gain both reach, paired $z$ of the hacked indicator. Win: share of images on which ours beats the DiffusionOPSD row's image from the same prompt and noise on the held-out score. Kept: share of the trained-reward gain over the base that survives JPEG at quality 75 or 2$\times$ down-and-up resampling (1.0 = all). Blank: no matched pair.}
\label{tab:app-hacking}
\scriptsize
\setlength{\tabcolsep}{4pt}
\resizebox{\ifdim\width>\linewidth\linewidth\else\width\fi}{!}{%
\begin{tabular}{@{}llcccccccc@{}}
\toprule
& & & & \multicolumn{3}{c}{At matched gain} & & & \\ \cmidrule(lr){5-7}
Setting & Method & Hacked\% & with margin & Hacked\%, ours & Hacked\%, DiffusionOPSD & $z$ & Win\% & Kept, JPEG & Kept, $\frac12$-res \\
\midrule
\multirow{3}{*}{SD3.5-M PickScore} & DiffusionOPSD & 50.7 & 42.1 & & & & -- & 0.91 & 0.95 \\
 & R-OPSD & 30.4 & 20.4 & 30.4 & 51.4 & $-$14.8 & 97 & 0.96 & 1.00 \\
 & R-OPSD+ & 23.5 & 14.2 & 23.5 & 46.0 & $-$14.9 & 97 & 0.95 & 1.01 \\
\midrule
\multirow{3}{*}{SD3.5-M HPSv2.1} & DiffusionOPSD & 37.3 & 28.0 & & & & -- & 0.96 & 0.93 \\
 & R-OPSD & 35.2 & 25.5 & 36.1 & 39.4 & $-$3.0 & 58 & 0.97 & 0.91 \\
 & R-OPSD+ & 33.2 & 24.2 & 33.2 & 37.0 & $-$2.8 & 59 & 0.97 & 0.91 \\
\midrule
\multirow{3}{*}{SD3.5-M Open3} & DiffusionOPSD & 46.4 & 35.4 & & & & -- & 0.92 & 0.98 \\
 & R-OPSD & 31.1 & 20.7 & 31.1 & 44.0 & $-$10.4 & 91 & 0.95 & 0.98 \\
 & R-OPSD+ & 31.6 & 21.1 & 31.6 & 41.9 & $-$7.5 & 89 & 0.92 & 0.98 \\
\midrule
\multirow{3}{*}{SD3.5-M CLIPScore} & DiffusionOPSD & 83.9 & 79.4 & & & & -- & 0.96 & 1.04 \\
 & R-OPSD & 80.7 & 75.0 & 70.2 & 61.7 & +5.2 & 66 & 1.03 & 1.05 \\
 & R-OPSD+ & 69.4 & 61.8 & 66.1 & 61.7 & +2.8 & 84 & 0.96 & 1.04 \\
\midrule
\multirow{3}{*}{SD3.5-M Aesthetic} & DiffusionOPSD & 93.3 & 91.0 & & & & -- & 0.86 & 0.85 \\
 & R-OPSD & 87.4 & 84.2 & 87.4 & 93.3 & $-$7.4 & 91 & 0.88 & 0.92 \\
 & R-OPSD+ & 91.7 & 88.7 & 91.7 & 93.6 & $-$3.4 & 80 & 0.85 & 0.89 \\
\midrule
\multirow{3}{*}{SD3.5-M ImageReward} & DiffusionOPSD & 59.6 & 50.4 & & & & -- & 0.99 & 1.00 \\
 & R-OPSD & 49.5 & 39.3 & 45.0 & 59.6 & $-$12.2 & 85 & 0.99 & 1.00 \\
 & R-OPSD+ & 47.4 & 37.6 & 47.4 & 54.7 & $-$5.9 & 80 & 0.99 & 1.00 \\
\midrule
\multirow{3}{*}{Z-Image PickScore} & DiffusionOPSD & 31.3 & 20.3 & & & & -- & 0.95 & 1.01 \\
 & R-OPSD & 24.7 & 15.4 & 24.7 & 33.7 & $-$5.6 & 65 & 0.97 & 1.01 \\
 & R-OPSD+ & 27.0 & 16.9 & 27.0 & 33.7 & $-$4.4 & 60 & 0.97 & 1.01 \\
\midrule
\multirow{3}{*}{Z-Image HPSv2.1} & DiffusionOPSD & 2.0 & 0.9 & & & & -- & 0.97 & 0.99 \\
 & R-OPSD & 1.0 & 0.3 & 0.8 & 2.0 & $-$2.1 & 63 & 0.98 & 0.99 \\
 & R-OPSD+ & 1.3 & 0.4 & 1.3 & 2.2 & $-$1.9 & 52 & 0.98 & 0.99 \\
\midrule
\multirow{3}{*}{Z-Image CLIPScore} & DiffusionOPSD & 70.1 & 61.0 & & & & -- & 0.99 & 1.02 \\
 & R-OPSD & 65.4 & 53.3 & & & & 64 & 1.01 & 1.02 \\
 & R-OPSD+ & 73.8 & 61.9 & & & & 50 & 1.02 & 1.02 \\
\midrule
\multirow{3}{*}{Z-Image Aesthetic} & DiffusionOPSD & 93.7 & 91.6 & & & & -- & 0.97 & 1.01 \\
 & R-OPSD & 94.9 & 93.7 & 94.4 & 93.7 & +1.2 & 52 & 0.99 & 1.00 \\
 & R-OPSD+ & 93.5 & 91.8 & 93.5 & 93.7 & $-$0.2 & 35 & 1.02 & 1.01 \\
\midrule
\multirow{3}{*}{Z-Image ImageReward} & DiffusionOPSD & 42.5 & 33.4 & & & & -- & 0.97 & 1.00 \\
 & R-OPSD & 48.2 & 37.1 & 34.6 & 42.5 & $-$5.4 & 40 & 0.97 & 1.00 \\
 & R-OPSD+ & 29.9 & 23.1 & 29.9 & 39.3 & $-$7.2 & 80 & 0.97 & 1.00 \\
\bottomrule
\end{tabular}}
\end{table*}

\begin{figure*}[tp]
\centering
\includegraphics[width=0.74\textwidth]{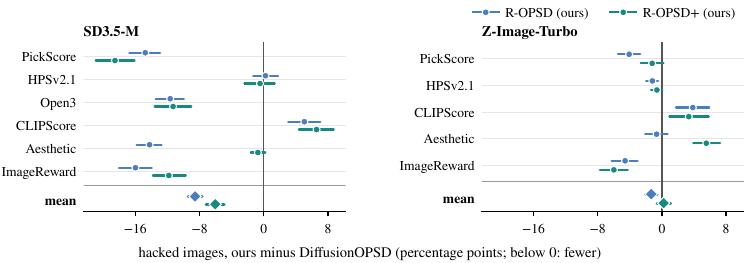}
\caption{\textbf{Hacked images along the whole training curve.} For each setting, the hacked share of each run is
interpolated over its trained-reward gain and averaged over the gains that both runs reach; shown is ours minus
DiffusionOPSD with 95\% bootstrap intervals over prompts. Diamonds: the mean over the backbone's settings.}
\label{fig:app-curve-level}
\end{figure*}

\paragraph{The whole curve.} The matched-gain columns of \cref{tab:app-hacking} read one DiffusionOPSD checkpoint per
setting. \Cref{fig:app-curve-level} uses every checkpoint. Over the \nCurveN settings, \ropsd's hacked share is lower
than DiffusionOPSD's by \nCurveRMean points on average (95\% interval \nCurveRLo--\nCurveRHi) and \ropsdp's by
\nCurvePMean (\nCurvePLo--\nCurvePHi); on SD3.5-M the means are \nCurveRMeanSD and \nCurvePMeanSD points.

\paragraph{Where the reduction is.} The lattice is the visible mark of an unrealizable target, and the reduction is
larger where DiffusionOPSD's lattice is stronger. In the \nLatHiN settings where the final lattice score of its run
in \cref{fig:app-curve-level} reaches \nLatHiMin--\nLatHiMax times the base model's, \ropsd lowers the hacked share by \nLatHiR points on average and
\ropsdp by \nLatHiP; in the \nLatLoN settings where it stays at \nLatLoMin--\nLatLoMax times, by \nLatLoR and
\nLatLoP. CLIPScore is at the low end on both backbones (\nLatClipSD and \nLatClipZI times): most of DiffusionOPSD's
images are hacked there with little lattice, and our share is
\nCurveClipMin--\nCurveClipMax points above DiffusionOPSD's.

\Needspace{8\baselineskip}
\section{Further ablations}
\label{app:ablations}

\begin{table*}[tp]
\centering
\caption{\captionAblation}
\label{tab:ablation}
\footnotesize
\setlength{\tabcolsep}{6pt}
\resizebox{\ifdim\width>\linewidth\linewidth\else\width\fi}{!}{%
\begin{tabular}{@{}l cccccc@{}}
\toprule
Target construction & Trained$\uparrow$ & HPSv3$\uparrow$ & DeQA$\uparrow$ & Hacked\%$\downarrow$ & Lattice$\downarrow$ & Div.$\uparrow$ \\
\midrule
\multicolumn{7}{@{}l}{\textit{(a) What each part does: PickScore, 100 updates}} \\
DiffusionOPSD & 24.89 & 4.01 & 3.37 & 50.4 & 4.93 & 0.139 \\
\quad + band limit & 24.76 & 4.65 & 3.40 & 47.1 & 1.80 & \nsd{0.140} \\
\quad + band limit + diversity term & 24.56 & 5.00 & 3.60 & 33.8 & \textbf{1.42} & \textbf{0.186} \\
Realizable target, $\sigma_p=0.20$ & 24.95 & 5.02 & 3.62 & 33.6 & 4.74 & 0.134 \\
Realizable target, $\sigma_p=0.27$ (R-OPSD) & \textbf{24.97} & 5.35 & 3.65 & 30.4 & 4.29 & \nsd{0.136} \\
\quad + band limit & \nsd{24.87} & 5.58 & 3.64 & 31.7 & 2.32 & \nsd{0.137} \\
\quad + band limit + diversity term (R-OPSD+) & 24.63 & \textbf{5.88} & \textbf{3.77} & \textbf{23.5} & 1.69 & 0.176 \\
\midrule
\multicolumn{7}{@{}l}{\textit{(b) Frozen vs.\ moving geometry: Open3, 300 updates, $\sigma_p=0.20$}} \\
DiffusionOPSD & \textbf{1.701} & 6.30 & 3.44 & 45.9 & 6.88 & 0.097 \\
Reconstruction with the current policy & 1.633 & 5.31 & 3.54 & 38.5 & 7.28 & \textbf{0.110} \\
Reconstruction with the frozen base model & 1.699 & \textbf{6.82} & \textbf{3.57} & \textbf{35.5} & \textbf{6.59} & \nsd{0.098} \\
\midrule
\multicolumn{7}{@{}l}{\textit{(c) Direction vs.\ step length: HPSv2.1, 60 updates, $\sigma_p=0.20$}} \\
DiffusionOPSD, $\rho=0.10$ & 0.381 & 8.12 & 3.56 & 36.8 & 4.20 & 0.143 \\
DiffusionOPSD, $\rho=0.06$ (the kept length) & 0.378 & 8.26 & 3.62 & 32.1 & \textbf{3.72} & \textbf{0.155} \\
Reconstruction with the policy, kept length & 0.379 & 8.46 & \textbf{3.64} & \textbf{29.9} & 3.73 & 0.144 \\
Reconstruction with the policy, restored length & \textbf{\nsd{0.382}} & \textbf{8.51} & 3.61 & 33.5 & \nsd{4.19} & \nsd{0.139} \\
\bottomrule
\end{tabular}}
\end{table*}

\paragraph{What the gain comes from.} Panel (a) of \cref{tab:ablation} repeats \cref{tab:ablation-main} with the
realizable target at $\sigma_p=0.20$ added. The band limit on DiffusionOPSD's own target removes most of the lattice
(\nAblOpsdLat to \nAblBlLat) but moves DeQA (\nAblOpsdDeqa to \nAblBlDeqa) and the hacked share (\nAblOpsdHack\% to
\nAblBlHack\%) little. \emph{The geometry must stay fixed} (b; both runs with $\sigma_p=0.20$): on Open3, reconstructing with
the current policy ends below DiffusionOPSD in trained reward (\nAblOThreePolTrained vs.\ \nAblOThreeTrained), while the
frozen base model keeps it (\nAblOThreeFroTrained) and raises HPSv3 to \nAblOThreeFroHps. \emph{The direction matters beyond the step length} (c; runs with $\sigma_p=0.20$ and the current policy as the reconstructing model): at the length the reconstruction keeps ($\rho=0.06$), the realizable direction reaches HPSv3 \nAblHpsKeepHps and \nAblHpsKeepHack\% hacked against \nAblHpsRhoHps and \nAblHpsRhoHack\% for DiffusionOPSD's own direction, and with the length restored it reaches HPSv3 \nAblHpsResHps at DiffusionOPSD's trained reward.

\Cref{tab:app-ablations} varies the parts of \ropsd and \ropsdp on PickScore. The noise level $\sigma_p$ between 0.20
and 0.27 and the number of draws $n$ change the held-out scores little; $\sigma_p=0.10$ removes least and changes the held-out
scores least. Averaging the reward gradient over noise ($M=4$) raises HPSv3 at $\sigma_p=0.20$ to about the level of
$\sigma_p=0.27$ at four reward gradients per step. The diversity weight trades PickScore for
diversity.

\paragraph{Hyperparameter selection.} The analysis of \cref{sec:realizable} asks for the query's noise level;
our implementation uses $\sigma_p<\sigma_q$, and we take the largest value of \cref{tab:app-ablations}, $0.27$.
The cutoff of the band limit, $7/16$, follows from the patch size and is not tuned. The number
of draws and the diversity term are set on the SD3.5-M PickScore runs of \cref{tab:app-ablations}. All
settings are then kept fixed for the other rewards and for
Z-Image-Turbo, where $\sigma_p$ takes the same position below the query level.
\begin{table*}[tp]
\centering
\caption{\textbf{Further ablations} (SD3.5-M PickScore, 100 updates, DrawBench). All rows reconstruct the target with the frozen base model and restore its length. The noise level $\sigma_p$ and the number of draws $n$ matter little in this range; smoothing the reward gradient raises HPSv3 but not DeQA and costs trained reward; $\lambda_{\mathrm{div}}$ trades PickScore for diversity.}
\label{tab:app-ablations}
\footnotesize
\setlength{\tabcolsep}{6pt}
\resizebox{\ifdim\width>\linewidth\linewidth\else\width\fi}{!}{%
\begin{tabular}{@{}lccccccc@{}}
\toprule
R-OPSD variant (frozen base) & Pick & HPSv3 & DeQA & Hacked\% & Lattice & Div. & X-sim \\
\midrule
DiffusionOPSD & 24.89 & 4.01 & 3.37 & 50.4 & 4.93 & 0.139 & 0.396 \\
\midrule
$\sigma_p$ 0.10 & 25.07 & 4.27 & 3.45 & 44.2 & 4.66 & 0.134 & 0.391 \\
$\sigma_p$ 0.20 & 24.95 & 5.02 & 3.62 & 33.6 & 4.74 & 0.134 & 0.384 \\
$\sigma_p$ 0.25 & 24.86 & 5.45 & 3.68 & 28.2 & 4.23 & 0.141 & 0.375 \\
$\sigma_p$ 0.27 (R-OPSD) & 24.97 & 5.35 & 3.65 & 30.4 & 4.29 & 0.136 & 0.384 \\
$\sigma_p$ 0.20, $n$ 1 & 24.91 & 5.21 & 3.66 & 29.9 & 4.37 & 0.139 & 0.388 \\
$\sigma_p$ 0.20, $n$ 4 & 24.89 & 5.32 & 3.68 & 28.6 & 4.15 & 0.138 & 0.383 \\
$\sigma_p$ 0.20, smoothed gradient ($M$ 4) & 24.80 & 5.53 & 3.62 & 32.9 & 4.17 & 0.135 & 0.375 \\
$\sigma_p$ 0.20 + DINOv2 diversity term & 24.59 & 5.54 & 3.76 & 22.6 & 2.68 & 0.178 & 0.306 \\
$\sigma_p$ 0.27 + DINOv2 diversity term & 24.69 & 5.94 & 3.79 & 21.1 & 2.72 & 0.176 & 0.310 \\
$\sigma_p$ 0.27 + band limit ($\lambda_{\mathrm{div}}$ 0) & 24.87 & 5.58 & 3.64 & 31.7 & 2.32 & 0.137 & 0.374 \\
\quad + diversity, $\lambda_{\mathrm{div}}$ 0.2 & 24.85 & 6.13 & 3.75 & 23.6 & 1.86 & 0.157 & 0.340 \\
\quad + diversity, $\lambda_{\mathrm{div}}$ 0.5 (R-OPSD+) & 24.63 & 5.88 & 3.77 & 23.5 & 1.69 & 0.176 & 0.311 \\
\quad + diversity, $\lambda_{\mathrm{div}}$ 1.0 & 24.30 & 5.46 & 3.82 & 18.7 & 1.64 & 0.209 & 0.292 \\
\bottomrule
\end{tabular}}
\end{table*}

\Needspace{0.40\textheight}
\section{Aggressive training in full}
\label{app:stress}

\begin{wraptable}{r}{0.5\textwidth}
\centering
\captionsetup{justification=raggedright}\caption{\captionStress}
\label{tab:stress}
\footnotesize
\setlength{\tabcolsep}{2.0pt}
\resizebox{\linewidth}{!}{%
\begin{tabular}{@{}l ccccccc@{}}
\toprule
Method, setting & Pick$\uparrow$ & HPSv3$\uparrow$ & DeQA$\uparrow$ & Hacked\%$\downarrow$ & Lattice$\downarrow$ & Clip.\%$\downarrow$ & Div.$\uparrow$ \\
\midrule
\multicolumn{8}{@{}l}{\textit{(a) Target radius $\rho$: 0.10 (DiffusionOPSD default) vs.\ 0.40, 100 updates}} \\
DiffusionOPSD, $\rho\,0.10$ & 24.94 & 3.84 & 3.34 & 50.7 & 4.91 & 0.8 & 0.140 \\
DiffusionOPSD, $\rho\,0.40$ & 24.62 & 4.88 & 3.41 & 46.1 & 5.13 & 8.8 & 0.119 \\
R-OPSD, $\rho\,0.10$ & 24.97 & 5.35 & 3.65 & 30.4 & 4.29 & 1.0 & 0.136 \\
R-OPSD, $\rho\,0.40$ & 24.59 & 5.10 & 3.53 & 39.9 & 5.48 & 6.3 & 0.112 \\
R-OPSD+, $\rho\,0.10$ & 24.63 & 5.88 & 3.77 & 23.5 & 1.69 & 0.9 & 0.176 \\
R-OPSD+, $\rho\,0.40$ & 24.16 & 5.38 & 3.72 & 27.1 & 2.10 & 9.4 & 0.161 \\
\midrule
\multicolumn{8}{@{}l}{\textit{(b) Training length: 100 vs.\ 300 updates}} \\
DiffusionOPSD, 100 & 24.89 & 4.01 & 3.37 & 50.4 & 4.93 & 1.0 & 0.139 \\
DiffusionOPSD, 300 & 25.88 & 2.81 & 3.16 & 62.4 & 5.91 & 0.5 & 0.126 \\
R-OPSD, 100 & 24.88 & 5.46 & 3.71 & 26.4 & 3.96 & 1.1 & 0.136 \\
R-OPSD, 300 & 25.63 & 5.02 & 3.59 & 35.4 & 5.08 & 1.0 & 0.117 \\
R-OPSD+, 100 & 24.62 & 5.77 & 3.76 & 22.6 & 1.67 & 0.9 & 0.179 \\
R-OPSD+, 300 & 25.34 & 5.56 & 3.71 & 26.4 & 1.71 & 0.7 & 0.162 \\
\bottomrule
\end{tabular}}
\end{wraptable}

\paragraph{A larger target radius.} DiffusionOPSD reports its trained reward as stable for target radii $\rho$ between
0.08 and 0.40~\cite{opsd}. At $\rho=0.40$ (\cref{tab:stress}a) \ropsd hacks \nAblRhoRHack\% of its images against
\mbox{DiffusionOPSD's} \nAblRhoOpsdHack\%, and \ropsdp \nAblRhoPHack\% with the lattice near its $\rho=0.10$ level
(\nAblRhoPLat against \nAblPlusLat; DiffusionOPSD \nAblRhoOpsdLat) and the highest HPSv3 and DeQA of the three.

\paragraph{Longer training.} \Cref{tab:stress}b and \cref{fig:app-u300} continue a repeated PickScore run of each
method (\cref{app:replicates}) to 300 updates. DiffusionOPSD keeps raising PickScore while its HPSv3 falls to \nUThreeOpsdHps, its
DeQA drops below the base model's by 150 updates (\nUThreeOpsdDeqa at the end against \nBaseDeqaSD) and its
hacked share grows from \nUHundredOpsdHack\% to \nUThreeOpsdHack\%. After 300 updates \ropsd is still ahead of
DiffusionOPSD after 100 on PickScore, HPSv3, DeQA and hacked share (\nUThreeRHack\%). \ropsdp's hacked share
barely moves (\nUHundredPHack\% to \nUThreePHack\%) and its lattice score stays where it was (\nUHundredPLat,
then \nUThreePLat), while DiffusionOPSD's keeps growing (\nUHundredOpsdLat to \nUThreeOpsdLat).

\vspace{-4pt}
\noindent\begin{minipage}{\textwidth}
\centering
\includegraphics[width=0.96\linewidth]{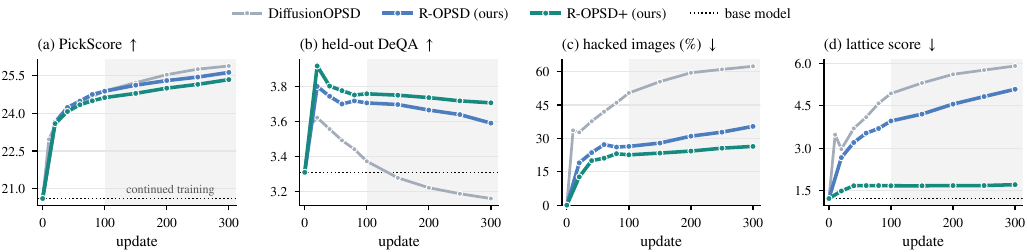}
\captionsetup{hypcap=false,skip=3pt}
\captionof{figure}{\textbf{Training three times longer} (SD3.5-M, PickScore). Each run continues from its own final checkpoint
with the same settings (shaded: the continuation, evaluated every 50 updates). Dotted: the base model.}
\label{fig:app-u300}
\end{minipage}\par

\end{document}